\pdfoutput=1
\documentclass{article}
\ifdefined\pdfgentounicode\pdfgentounicode=1\fi
\ifdefined\pdfglyphtounicode\input{glyphtounicode}\fi

\usepackage{microtype}
\usepackage{graphicx}
\usepackage{booktabs}
\usepackage{pifont}
\usepackage{hyperref}
\usepackage{amsmath,amssymb,mathtools,amsthm}
\usepackage[capitalize,noabbrev]{cleveref}

\newtheorem{proposition}{Proposition}

\usepackage[preprint]{icml2027}
\usepackage{xcolor}
\usepackage{colortbl}
\usepackage{multirow}
\usepackage[normalem]{ulem}

\definecolor{arbBlue}{HTML}{789BBC}
\definecolor{arbOrange}{HTML}{D19B5B}
\definecolor{arbGreen}{HTML}{37866C}
\definecolor{arbInk}{HTML}{23272D}
\definecolor{oursbg}{HTML}{E8F3EE}
\definecolor{groupbg}{HTML}{F4F6F8}
\definecolor{accentblue}{HTML}{789BBC}

\newcommand{\method}{Arbiter}
\newcommand{\oursrow}{\rowcolor{oursbg}}
\newcommand{\best}[1]{\textbf{#1}}
\newcommand{\second}[1]{\uline{#1}}
\newcommand{\up}{\ensuremath{\uparrow}}
\newcommand{\down}{\ensuremath{\downarrow}}

\newcommand{\grouprow}[2]{\rowcolor{groupbg}\multicolumn{#1}{l}{\textit{\color{arbInk}#2}}}

\usepackage{placeins}
\usepackage{capt-of}
\usepackage{tikz}
\usetikzlibrary{arrows.meta}

\icmltitlerunning{Arbiter: Preventing Destructive Escalation in Visual Grounding via Preservation-First Selection}

\begin{document}

\twocolumn[
\icmltitle{Arbiter: Preventing Destructive Escalation in Visual Grounding via Preservation-First Selection}

\icmlsetsymbol{equal}{*}

\begin{icmlauthorlist}
\icmlauthor{Yuzhuo Chen}{ustc}
\icmlauthor{Haoqin Hong}{ustc,cityu}
\icmlauthor{Chaonan Ji}{ind}
\icmlauthor{Shipeng Luo}{casia}
\icmlauthor{Mengru Song}{hfut}
\icmlauthor{Takeshi Noda}{thu}
\\
\icmlauthor{Bingyin Mei}{thu}
\icmlauthor{Kaiqi Liu}{pku}
\icmlauthor{Jun Huang}{uestc_sz}
\icmlauthor{Zehua Ma}{ustc}
\icmlauthor{Weiming Zhang}{ustc}
\end{icmlauthorlist}

\icmlaffiliation{ustc}{University of Science and Technology of China}
\icmlaffiliation{cityu}{City University of Hong Kong}
\icmlaffiliation{ind}{Independent Researcher}
\icmlaffiliation{casia}{Institute of Automation, Chinese Academy of Sciences}
\icmlaffiliation{hfut}{Hefei University of Technology}
\icmlaffiliation{thu}{Tsinghua University}
\icmlaffiliation{pku}{Peking University}
\icmlaffiliation{uestc_sz}{Shenzhen Institute for Advanced Study, UESTC}

\icmlcorrespondingauthor{Zehua Ma}{mzh045@ustc.edu.cn}

\icmlkeywords{Visual Grounding, Reasoning Segmentation, Vision-Language Models, Selective Cascades, Conformal Risk Control, Calibration}

\vskip 0.03in
{\begin{center}
\small\textbf{Code:} \href{https://github.com/Suchenl/SuResearch/tree/main/Arbiter}{\texttt{https://github.com/Suchenl/SuResearch}}
\end{center}}
\vskip 0.01in
{\begin{center}
\includegraphics[width=0.86\textwidth]{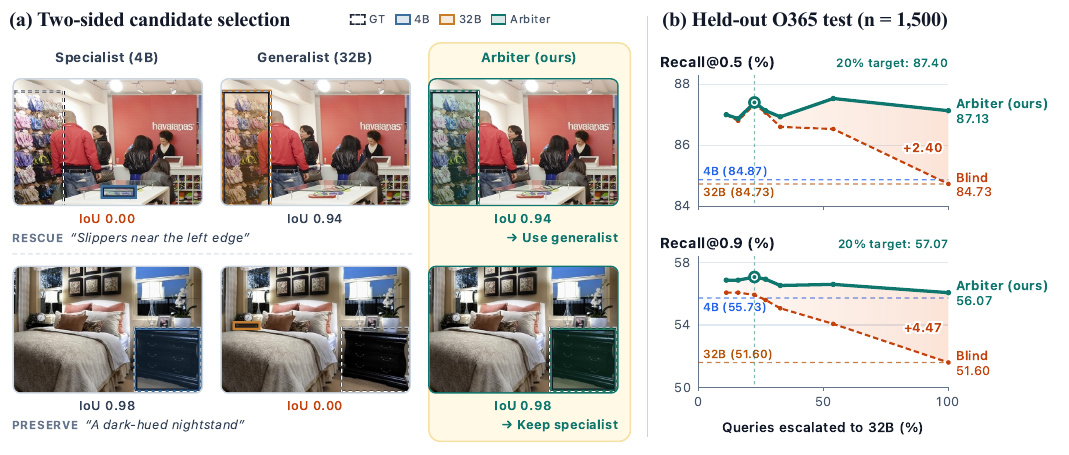}
\captionof{figure}{\textbf{Destructive escalation versus preservation-first selection.} Left: at the val-frozen 20\% budget, the slippers query (O365 val) triggers recovery and takes the generalist box, whereas the nightstand query (held-out test) exits early with the specialist box (dashed boxes: ground truth; see \cref{fig:method}d for a judged conflict). Right: on 1,500 held-out Ref-L4 O365 test queries, blind overwriting degrades back toward the standalone generalist as budget grows, whereas \method\ stays above both single models across all budgets, reaching $87.40/57.07$ Recall@0.5/0.9 at $22.4\%$ generalist calls.}
\label{fig:teaser}
\end{center}}
\vskip 0.03in
]

\printAffiliationsAndNotice{}
\begin{table*}[t]
\centering
\scriptsize
\setlength{\tabcolsep}{1.8pt}
\renewcommand{\arraystretch}{0.92}
\caption{\textbf{Comparison with related cascades, verifiers, and multi-pass grounding systems.} Prior cascades follow an \emph{overwrite-first} paradigm, while grounding refiners retrain heads or regenerate boxes without risk control. \method\ composes frozen models via single-prefill dual-view gating and \emph{preservation-first} selection ($^*$CRC holds on distribution-matched O365; cross-domain transfer uses target val).}
\label{tab:related_comp}
\begin{tabular*}{\textwidth}{@{\extracolsep{\fill}}l c c c c c l@{}}
\toprule
\textbf{Method} & \textbf{Venue} & \textbf{Frozen} & \textbf{No-Decode} & \textbf{CRC} & \textbf{Paradigm} & \textbf{Escalation / Conflict Mechanism} \\
\midrule
FrugalGPT~\citep{chen2023frugalgpt} & arXiv'23 & \ding{51} & \ding{55} & \ding{55} & \ding{55} Overwrite-first & Sequential score threshold + overwrite \\
AutoMix~\citep{aggarwal2024automix} & NeurIPS'24 & \ding{51} & \ding{55} & \ding{55} & \ding{55} Overwrite-first & Few-shot self-verify + POMDP routing \\
RouteLLM~\citep{ong2024routellm} & ICLR'25 & \ding{55} & \ding{51} & \ding{55} & \ding{55} 1-pick router & Preference-trained router (no 2nd view) \\
True/False Verif.~\citep{liu2025truefalse} & arXiv'25 & \ding{51} & \ding{51} & \ding{55} & \ding{55} Single rerank & Single-view Yes/No candidate rerank \\
VGent~\citep{kang2026vgent} / LOCUS~\citep{talha2026locus} & CVPR/arXiv'26 & \ding{55} & \ding{55} & \ding{55} & \ding{55} Trained head & Trained modular head / coord retry \\
GUI-Actor~\citep{wu2025guiactor} / GTA1~\citep{yang2026gta1} & NIPS'25/ICLR'26 & \ding{55} & \ding{55} & \ding{55} & \ding{55} Trained head & Trained attn.\ head / $K$-sample RL judge \\
AutoFocus/AdaGround~\citep{yao2026autofocus,wang2026adaground} & arXiv'26 & \ding{51} & \ding{51} (local) & \ding{55} & \ding{55} Overwrite-first & Zoom re-grounding / 2-chain zoom \\
GroundCascade~\citep{phoulady2026groundcascade} & arXiv'26 & \ding{51} & \ding{55} (disp.) & \ding{55} & \ding{55} Overwrite-first & Displacement gate + union-crop regen. \\
\midrule
\oursrow
\textbf{\method\ (Ours)} & -- & \ding{51} & \ding{51} (2-view) & \ding{51}$^*$ & \ding{51} \textbf{Preservation-first} & \textbf{Dual-view gate + val-gated swap/crop} \\
\bottomrule
\end{tabular*}
\end{table*}

\begin{abstract}
Visual grounding across natural scenes, robotics, and desktop interfaces requires both open-vocabulary reasoning and tight pixel localization. Yet compact grounding specialists and frontier vision-language generalists are non-nested in capability: each succeeds on substantial subsets where the other fails. Standard \emph{overwrite-first} cascades that escalate uncertain queries and replace the initial model therefore suffer from \emph{destructive escalation}, discarding accurate localizations as call budgets grow. We diagnose four underlying causes and introduce \textbf{\method}, a weight-frozen, role-symmetric, preservation-first system separating when to request an alternative from whom to trust on conflicts. Stage~1 checks the initial box on full and zoomed views without decoding, calibrates confidence via Platt scaling and Conformal Risk Control, and escalates only uncertain queries. Stage~2 keeps agreed boxes and compares conflicting boxes in swapped order when validated to beat blind overwriting. At a validation-frozen 20\% budget, \method\ reaches \textbf{87.40\% Recall@0.5} on held-out Ref-L4 O365 and \textbf{71.32 gIoU} on ReasonSeg, beating both reference models while cutting estimated generalist-tier GPU demand \textbf{4$\times$--12$\times$} (without claiming serial single-query speedup). Disjoint slices expose a marginal-utility reversal separating early stopping from high-coverage protection. With target validation, the same mechanism transfers bidirectionally (small$\leftrightarrow$large) across natural scenes, RoboRefIt, and 4K ScreenSpot-Pro, where crop-pair judging lifts 4B$\to$32B by \textbf{3.80 points}, and retains large non-nested gains on frontier API-served \texttt{Qwen3.8-Flash-Next}.
\end{abstract}

\section{Introduction}
\label{sec:intro}

Open-vocabulary visual grounding and reasoning segmentation map free-form language to precise image regions across natural scenes, robotics, and desktop interfaces~\citep{chen2024refl4,lai2024lisa,mao2016generation,lu2023roborefit,li2025screenspotpro}. For instance, locating a fine-grained Objects365 target or an implicit ReasonSeg object requires both open-vocabulary reasoning and tight pixel boundaries, while desktop interfaces further demand distinguishing tiny icons across 4K screens. Model cascades typically run a small model first and defer uncertain inputs to a larger generalist~\citep{chen2023frugalgpt,yue2024cascades}, implicitly assuming nested capability so routing reduces solely to deciding when to defer to the larger generalist.

In visual grounding, however, compact specialists and frontier generalists are not nested in capability. Across six diverse 2B--4B specialists from five model families paired with a 32B generalist on Ref-L4 Objects365 validation, their union upper bound reaches 89.5\%--92.0\% Recall@0.5, exceeding every standalone model by 3.6--6.1 percentage points (\cref{sec:diag_complement}). Compact specialists such as WeVisOne-VL-4B produce tighter spatial boundaries and stronger reasoning masks, whereas 32B generalists resolve harder open-vocabulary semantics. Similar union gaps of 4.4--10.4 points persist on tabletop robotics and 4K desktop benchmarks.

Because errors are non-nested, standard \emph{overwrite-first} cascades that unilaterally replace the fast model, as well as closed-loop refiners that regenerate boxes from visual feedback, systematically discard predictions the specialist already localized accurately. We term this failure mode \emph{destructive escalation}. On held-out Ref-L4 O365, blind overwriting peaks near a 20\% call budget and then degrades back toward the standalone generalist as more queries are escalated, losing over four points in strict Recall@0.9 by full recovery (\cref{fig:teaser}). Multi-round blind self-refinement shows the same downward drift, and counterfactual overlay regeneration corrupts nearly as many initially accurate boxes as it fixes on O365 validation queries (\cref{sec:diag_destructive}).

To fix this without retraining, we isolate four drivers of destructive escalation (\cref{sec:diagnosis}) and introduce \textbf{\method}, separating \emph{when to ask} the generalist from \emph{whom to trust} afterward (\cref{sec:method}). Stage~1 checks the specialist box on full and zoomed views to escalate only uncertain queries; Stage~2 keeps agreed boxes and compares conflicting boxes in swapped order when validated. Rather than single-query speed, we target call budget, generalist-tier GPU demand, and budget-robust accuracy. Our contributions are:
\begin{itemize}
\setlength{\itemsep}{1pt}
\item We diagnose four drivers of destructive escalation across spatial, detector, refinement, and cross-family audits, explaining why blind overwriting and unguarded visual regeneration degrade localization accuracy across budgets (\cref{sec:diagnosis}).
\item We propose \method, a frozen two-step pipeline: Stage~1 checks full and zoomed views to stop early on confident cases, while Stage~2 keeps agreed boxes and compares conflicting candidates in swapped order when validated on dev data (\cref{sec:method}).
\item We validate \method\ across five benchmarks, cutting calibration error tenfold, meeting finite-sample CRC on O365, cutting generalist-tier GPU demand $4\times$--$12\times$, and generalizing bidirectionally (small$\leftrightarrow$large) across natural scenes, robotics, 4K GUIs, and frontier API-served \texttt{Qwen3.8-Flash-Next} (\cref{sec:exp}).
\end{itemize}

\section{Related Work}
\label{sec:related}

\paragraph{Grounding and reasoning segmentation.}
Referring localization spans RefCOCO/+/g~\citep{kazemzadeh2014referitgame,yu2016modeling,mao2016generation}, OOD Ref-L4~\citep{chen2024refl4}, implicit ReasonSeg~\citep{lai2024lisa}, robotics~\citep{lu2023roborefit}, and 4K GUIs~\citep{li2025screenspotpro}. Detectors and segmenters~\citep{liu2024grounding,kirillov2023segment,ravi2024sam2} give tight boundaries once prompted, while MLLM segmenters~\citep{lai2024lisa,rasheed2024glamm,ren2024pixellm,liu2025segzero,wevisone,xiaomilens,sa2va,locateanything} and modular heads~\citep{kang2026vgent,talha2026locus} require task-specific training. We instead compose frozen models via native boxes and masks (\cref{tab:related_comp}).

\paragraph{Verification, cascades, and calibration.}
Recent GUI systems rely on union-crop regeneration~\citep{phoulady2026groundcascade}, zooming~\citep{yao2026autofocus,wang2026adaground}, or trained verifiers and RL judges~\citep{wu2025guiactor,yang2026gta1}. In natural scenes, True/False verification~\citep{liu2025truefalse} and Jev-style typed logits~\citep{weng2026jev,subramanian2026jev} skip decoding, while judge and refinement studies~\citep{cobbe2021training,zheng2023judging,wang2024large,madaan2023selfrefine,huang2024cannot} expose slot bias and self-correction drift. Cascades and learning-to-defer~\citep{viola2001rapid,teerapittayanon2016branchynet,chen2023frugalgpt,aggarwal2024automix,ding2024hybrid,ong2024routellm,yue2024cascades,madras2018predict,mozannar2020consistent,jitkrittum2023when} overwrite the fast branch, while calibration and CRC~\citep{platt1999probabilistic,guo2017calibration,zhao2021calibrate,kadavath2022language,geifman2017selective,angelopoulos2024conformal} bound uncertainty. \method\ pairs calibrated dual-view gating with validation-gated preservation across all budgets, transferring bidirectionally across natural scenes, reasoning segmentation, robotics, and 4K GUIs via native boxes and masks without fine-tuning or custom heads.

\section{Motivation}
\label{sec:diagnosis}

A natural intuition for open-vocabulary grounding is that generalist VLMs and promptable segmenters occupy complementary regimes: generalist VLMs provide broad open-vocabulary semantic recall and reasoning with looser spatial boundaries, whereas segmenters like SAM provide pixel-level boundary precision with weaker open-ended semantic recall. Auditing this division of labor across Ref-L4 Objects365, ReasonSeg, and RefCOCOg (\cref{app:exploration}) shows that this semantic-versus-spatial tension persists when moving from VLM-SAM pairing to compact specialists paired with 32B generalists, motivating each design choice in \cref{sec:method}.

\begin{figure*}[t]
    \centering
    \includegraphics[width=\textwidth]{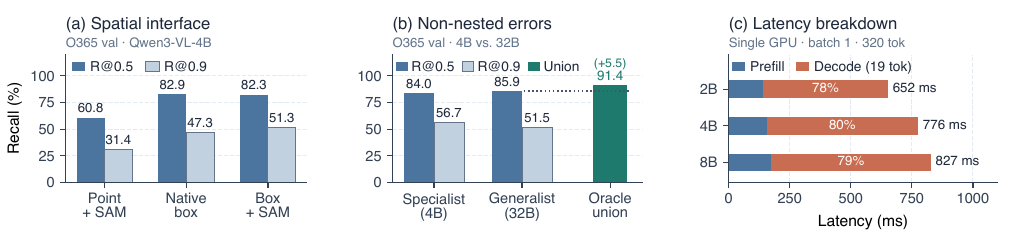}
    \caption{\textbf{Empirical foundations behind preservation-first adjudication (development splits).} (a)~On Ref-L4 O365 val ($n=1500$), point prompting omits object extent while box-prompted SAM2.1-L improves strict Recall@0.9. (b)~Reference specialist and 32B generalist errors are strongly non-nested (all six 2B--4B configurations in \cref{tab:family_union_history}). (c)~Sequential coordinate decoding dominates single-GPU batch-1 latency.}
    \label{fig:empirical_principles}
\end{figure*}

\subsection{Cross-Scale Complementarity Exceeds Scale Gaps}
\label{sec:diag_complement}
Pairing six heterogeneous 2B--4B specialist configurations (WeVisOne-VL-4B/2B, Xiaomi-Lens-0, LocateAnything-3B, Sa2VA-4B, and Qwen3-VL-4B; five model families) with Qwen3-VL-32B+SAM2.1-L on O365 validation ($n=1500$; \cref{fig:empirical_principles}b, \cref{tab:family_union_history}) yields a union upper bound of 89.5\%--92.0\% Recall@0.5, exceeding standalone 32B (85.93\%) by 3.6--6.1 points. On held-out O365 test ($n=1500$), WeVisOne-VL-4B (84.87\%) and 32B+SAM2.1-L (84.73\%) nearly tie on loose recall yet reach a 91.7\% union upper bound (+6.8 points over the better single model). Their strengths are orthogonal: WeVisOne-VL-4B leads in strict localization, reaching 55.73\% vs.\ 51.60\% R@0.9 with higher conditional precision (65.7\% vs.\ 60.9\% with SAM2.1-L), and produces stronger held-out ReasonSeg masks (69.81 vs.\ 65.97 gIoU), whereas 32B resolves harder open-vocabulary semantics. This non-nested gap persists even on frontier \texttt{Qwen3.8-Flash-Next} (92.20\% O365 and 54.59\% GUI unions; \cref{tab:cross_domain}).

\subsection{Destructive Escalation and Unguarded Self-Refinement}
\label{sec:diag_destructive}
Because errors are non-nested, unguarded overwriting degrades accuracy across three distinct regimes:
\begin{itemize}
\setlength{\itemsep}{2pt}
\item \textbf{Blind cascade overwriting.} On one-sided conflicts $\mathcal{D}_\oplus$ (where exactly one model is correct), overwriting helps only while generalist accuracy $q_{\text{strong}}$ exceeds 50\% (\cref{prop:dominance}). On held-out O365 test, $q_{\text{strong}}$ on disagreement conflicts ($\text{IoU}<0.7$) declines monotonically from 85.1\% (11\% calls) to 51.0\% (100\% calls; 49.5\% across all $\mathcal{D}_\oplus$). Consequently, blind overwriting peaks near 20\% on R@0.5 (87.33\%, while R@0.9 peaks at 10\%--15\% at 56.07\%) and collapses back to 84.73/51.60 at full recovery (\cref{fig:teaser,sec:exp_main}). An independent Xiaomi-Lens-0 to Qwen3.5-9B pair reproduces this decline: generalist accuracy on conflicts drops from 70.5\% at 10\% calls to 50.8\% at 100\%, and blind overwriting falls from 84.40\% (15\% budget) to 83.07\% (100\%; \cref{app:cross_family}).
\item \textbf{Iterative visual-feedback refinement.} Across three rounds of blind self-refinement on 283 hard O365 validation queries (\cref{tab:e16_iter}), Qwen3.5-9B+SAM2.1-L drifts downward from 73.85\% to 72.44\%, whereas guarding edits with a pairwise judge lifts 32B from 76.68\% to 79.15\% by blocking harmful rewrites.
\item \textbf{Counterfactual overlay and single-crop zoom.} Prompting a frozen 4B VLM to regenerate after marking its initial box negative fixes 26.8\% of wrong boxes but corrupts 26.0\% of initially correct ones (label-free stopping nets only +1.54 points at $1.46\times$ cost; \cref{app:verification_studies}). Single-crop re-grounding helps tiny O365 targets ($<0.5\%$ image area) yet degrades ReasonSeg in both tested setups by discarding global context.
\end{itemize}

\subsection{Decoupling Geometric Precision from Semantic Recognition}
\label{sec:diag_geometry}
Controlled spatial-interface audits (\cref{fig:empirical_principles}a, \cref{app:spatial_studies}) explain why cooperating models must exchange complete boxes and masks without autoregressive verification. First, point prompts omit object extent: although 4B points hit ground-truth boxes on 85\%--97\% of O365 val queries, point-prompted SAM2.1-L drops to 60.8\% R@0.5, whereas box-prompted SAM2.1-L (0.217B, 40.6\,ms) retains 82.3\% R@0.5, lifts strict R@0.9 to 51.3\%, and raises ReasonSeg val from 45.5 to 68.3 gIoU. Second, standalone detectors (Grounding DINO-B: 99.4\% top-100 recall, 64.9\% top-1) and text-prompted segmenters (SAM3: 22.4 gIoU on ReasonSeg) lack compositional reasoning (\cref{app:spatial_studies}). Third, sequential decoding of 19 coordinate tokens dominates batch-1 single-GPU latency (78\%--80\%; \cref{fig:empirical_principles}c), motivating single-prefill verification (298.0\,ms across both views) over multi-token generative critiques.

\subsection{Miscalibrated Confidence and Slot Bias}
\label{sec:diag_calib}
On held-out O365 test, specialist token log-probabilities, negative entropy, and CLIP/SigLIP~\citep{radford2021learning,zhai2023sigmoid} similarities achieve only 0.53--0.60 AUROC (\cref{sec:exp_calib}) because grounding failures are frequently confident same-class distractors rather than low-probability guesses. A single-prefill VLM Yes/No verifier raises held-out AUROC to 0.734, yet raw log-odds exhibit a strong positive prior (77.8\% positive on O365 validation), stalling 1-parameter temperature scaling at 0.120 mean ECE across five specialist configurations (four families; 0.1738 on held-out native-box O365 test; \cref{tab:calibration}). Finally, pairwise visual judging exhibits slot and color bias~\citep{zheng2023judging,wang2024large}, is not automatically reliable for every recovery model (Qwen3.5-9B self-judging scores only 41.5\%--45.3\% on Xiaomi-Lens-0 validation conflicts; \cref{app:cross_family}), and degrades on tiny 4K GUI targets when thick inner borders occlude candidate interiors under sparse full-frame token allocation (\cref{sec:exp_cross_domain}). These failure modes motivate Platt calibration, finite-sample CRC, slot-swapped comparison, crop-pair rendering, and validation gating.

\section{Method}
\label{sec:method}
\label{sec:problem}

\begin{figure*}[t]
    \centering
    \includegraphics[width=\textwidth]{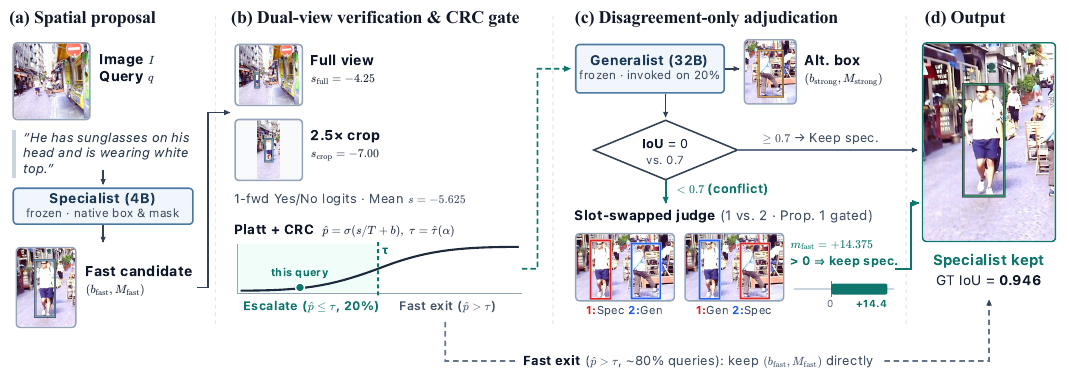}
    \caption{\textbf{\method\ decouples spatial prediction, decoding-free dual-view verification, and preservation-first adjudication.} (a)~An initial predictor (specialist in Setting~A; warm-KV generalist in Setting~B) proposes $(b_{\text{fast}}, M_{\text{fast}})$. (b)~Stage~1 averages Yes/No log-odds over full and $2.5\times$ crop views, Platt-calibrates them, and gates escalation by budget or CRC. (c)~Stage~2 queries the alternative; agreement ($\text{IoU}\ge 0.7$) keeps the initial box, while conflicts use slot-swapped adjudication. (d)~O365 query 5780: recovery triggers at 20\% and preserves the specialist box (IoU 0.946).}
    \label{fig:method}
\end{figure*}

\subsection{Problem Formulation and Overview}
Given an image $I$ and referring expression $q$, an initial predictor $f_{\text{fast}}$ produces a candidate $y_{\text{fast}}=(b_{\text{fast}}, M_{\text{fast}})$ for every query, while a recovery predictor $f_{\text{strong}}$ can generate an alternative $y_{\text{strong}}=(b_{\text{strong}}, M_{\text{strong}})$ upon request. Both predictors remain frozen and communicate strictly through native boxes and masks. Let $\pi(I, q, b_{\text{fast}}) \in \{0, 1\}$ denote the escalation gate and $\phi$ denote the candidate selector invoked when $\pi=1$. Under a validation-frozen nominal budget $\rho$, our objective maximizes expected localization utility $u$ (box Recall@0.5/0.9 or LISA~\citep{lai2024lisa} mask IoU):
\begin{equation}
\max_{\pi,\phi}\;\mathbb{E}\big[(1-\pi)\,u(y_{\text{fast}}) + \pi\,u(y_{\phi})\big]
\quad\text{s.t.}\quad \mathbb{E}[\pi] \le \rho.
\label{eq:obj}
\end{equation}
\Cref{eq:obj} separates \emph{acquiring} an alternative ($\pi$) from \emph{accepting} it ($\phi$) and is \emph{role-symmetric}: it covers both offline grounding (\textbf{Setting~A}: compact specialist$\to$generalist) and online warm-KV agents (\textbf{Setting~B}: always-on generalist$\to$compact tool). Standard \emph{overwrite-first} cascades fix $\phi \equiv y_{\text{strong}}$, whereas \emph{preservation-first selection} defaults to $y_{\text{fast}}$ unless validated evidence favors $y_{\text{strong}}$ (\cref{fig:method}). \textbf{Stage~1 (when to ask)} scores $b_{\text{fast}}$ on full and $2.5\times$ crop views via $f_{\text{ver}}$ and escalates below a calibrated budget or CRC threshold. \textbf{Stage~2 (whom to trust)} queries $f_{\text{strong}}$, keeps $y_{\text{fast}}$ on box agreement, and compares conflicts in swapped order when validated.

\subsection{Stage 1: Calibrated Dual-View Verification and Gating}
\paragraph{1-forward dual-view verification.}
Following Jev-style typed decisions~\citep{weng2026jev,subramanian2026jev}, a frozen verifier $f_{\text{ver}}$ renders $b_{\text{fast}}$ onto the full image $I_{\text{full}}$ (global relations and distractors) and a $2.5\times$ context crop $I_{\text{crop}}$ centered on $b_{\text{fast}}$ (small or occluded targets). One prefill forward pass per view (298.0\,ms total on a single GPU, $\sim 149$\,ms/view, no decoding) yields next-token log-odds over 12 Yes/No variants $(\mathcal{Y}, \mathcal{N})$:
\begin{equation}
\begin{aligned}
s &= \tfrac{1}{2}(s_{\text{full}} + s_{\text{crop}}), \\
s_v &= \log\textstyle\sum_{t\in\mathcal{Y}} e^{z_t(I_v, q)} - \log\textstyle\sum_{t\in\mathcal{N}} e^{z_t(I_v, q)},
\end{aligned}
\label{eq:verify}
\end{equation}
where $v \in \{\text{full}, \text{crop}\}$ and $z_t(I_v, q)$ denotes the next-token logit for candidate response token $t$.

\paragraph{Platt calibration and Conformal Risk Control.}
To remove the positive-prior bias (\cref{sec:diag_calib}), we fit 2-parameter Platt scaling~\citep{platt1999probabilistic} on labeled validation queries, $\hat{p} = \sigma(s/T + b)$ ($T>0$), and escalate iff $\hat{p} \le \tau$ (monotone Platt preserves budget ranking while calibrating risk). Under nominal budget $\rho$, $\tau$ is frozen to the $\rho$-quantile of validation scores. To bound the unconditional joint false-accept risk $R(\tau) = \mathbb{E}[\mathbb{I}[s > \tau]\,\ell(b_{\text{fast}}, b^*)]$ (not conditional error given exit) for $\ell \in [0,1]$, finite-sample Conformal Risk Control (CRC)~\citep{angelopoulos2024conformal} calibrates directly on raw score $s$ (\cref{app:proofs}) over $n$ queries:
\begin{equation}
\hat{\tau}(\alpha) = \inf\left\{\tau : \frac{n}{n+1}\widehat{R}_n(\tau) + \frac{1}{n+1} \le \alpha\right\},
\label{eq:crc_main}
\end{equation}
guaranteeing $\mathbb{E}[R(\hat{\tau}(\alpha))] \le \alpha$ under exchangeability, with shift degradation at most $d_{\text{TV}}(P,Q)$ (\cref{prop:crc}).

\subsection{Stage 2: Selective Recovery and Slot-Swapped Adjudication}
\begin{table*}[t]
\centering
\caption{\textbf{Held-out main comparison against single models and external overwrite-first / regeneration baselines.} Specialists emit native boxes/masks; box-only VLMs use SAM2.1-L. External baselines (FrugalGPT/RouteLLM~\citep{chen2023frugalgpt,ong2024routellm}, AutoFocus~\citep{yao2026autofocus}, GroundCascade~\citep{phoulady2026groundcascade}) are re-implemented on the same frozen 4B + 32B pair under identical val-frozen budgets (ablations in \cref{tab:ablation}). ``32B calls'' is the fraction triggering $\ge 1$ 32B recovery (ranked only among collaborative systems). Best \textbf{bold}, second \second{underlined} (upper bound unranked); ReasonSeg uses first-text ($n{=}777$). $^\dagger$3-tier also calls 9B on 22.4\%/21.2\%.}
\label{tab:main}
\footnotesize
\renewcommand{\arraystretch}{1.05}
\setlength{\tabcolsep}{4pt}
\begin{tabular*}{\textwidth}{@{\extracolsep{\fill}}lcccccc@{}}
\toprule
& \multicolumn{2}{c}{\textbf{32B calls (\%)}\,\down} & \multicolumn{2}{c}{\textbf{Ref-L4 O365 test}} & \multicolumn{2}{c}{\textbf{ReasonSeg test}} \\
\cmidrule(lr){2-3}\cmidrule(lr){4-5}\cmidrule(l){6-7}
\textbf{Method} & O365 & RS & R@0.5\,\up & R@0.9\,\up & gIoU\,\up & cIoU\,\up \\
\midrule
\grouprow{7}{Single models (frozen backbones; dev splits in \cref{tab:single_models})} \\
Xiaomi-Lens-0 (4B)~\citep{xiaomilens} & 0.0 & 0.0 & 82.9 & 49.3 & 69.3 & \best{68.4} \\
Qwen3.5-9B+SAM2.1-L & 0.0 & 0.0 & 83.1 & 51.8 & 64.7 & 54.2 \\
WeVisOne-VL-4B \emph{(fast specialist)} & 0.0 & 0.0 & 84.9 & 55.7 & 69.8 & 60.6 \\
Qwen3-VL-32B+SAM2.1-L \emph{(slow generalist)} & 100.0 & 100.0 & 84.7 & 51.6 & 66.0 & 55.5 \\
\midrule
\grouprow{7}{Overwrite-first and regeneration baselines (same frozen 4B + 32B pair)} \\
Frugal/RouteLLM-style, 20\% & 20.7 & 20.5 & 87.2 & 56.1 & 70.2 & 62.0 \\
Frugal/RouteLLM-style, 50\% & 52.6 & 44.9 & 86.1 & 53.7 & 70.2 & 63.1 \\
AutoFocus-style (zoom-in), 20\% & 22.4 & 21.2 & 85.7 & 56.1 & 69.3 & 61.3 \\
GroundCascade-style, 20\% & 22.4 & 21.2 & 87.2 & \second{56.9} & 71.2 & 61.8 \\
GroundCascade-style, 50\% & 53.9 & 48.4 & 87.3 & 56.3 & 70.6 & 61.7 \\
\midrule
\grouprow{7}{\method\ (ours, preservation-first adjudication)} \\
\oursrow \textbf{\method} (2-tier, 20\% budget) & 22.4 & 21.2 & \second{87.4} & \best{57.1} & \second{71.3} & 62.7 \\
\oursrow \textbf{\method} (2-tier, 50\% budget) & 53.9 & 48.4 & \best{87.5} & 56.6 & \best{71.5} & \second{63.7} \\
\oursrow \textbf{\method\ 3-tier} (4B$\to$9B$\to$32B, 20\%) & \best{8.3}$^\dagger$ & \best{13.1}$^\dagger$ & \best{87.5} & \second{56.9} & 70.9 & 60.3 \\
\midrule
\textit{Union upper bound (4B$\cup$32B / 3-tier)} & \textit{100.0} & \textit{100.0} & \textit{91.7 / 93.0} & \textit{65.0 / 67.8} & \textit{78.7 / 80.8} & \textit{73.2 / 77.0} \\
\bottomrule
\end{tabular*}
\end{table*}

When $\pi=1$, $f_{\text{strong}}$ generates $(b_{\text{strong}}, M_{\text{strong}})$. Rather than overwriting $b_{\text{fast}}$ blindly, conflict resolution is governed by the following exact decomposition:
\begin{proposition}[Adjudication decomposition]
\label{prop:dominance}
For binary correctness $Y_{\text{fast}}, Y_{\text{strong}}\in\{0,1\}$ (e.g., $\text{IoU}\ge 0.5$ or Point-in-Box) on escalated queries $\mathcal{E}=\{\pi=1\}$, let $\mathcal{D}_{\oplus}=\mathcal{E}\cap\{Y_{\text{fast}}\neq Y_{\text{strong}}\}$, $\mathcal{A}=\{\text{IoU}(b_{\text{fast}}, b_{\text{strong}})\ge 0.7\}$, $q_{\text{strong}}^{\mathcal{S}}=\mathbb{P}(f_{\text{strong}}\text{ correct}\mid \mathcal{D}_{\oplus}\cap\mathcal{S})$, $q_{\text{fast}}^{\mathcal{S}}=1-q_{\text{strong}}^{\mathcal{S}}$, and $p_{\text{judge}}=\mathbb{P}(\text{selector correct}\mid \mathcal{D}_{\oplus}\cap\mathcal{A}^c)$ (with zero-probability events assigned $0$). Over blind overwriting, preservation plus adjudication changes overall accuracy by
\[\Delta = \mathbb{P}(\mathcal{D}_{\oplus}\cap\mathcal{A})(q_{\text{fast}}^{\mathcal{A}}-q_{\text{strong}}^{\mathcal{A}}) + \mathbb{P}(\mathcal{D}_{\oplus}\cap\mathcal{A}^c)(p_{\text{judge}}-q_{\text{strong}}^{\mathcal{A}^c}),\]
beating both models on $\mathcal{D}_{\oplus}\cap\mathcal{A}^c$ iff $p_{\text{judge}} > \max(q_{\text{fast}}^{\mathcal{A}^c}, q_{\text{strong}}^{\mathcal{A}^c})$ (proof in \cref{app:proofs}).
\end{proposition}

\paragraph{Agreement preservation and slot-swapped pairwise judging.}
If $\text{IoU}(b_{\text{fast}}, b_{\text{strong}}) \ge 0.7$, we bypass judging and keep $y_{\text{fast}}$ (94.2\% of O365 test and 96.9\% of RefCOCOg one-sided R@0.5 conflicts have $\text{IoU}<0.7$). When one model emits an empty box, we fall back to the non-empty box; across all escalated O365 test disagreements ($\text{IoU}<0.7$), 95.5\% have two valid boxes and run pairwise judging. Otherwise, we draw Box~1 (red) and Box~2 (blue) on one image and read 1-forward choice logits $m(b_1, b_2) = \log\sum_{t\in\mathcal{T}_1}e^{z_t} - \log\sum_{t\in\mathcal{T}_2}e^{z_t}$ under both slot assignments~\citep{zheng2023judging,wang2024large}:
\begin{equation}
m_{\text{fast}} = \tfrac{1}{2}\big(m(b_{\text{fast}}, b_{\text{strong}}) - m(b_{\text{strong}}, b_{\text{fast}})\big).
\label{eq:jev}
\end{equation}
\method\ preserves $y_{\text{fast}}$ iff $m_{\text{fast}} > 0$. Reusing $f_{\text{strong}}$ as judge adds no extra weights and runs on at most 8.7\% of O365 queries at 20\% nominal budget (585.5\,ms per judged query; $\sim 51$\,ms amortized per query).

\paragraph{Validation gate, verifier reuse, fallback, and 3-tier recovery.}
Once per model pair and domain, we evaluate candidate selector modes $\texttt{mode}\in\{\text{self}, \text{compact-pair}, \text{crop-pair}, \text{reuse}\}$ on the full labeled validation split via \cref{prop:dominance}. We select the highest-utility mode that strictly beats blind overwriting, breaking ties toward lower cost, and freeze that single mode across all budgets $\rho$; if no mode beats blind overwriting, we fall back to $\texttt{mode}=\text{none}$ (\cref{alg:router}). On O365 validation, 32B self-judging outperforms blind overwriting by 1.60 points, whereas Qwen3.5-9B self-judging fails at 41.5\%--45.3\% and automatically triggers verifier reuse. On target-domain validation splits, this gate activates adjudication on RoboRefIt and Dense GUI crop-pair, triggers fallback on both full-frame GUI failures, and selects Arm~C on MoE GUI (where test gains stem from preservation; \cref{sec:exp_cross_domain}). Recovery also extends to a three-tier cascade ($4\text{B}\to 9\text{B}\to 32\text{B}$) that invokes 32B only on disagreements via three-way geometric majority voting (\cref{app:alg,tab:e16_cascade}).

\section{Experiments}
\label{sec:exp}

\paragraph{Setup.}
We fit Platt parameters $(T, b)$ and thresholds $\tau$ on validation splits (Ref-L4 O365 val, $n=1500$~\citep{chen2024refl4,shao2019objects365}; ReasonSeg val, 196 first-text~\citep{lai2024lisa}) and freeze them on held-out O365 test ($n=1500$), ReasonSeg test ($n=777$), and RefCOCOg val ($n=4896$~\citep{mao2016generation}). Metrics are Recall@0.5/0.9, mask gIoU/cIoU, Point-in-Box, and 10-bin ECE; box-only VLMs use SAM2.1-L~\citep{ravi2024sam2}. Our reference verifier is frozen Qwen3-VL-4B~\citep{qwen3vl2025}, with compact alternatives in \cref{tab:frontier_verifiers}; full paired tests and bootstrap intervals appear in \cref{app:paired_reference,app:budget_detail,app:cross_family}.

\subsection{Cross-Benchmark Main Results}
\label{sec:exp_main}
\begin{figure*}[t]
\centering
\IfFileExists{figs/fig3_budget.pdf}{\includegraphics[width=\textwidth]{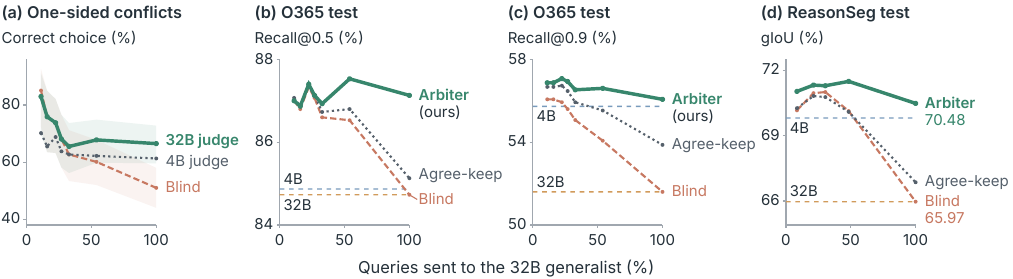}}{\includegraphics[width=\textwidth]{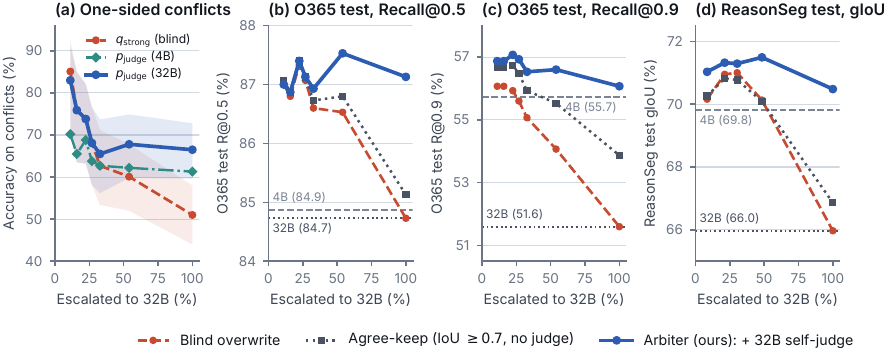}}
\caption{\textbf{Preservation-first adjudication prevents destructive escalation across all budgets.} (a)~Generalist ($q_{\text{strong}}$) vs.\ judge ($p_{\text{judge}}$) accuracy on escalated one-sided conflicts ($\text{IoU}<0.7$). (b--d)~Held-out O365 loose/strict recall and ReasonSeg mask quality vs.\ realized 32B call rate (\cref{app:budget_detail}).}
\label{fig:crossover}
\end{figure*}
\Cref{tab:main} compares \method\ against standalone backbones and three external paradigms on the same frozen 4B and 32B pair under identical validation-frozen budgets (ablations in \cref{tab:ablation}; qualitative masks in \cref{app:qual}). At the 20\% nominal budget (22.4\% realized O365 calls), \method\ reaches 87.40\% Recall@0.5 and 57.07\% Recall@0.9 on O365 test, significantly outperforming both reference single models (\cref{app:paired_reference}). On ReasonSeg test, it achieves 71.32 gIoU at 20\% and 71.49 at 50\%, surpassing both reference models in gIoU (while Xiaomi-Lens-0 reaches higher standalone cIoU at 68.4 due to cumulative mask area).

Comparing against external paradigms clarifies where each stage helps:
(1)~\emph{Learned \& net-gain routing} (\cref{tab:r8_netgain}): Table~\ref{tab:main} Frugal/RouteLLM-style 5-feature blind deferral drops to 86.07\% at 50\% ($p{=}0.0038$, 1,168-image CI $+0.46$ to $+2.47$); 16-feature routers trained on expected net gain $\Delta u$ never significantly beat dual-view gating ($p{\ge}0.11$), and net-gain blind auto-stopping ($\hat{\Delta u}{>}0$) still collapses to 85.80\% ($p{=}0.026$).
(2)~\emph{Zoom-in regeneration} (AutoFocus-style $2.5\times$ crop) loses global context, falling to 85.73\% on O365 and 69.33 gIoU on ReasonSeg.
(3)~\emph{Union-crop regeneration} (GroundCascade-style $1.25\times$ crop on disagreements) ties \method\ at 20\% ($p>0.7$), yet needs an extra 32B decode per conflict and trails at 50\% on ReasonSeg by 0.89 gIoU.
(4)~\emph{Marginal-utility reversal} (\cref{tab:ablation,tab:marginal_slices,fig:crossover}): disjoint slices $[0,20\%]$, $(20\%,50\%]$, $(50\%,100\%]$ show gains concentrate in the lowest 20\% (+11.31 O365 R@0.5, +7.09 ReasonSeg gIoU). On higher slices, blind overwriting degrades while judging rescues +2.96--3.04 O365 and +3.66--6.11 ReasonSeg gIoU. Relaxing \cref{alg:router}'s single-mode freeze (\cref{tab:expanded_gate}) picks 0\,GB \texttt{reuse} at O365 20\% (87.53\%) and \texttt{swap} at 50--100\%.
Zero-shot O365 thresholds on RefCOCOg val pass seven of eight preregistered checks (\cref{app:budget_detail}), reaching 91.5\% R@0.5 at 20\% and 91.6\% at 100\% without retuning.
\begin{table*}[t]
\centering
\caption{\textbf{Ablation at a val-frozen 20\% budget} (WeVisOne-4B $\to$ Qwen3-VL-32B+SAM2.1-L; ReasonSeg first-text, $n=196/777$). Random gating averages 100 seeds. Dual-view verifier reuse reaches $87.20/57.33$ (O365 val) and $87.53/56.60$ (test, $p=0.83$ vs.\ 32B judge; \cref{app:cross_family}). ReasonSeg val has $\sim 1$ gIoU noise.}
\label{tab:ablation}
\footnotesize
\renewcommand{\arraystretch}{0.96}
\setlength{\tabcolsep}{3pt}
\begin{tabular*}{\textwidth}{@{\extracolsep{\fill}}lcccccccc@{}}
\toprule
& \multicolumn{2}{c}{\textbf{O365 val}} & \multicolumn{2}{c}{\cellcolor{gray!12}\textbf{O365 test}} & \multicolumn{2}{c}{\textbf{ReasonSeg val}} & \multicolumn{2}{c}{\cellcolor{gray!12}\textbf{ReasonSeg test}} \\
\cmidrule(lr){2-3}\cmidrule(lr){4-5}\cmidrule(lr){6-7}\cmidrule(l){8-9}
\textbf{Variant} & @0.5 & @0.9 & @0.5 & @0.9 & gIoU & cIoU & gIoU & cIoU \\
\midrule
Fast specialist only & 84.00 & 56.67 & 84.87 & 55.73 & 76.48 & 68.02 & 69.81 & 60.55 \\
Slow generalist only & 85.93 & 51.53 & 84.73 & 51.60 & 72.82 & 65.53 & 65.97 & 55.45 \\
\midrule
Random gate instead of semantic gate & 84.72 & 56.74 & 85.40 & 55.80 & 76.53 & 69.13 & 69.93 & 61.29 \\
Global view only ($I_{\text{full}}$) & 86.53 & 57.40 & 86.80 & 56.60 & 76.22 & 70.98 & 71.20 & 62.65 \\
Crop view only ($I_{\text{crop}}$) & 86.87 & \best{57.53} & 86.67 & 56.60 & 76.69 & 72.50 & 71.29 & 62.72 \\
Blind overwrite instead of judging & 87.00 & 56.00 & 87.33 & 55.93 & 75.87 & 70.75 & 70.95 & 61.91 \\
Keep fast iff IoU $\ge 0.7$, else 32B (no judge) & \best{87.07} & 57.13 & \best{87.40} & 56.73 & 76.11 & 71.86 & 70.82 & 60.81 \\
4B judge instead of 32B self-judge & 86.73 & 57.47 & 87.13 & 56.67 & 76.54 & 72.06 & 71.07 & 61.97 \\
Single judge pass, red = fast & \best{87.07} & 57.27 & 87.33 & 56.93 & 76.91 & 72.56 & 71.30 & 62.48 \\
Single judge pass, red = 32B & 86.87 & 57.47 & \best{87.40} & 56.93 & \best{77.30} & \best{72.68} & \best{71.67} & \best{62.74} \\
\oursrow \textbf{\method} (dual view, 32B swap-averaged self-judge) & 87.00 & 57.47 & \best{87.40} & \best{57.07} & 77.13 & 72.52 & 71.32 & 62.72 \\
\bottomrule
\end{tabular*}
\end{table*}

\subsection{Cross-Family Generalization and Compute / Memory Frontier}
\label{sec:exp_pareto}
\begin{table*}[!t]
\centering
\caption{\textbf{Complete cross-domain, bidirectional (Setting~A vs.\ B), and frontier API-served (\texttt{Qwen3.8-Flash-Next}) matrix.} Val $q_s/p_J$ ($20\%$ val) gates adjudication across Ref-L4 O365 ($n{=}1500$), RoboRefIt TestB ($n{=}1600$), and 4K ScreenSpot-Pro ($n{=}1264$). Full-frame 4K judging fails ($^\dagger$fallback); $\le 1280$-tok \textbf{crop-pair} (\cref{tab:gui_causal}) passes Dense 4B (\textbf{40.11}, $p{=}1.6{\times}10^{-5}$) and all Setting~B pairs. $^\ddagger$Val $q_s{=}p_J{=}64.1\%$ selects agree-only; O365 Qwen3.8 peaks at \textbf{87.27/56.47} at 37.3\% calls (\cref{tab:bidirectional_frontier}).}
\label{tab:cross_domain}
\footnotesize
\setlength{\tabcolsep}{2.2pt}
\renewcommand{\arraystretch}{0.98}
\begin{tabular*}{\textwidth}{@{\extracolsep{\fill}}l c c c c c c c c@{}}
\toprule
\textbf{Domain / Pair (Judge / Mode)} & \textbf{Init.} & \textbf{Recov.} & \textbf{Union} & \textbf{Val $q_s/p_J$} & \textbf{Gate} & \textbf{Blind@50} & \textbf{Ours @50} & \textbf{Ours @100} \\
\midrule
\grouprow{9}{Natural Scenes: Ref-L4 O365 Test (WeVisOne-4B $\leftrightarrow$ Qwen3-VL-32B+SAM; R@0.5/0.9, $n{=}1500$)} \\
\textit{Set.\,A:} 4B $\to$ 32B (32B) & 84.87/55.73 & 84.73/51.60 & 91.67 & 58.5 / \textbf{70.5} & \textbf{Pass} & 86.53/54.07 & \textbf{87.53/56.60} & \textbf{87.13/56.07} \\
\textit{Set.\,B:} 32B $\to$ 4B (32B) & 84.73/51.60 & 84.87/55.73 & 91.67 & 41.5 / \textbf{70.5} & \textbf{Pass} & 84.93/54.47 & \textbf{85.60/52.73} & \textbf{86.73/53.80} \\
\midrule
\grouprow{9}{Robot Tabletop Manipulation: RoboRefIt TestB (WeVisOne-4B; R@0.5/0.9, $n{=}1600$, 0-GB 4B judge)} \\
\textit{Set.\,A:} 4B $\to$ 32B+SAM (4B) & 80.38/65.00 & 87.75/71.06 & 92.19 & 75.4 / \textbf{79.7} & \textbf{Pass} & 86.50/70.19 & \textbf{87.75/70.81} & \textbf{89.31/71.88} \\
\textit{Set.\,A:} 4B $\to$ Qwen4-35B (4B) & 80.38/65.00 & 85.69/57.00 & 92.50 & 81.3 / \textbf{84.0} & \textbf{Pass} & 85.81/62.00 & \textbf{87.00/68.44} & \textbf{88.56/69.56} \\
\textit{Set.\,B:} Qwen4 $\to$ 4B (4B) & 85.69/57.00 & 80.38/65.00 & 92.50 & 18.7 / \textbf{84.0} & \textbf{Pass} & 83.31/61.94 & \textbf{88.25/64.06} & \textbf{88.56/69.56} \\
\midrule
\grouprow{9}{Desktop GUI: 4K ScreenSpot-Pro (Qwen3-VL-4B; Point-in-Box, $n{=}1264$, matched $\le 1280$-tok judge)} \\
\textit{Set.\,A:} 4B $\to$ 32B (4B, full) & 34.89 & 36.31 & 46.44 & 53.0 / 47.0 & \textit{Fail} & 38.92 & 38.92$^\dagger$ & 36.31$^\dagger$ \\
\oursrow \textit{Set.\,A:} 4B $\to$ 32B (4B, \textbf{crop}) & 34.89 & 36.31 & 46.44 & 53.0 / \textbf{66.7} & \textbf{Pass} & 38.92 & \textbf{39.56} & \textbf{40.11} \\
\textit{Set.\,A:} 4B $\to$ Qwen4 (full) & 34.89 & 42.72 & 53.09 & 57.1 / 48.4--49.5 & \textit{Fail} & 42.80 & 42.80$^\dagger$ & 42.72$^\dagger$ \\
\textit{Set.\,B:} 32B $\to$ 4B (4B, crop) & 36.31 & 34.89 & 46.44 & 47.0 / \textbf{68.2} & \textbf{Pass} & 39.16 & \textbf{39.72} & \textbf{40.27} \\
\textit{Set.\,B:} Qwen4 $\to$ 4B (4B, crop) & 42.72 & 34.89 & 53.09 & 42.9 / \textbf{71.4} & \textbf{Pass} & 43.43 & \textbf{45.25} & \textbf{44.07} \\
\midrule
\grouprow{9}{Frontier API-Served Scaling (\texttt{Qwen3.8-Flash-Next}, API recovery)} \\
O365: 4B $\to$ Qwen3.8 (agree) & 84.87/55.73 & 85.93/51.80 & \textbf{92.20} & --- & \textbf{Agree} & 87.00/53.53 & \textbf{86.93/56.13} & 85.93/\textbf{55.07} \\
GUI: 4B $\to$ Qwen3.8 (4B crop) & 34.89 & 45.49 & \textbf{54.59} & 64.1 / 64.1 & \textit{Agree}$^\ddagger$ & 45.25 & 45.25 & \textbf{45.81} \\
\bottomrule
\end{tabular*}
\end{table*}

\paragraph{Cross-family replication and verifier reuse.}
Beyond six 2B--4B specialists on O365 val (\cref{tab:family_union_history}), Xiaomi-Lens-0 replicates \method\ on two recovery backbones (\cref{app:cross_family}). With Qwen3.5-9B on O365 test, \cref{prop:dominance} flags unreliable 9B self-judging on val and switches to verifier reuse, lifting 100\% R@0.5 from 83.07\% to 85.47\%. With Qwen3-VL-32B on ReasonSeg test, 0-GB 4B judging beats both singles in gIoU across all budgets, reaching 70.79 at 50\% and 69.99 vs.\ 65.97 blind at 100\%.

\paragraph{Generalist-tier demand and serving.}
Across all 1,500 O365 test queries, compact hosting (measured two-model \texttt{bf16} weights: 18.67\,GB alloc) cuts estimated generalist-tier GPU time $4.0\times$ (497.2 vs.\ 1,993.1\,ms/query, 0.502$\to$2.011 QPS; \cref{tab:latency}), while three-tier routing cuts demand $12.1\times$ (\cref{tab:e16_cascade}). In live batched serving (100 O365 images), the 4B verifier scales from 1.48 QPS ($B{=}1$) to 6.47 QPS ($B{=}8$, 154.5\,ms amortized, 10.10\,GB peak). Because WeVisOne-4B's official decoder dominates serial runtime (P50 1.81\,s), we claim no single-query speedup without dedicated decoder acceleration.

\subsection{Calibration, Finite-Sample CRC, and Ablations}
\label{sec:exp_calib}
\begin{table}[t]
\centering
\vspace{-4pt}
\caption{\textbf{5-fold CV calibration across 5 specialist configs (4 families)} on Ref-L4 O365 ($n{=}1500$). Platt cuts mean ECE $\sim 10\times$ across all tested families (best \textbf{bold}, second \second{underlined}).}
\label{tab:calibration}
\scriptsize
\renewcommand{\arraystretch}{1.04}
\setlength{\tabcolsep}{1.8pt}
\begin{tabular*}{\linewidth}{@{\extracolsep{\fill}}lcccc@{}}
\toprule
\textbf{Fast Specialist} & \textbf{AUROC}\,\up & \textbf{Raw}\,\down & \textbf{TS}\,\down & \textbf{Platt}\,\down \\
\midrule
WeVisOne-VL-4B & \second{0.740} & 0.1714 & \second{0.1511} & \best{0.0122} \\
WeVisOne-VL-2B & \best{0.741} & 0.1773 & \second{0.1353} & \best{0.0177} \\
Xiaomi-Lens-0 (4B) & 0.679 & 0.1880 & \second{0.1559} & \best{0.0266} \\
LocateAnything-3B & 0.717 & 0.1970 & \second{0.1096} & \best{0.0199} \\
Sa2VA-4B & 0.718 & 0.2218 & \second{0.0456} & \best{0.0168} \\
\midrule
\oursrow \textbf{Mean (5 configs, CV)} & \textbf{0.719} & 0.1911 & \second{0.1195} & \best{0.0186} \\
\midrule
WeVisOne-4B (test) & 0.734 & 0.1852 & \second{0.1738} & \best{0.0175} \\
\bottomrule
\end{tabular*}
\vspace{-4pt}
\end{table}

\paragraph{Platt calibration and deployed-protocol CRC.}
Across five specialists on O365 val (\cref{tab:calibration}), 2-parameter Platt cuts mean CV ECE $10.3\times$ (0.1911 to 0.0186, vs.\ 0.1195 TS) and deployed native-box test ECE $10.6\times$ (0.1852 to 0.0175); 3--5-parameter heads shift AUROC $<0.004$ (\cref{app:crc_tables}). Native-box CRC (\cref{eq:crc_main,tab:crc_full}) meets all five O365 levels (87.40/57.07 at $\alpha=0.08$, risk 0.0733); under ReasonSeg shift, $\alpha=0.05$ holds and looser levels exceed $\alpha$ by 0.011--0.049 ($d_{\text{TV}}$ in \cref{prop:crc} is unestimated).

\paragraph{Mechanism ablations.}
At 20\% on O365 (\cref{tab:ablation,tab:routing_baselines}), random gating loses 2.00 points and single views lose 0.60--0.73. Dual-view beats token-prob, entropy, and CLIP/SigLIP by 0.13--0.21 AUROC and 1.13--2.27 R@0.5; 0-GB self-verification reaches 0.707 AUROC (\cref{tab:frontier_verifiers}). At 20\%, $p_{\text{judge}}$ ties $q_{\text{strong}}$ at 73.8\% (blind 87.33 / agree 87.40 / swap 87.40, $p=1$), so low-budget R@0.5 gains come from gating and agreement while judging prevents 100\% collapse (+2.40 O365, +4.51 ReasonSeg gIoU) and removes pairwise slot bias on conflicts.

\subsection{Cross-Domain, Bidirectional, and Frontier Scaling}
\label{sec:exp_cross_domain}
We evaluate target-calibrated transfer on RoboRefIt TestB~\citep{lu2023roborefit} ($400/1600$ val/test) and 4K ScreenSpot-Pro~\citep{li2025screenspotpro} ($317/1264$) across Qwen3-VL-32B, raw Qwen4-35B-A3B, and frontier API-served \texttt{Qwen3.8-Flash-Next} (\cref{tab:cross_domain,tab:bidirectional_frontier}). On RoboRefIt, \method\ reaches 89.31\% R@0.5 at 100\% ($p{\le}0.0016$, \cref{tab:r8_netgain}). On 4K ScreenSpot-Pro, 42.3\% of boxes have min side $<30$\,px, so thick full-frame borders fail validation and trigger fallback; reallocating $\le 1280$ tokens to a 3-panel crop-pair collage (Arm~C, \cref{tab:gui_causal}) lifts 4B$\to$32B XOR from 47.97\% to 71.22\%, reaching 40.11\% ($+3.80$ vs.\ 32B, $+4.98$ vs.\ Arm~A under 26-app clustering), while Qwen4-35B Arm~C lifts XOR $>21$ points (44.30\% test, \texttt{agree-only} 44.78\%; \cref{tab:expanded_gate}).

Reversing escalation to \textbf{Setting~B} (warm-KV generalist$\to$4B tool) passes \cref{prop:dominance} in every domain: O365 32B$\to$4B reaches 86.73\% ($p{=}6.4{\times}10^{-4}$), and RoboRefIt Qwen4$\to$4B lifts @50 from 83.31\% to 88.25\%. On ScreenSpot-Pro Setting~B, 32B$\to$4B reaches 40.27\% ($p{=}3.1{\times}10^{-6}$) while Qwen4$\to$4B peaks at 45.81\% (@35\%) and beats 100\% blind by $+9.18$. Scaling recovery to frontier \texttt{Qwen3.8-Flash-Next} retains large non-nested unions (92.20\% O365; 54.59\% GUI): O365 agreement preservation reaches 87.27/56.47 at 37.3\% API calls ($p{=}0.033$ vs.\ standalone), while GUI val $q_s{=}p_J{=}64.1\%$ triggers fallback$^\ddagger$ to agreement preservation (45.81\%), avoiding unguarded Arm~C regression (45.25\%). Together, these results show that preservation-first selection is a structural property of non-nested visual predictors rather than an artifact of older models.

\section{Conclusion}
\label{sec:conclusion}
We diagnose destructive escalation in visual grounding cascades and present \method, a weight-frozen, role-symmetric, preservation-first system separating calibrated gating from validation-gated adjudication. Across natural scenes, reasoning segmentation, robotics, and 4K GUIs, \method\ beats reference single models in both escalation directions (small$\leftrightarrow$large), cuts generalist-tier GPU demand $4\times$--$12\times$, restores 4K dense judging via crop-pair collages, and preserves non-nested gains on frontier API-served \texttt{Qwen3.8-Flash-Next}. Key limits, namely shared blind spots, serial specialist latency, and labeled shift validation, motivate warm-KV batched serving, unlabeled shift adaptation, and multi-target grounding (\cref{app:limitations}).

\section*{Impact Statement}
This work reduces generalist-tier GPU demand for open-vocabulary visual grounding by $4\times$--$12\times$ when compact specialist and verifier stages are hosted off the generalist tier (routing $22.4\%$ of queries to a 32B generalist in 2-tier mode, or $8.3\%$ in 3-tier mode) while matching or exceeding standalone frontier accuracy on public natural-scene, reasoning-segmentation, tabletop-robotics, and desktop-GUI benchmarks. Lowering high-tier inference demand broadens access to multimodal perception without introducing new output modalities beyond the underlying open-source models; as with any visual grounding component, deployment in automated monitoring or UI automation systems warrants standard access controls, auditing, and human oversight.

\bibliography{references}

\begin{thebibliography}{52}
\providecommand{\natexlab}[1]{#1}
\providecommand{\url}[1]{\texttt{#1}}
\expandafter\ifx\csname urlstyle\endcsname\relax
  \providecommand{\doi}[1]{doi: #1}\else
  \providecommand{\doi}{doi: \begingroup \urlstyle{rm}\Url}\fi

\bibitem[Aggarwal et~al.(2024)Aggarwal, Madaan, Anand, Potharaju, Mishra, Zhou,
  Gupta, Rajagopal, Kappaganthu, Yang, Upadhyay, Faruqui, and
  Mausam]{aggarwal2024automix}
Aggarwal, P., Madaan, A., Anand, A., Potharaju, S.~P., Mishra, S., Zhou, P.,
  Gupta, A., Rajagopal, D., Kappaganthu, K., Yang, Y., Upadhyay, S., Faruqui,
  M., and Mausam.
\newblock {AutoMix}: Automatically mixing language models.
\newblock In \emph{NeurIPS}, 2024.

\bibitem[Angelopoulos et~al.(2024)Angelopoulos, Bates, Fisch, Lei, and
  Schuster]{angelopoulos2024conformal}
Angelopoulos, A.~N., Bates, S., Fisch, A., Lei, L., and Schuster, T.
\newblock Conformal risk control.
\newblock In \emph{ICLR}, 2024.

\bibitem[Chen et~al.(2024)Chen, Wei, Zhao, Song, Wu, Peng, Chan, and
  Zhang]{chen2024refl4}
Chen, J., Wei, F., Zhao, J., Song, S., Wu, B., Peng, Z., Chan, S.-H.~G., and
  Zhang, H.
\newblock Revisiting referring expression comprehension evaluation in the era
  of large multimodal models.
\newblock \emph{arXiv preprint arXiv:2406.16866}, 2024.

\bibitem[Chen et~al.(2023)Chen, Zaharia, and Zou]{chen2023frugalgpt}
Chen, L., Zaharia, M., and Zou, J.
\newblock {FrugalGPT}: How to use large language models while reducing cost and
  improving performance.
\newblock \emph{arXiv preprint arXiv:2305.05176}, 2023.

\bibitem[Cobbe et~al.(2021)Cobbe, Kosaraju, Bavarian, Chen, Jun, Kaiser,
  Plappert, Tworek, Hilton, Nakano, Hesse, and Schulman]{cobbe2021training}
Cobbe, K., Kosaraju, V., Bavarian, M., Chen, M., Jun, H., Kaiser, L., Plappert,
  M., Tworek, J., Hilton, J., Nakano, R., Hesse, C., and Schulman, J.
\newblock Training verifiers to solve math word problems.
\newblock \emph{arXiv preprint arXiv:2110.14168}, 2021.

\bibitem[Ding et~al.(2024)Ding, Mallick, Wang, Sim, Mukherjee, R{\"u}hle,
  Lakshmanan, and Awadallah]{ding2024hybrid}
Ding, D., Mallick, A., Wang, C., Sim, R., Mukherjee, S., R{\"u}hle, V.,
  Lakshmanan, L. V.~S., and Awadallah, A.~H.
\newblock Hybrid {LLM}: Cost-efficient and quality-aware query routing.
\newblock In \emph{ICLR}, 2024.

\bibitem[Geifman \& El-Yaniv(2017)Geifman and El-Yaniv]{geifman2017selective}
Geifman, Y. and El-Yaniv, R.
\newblock Selective classification for deep neural networks.
\newblock In \emph{NeurIPS}, 2017.

\bibitem[Guo et~al.(2017)Guo, Pleiss, Sun, and Weinberger]{guo2017calibration}
Guo, C., Pleiss, G., Sun, Y., and Weinberger, K.~Q.
\newblock On calibration of modern neural networks.
\newblock In \emph{ICML}, 2017.

\bibitem[Huang et~al.(2024)Huang, Chen, Mishra, Zheng, Yu, Song, and
  Zhou]{huang2024cannot}
Huang, J., Chen, X., Mishra, S., Zheng, H.~S., Yu, A.~W., Song, X., and Zhou,
  D.
\newblock Large language models cannot self-correct reasoning yet.
\newblock In \emph{ICLR}, 2024.

\bibitem[Jitkrittum et~al.(2023)Jitkrittum, Gupta, Menon, Narasimhan, Rawat,
  and Kumar]{jitkrittum2023when}
Jitkrittum, W., Gupta, N., Menon, A.~K., Narasimhan, H., Rawat, A.~S., and
  Kumar, S.
\newblock When does confidence-based cascade deferral suffice?
\newblock In \emph{NeurIPS}, 2023.

\bibitem[Kadavath et~al.(2022)Kadavath, Conerly, Askell, Henighan, Drain,
  Perez, Schiefer, Hatfield-Dodds, DasSarma, Tran-Johnson, Johnston, El-Showk,
  Jones, Elhage, Hume, Chen, Bai, Bowman, Fort, Ganguli, Hernandez, Jacobson,
  Kernion, Kravec, Lovitt, Ndousse, Olsson, Ringer, Amodei, Brown, Clark,
  Joseph, Mann, McCandlish, Olah, and Kaplan]{kadavath2022language}
Kadavath, S., Conerly, T., Askell, A., Henighan, T., Drain, D., Perez, E.,
  Schiefer, N., Hatfield-Dodds, Z., DasSarma, N., Tran-Johnson, E., Johnston,
  S., El-Showk, S., Jones, A., Elhage, N., Hume, T., Chen, A., Bai, Y., Bowman,
  S., Fort, S., Ganguli, D., Hernandez, D., Jacobson, J., Kernion, J., Kravec,
  S., Lovitt, L., Ndousse, K., Olsson, C., Ringer, S., Amodei, D., Brown, T.,
  Clark, J., Joseph, N., Mann, B., McCandlish, S., Olah, C., and Kaplan, J.
\newblock Language models (mostly) know what they know.
\newblock \emph{arXiv preprint arXiv:2207.05221}, 2022.

\bibitem[Kang et~al.(2026)Kang, Kuen, Ren, Wei, Yan, and Liu]{kang2026vgent}
Kang, W., Kuen, J., Ren, M., Wei, Z., Yan, Y., and Liu, K.
\newblock {VGent}: Visual grounding via modular design for disentangling
  reasoning and prediction.
\newblock In \emph{Proceedings of the IEEE/CVF Conference on Computer Vision
  and Pattern Recognition}, pp.\  41160--41170, 2026.

\bibitem[Kazemzadeh et~al.(2014)Kazemzadeh, Ordonez, Matten, and
  Berg]{kazemzadeh2014referitgame}
Kazemzadeh, S., Ordonez, V., Matten, M., and Berg, T.
\newblock {ReferItGame}: Referring to objects in photographs of natural scenes.
\newblock In \emph{EMNLP}, 2014.

\bibitem[Kirillov et~al.(2023)Kirillov, Mintun, Ravi, Mao, Rolland, Gustafson,
  Xiao, Whitehead, Berg, Lo, Doll{\'a}r, and Girshick]{kirillov2023segment}
Kirillov, A., Mintun, E., Ravi, N., Mao, H., Rolland, C., Gustafson, L., Xiao,
  T., Whitehead, S., Berg, A.~C., Lo, W.-Y., Doll{\'a}r, P., and Girshick, R.
\newblock Segment anything.
\newblock In \emph{ICCV}, 2023.

\bibitem[Lai et~al.(2024)Lai, Tian, Chen, Li, Yuan, Liu, and Jia]{lai2024lisa}
Lai, X., Tian, Z., Chen, Y., Li, Y., Yuan, Y., Liu, S., and Jia, J.
\newblock {LISA}: Reasoning segmentation via large language model.
\newblock In \emph{CVPR}, 2024.

\bibitem[Li et~al.(2025)Li, Meng, Lin, Luo, Tian, Ma, Huang, and
  Chua]{li2025screenspotpro}
Li, K., Meng, Z., Lin, H., Luo, Z., Tian, Y., Ma, J., Huang, Z., and Chua,
  T.-S.
\newblock {ScreenSpot-Pro}: {GUI} grounding for professional high-resolution
  computer use.
\newblock \emph{arXiv preprint arXiv:2504.07981}, 2025.

\bibitem[Liu \& Hu(2025)Liu and Hu]{liu2025truefalse}
Liu, J. and Hu, R.
\newblock Zero-shot referring expression comprehension via visual-language
  true/false verification.
\newblock \emph{arXiv preprint arXiv:2509.09958}, 2025.

\bibitem[Liu et~al.(2024)Liu, Zeng, Ren, Li, Zhang, Yang, Jiang, Li, Yang, Su,
  Zhu, and Zhang]{liu2024grounding}
Liu, S., Zeng, Z., Ren, T., Li, F., Zhang, H., Yang, J., Jiang, Q., Li, C.,
  Yang, J., Su, H., Zhu, J., and Zhang, L.
\newblock {Grounding DINO}: Marrying {DINO} with grounded pre-training for
  open-set object detection.
\newblock In \emph{ECCV}, 2024.

\bibitem[Liu et~al.(2025)Liu, Peng, Zhong, Yue, Lu, Yu, and
  Jia]{liu2025segzero}
Liu, Y., Peng, B., Zhong, Z., Yue, Z., Lu, F., Yu, B., and Jia, J.
\newblock {Seg-Zero}: Reasoning-chain guided segmentation via cognitive
  reinforcement.
\newblock \emph{arXiv preprint arXiv:2503.06520}, 2025.

\bibitem[Lu et~al.(2023)Lu, Fan, Deng, Liu, Li, and Wang]{lu2023roborefit}
Lu, Y., Fan, Y., Deng, B., Liu, F., Li, Y., and Wang, S.
\newblock {VL-Grasp}: A 6-dof interactive grasp policy for language-oriented
  objects in cluttered indoor environments.
\newblock In \emph{IROS}, 2023.

\bibitem[Madaan et~al.(2023)Madaan, Tandon, Gupta, Hallinan, Gao, Wiegreffe,
  Alon, Dziri, Prabhumoye, Yang, Gupta, Majumder, Hermann, Welleck,
  Yazdanbakhsh, and Clark]{madaan2023selfrefine}
Madaan, A., Tandon, N., Gupta, P., Hallinan, S., Gao, L., Wiegreffe, S., Alon,
  U., Dziri, N., Prabhumoye, S., Yang, Y., Gupta, S., Majumder, B.~P., Hermann,
  K., Welleck, S., Yazdanbakhsh, A., and Clark, P.
\newblock Self-refine: Iterative refinement with self-feedback.
\newblock In \emph{NeurIPS}, 2023.

\bibitem[Madras et~al.(2018)Madras, Pitassi, and Zemel]{madras2018predict}
Madras, D., Pitassi, T., and Zemel, R.
\newblock Predict responsibly: Improving fairness and accuracy by learning to
  defer.
\newblock In \emph{NeurIPS}, 2018.

\bibitem[Mao et~al.(2016)Mao, Huang, Toshev, Camburu, Yuille, and
  Murphy]{mao2016generation}
Mao, J., Huang, J., Toshev, A., Camburu, O., Yuille, A.~L., and Murphy, K.
\newblock Generation and comprehension of unambiguous object descriptions.
\newblock In \emph{CVPR}, 2016.

\bibitem[Mozannar \& Sontag(2020)Mozannar and Sontag]{mozannar2020consistent}
Mozannar, H. and Sontag, D.
\newblock Consistent estimators for learning to defer to an expert.
\newblock In \emph{ICML}, 2020.

\bibitem[{NVIDIA Research}(2026)]{locateanything}
{NVIDIA Research}.
\newblock {LocateAnything}: Generalizable open-vocabulary {2D} localization.
\newblock HuggingFace Model Card,
  \url{https://huggingface.co/nvidia/LocateAnything-3B} (accessed Dec.\ 2026),
  2026.

\bibitem[Ong et~al.(2025)Ong, Almahairi, Wu, Chiang, Wu, Gonzalez, Kadous, and
  Stoica]{ong2024routellm}
Ong, I., Almahairi, A., Wu, V., Chiang, W.-L., Wu, T., Gonzalez, J.~E., Kadous,
  M.~W., and Stoica, I.
\newblock {RouteLLM}: Learning to route {LLMs} with preference data.
\newblock In \emph{ICLR}, 2025.

\bibitem[Phoulady \& Phoulady(2026)Phoulady and
  Phoulady]{phoulady2026groundcascade}
Phoulady, A. and Phoulady, H.~A.
\newblock {GroundCascade}: Selective second opinions for {GUI} grounding.
\newblock \emph{arXiv preprint arXiv:2611.13177}, 2026.

\bibitem[Platt(1999)]{platt1999probabilistic}
Platt, J.
\newblock Probabilistic outputs for support vector machines and comparisons to
  regularized likelihood methods.
\newblock \emph{Advances in Large Margin Classifiers}, 1999.

\bibitem[{Qwen Team}(2025)]{qwen3vl2025}
{Qwen Team}.
\newblock {Qwen3-VL} technical report.
\newblock \emph{arXiv preprint arXiv:2511.21631}, 2025.

\bibitem[Radford et~al.(2021)Radford, Kim, Hallacy, Ramesh, Goh, Agarwal,
  Sastry, Askell, Mishkin, Clark, Krueger, and Sutskever]{radford2021learning}
Radford, A., Kim, J.~W., Hallacy, C., Ramesh, A., Goh, G., Agarwal, S., Sastry,
  G., Askell, A., Mishkin, P., Clark, J., Krueger, G., and Sutskever, I.
\newblock Learning transferable visual models from natural language
  supervision.
\newblock In \emph{ICML}, 2021.

\bibitem[Rasheed et~al.(2024)Rasheed, Maaz, Shaji, Shaker, Khan, Cholakkal,
  Anwer, Xing, Yang, and Khan]{rasheed2024glamm}
Rasheed, H., Maaz, M., Shaji, S., Shaker, A., Khan, S., Cholakkal, H., Anwer,
  R.~M., Xing, E., Yang, M.-H., and Khan, F.~S.
\newblock {GLaMM}: Pixel grounding large multimodal model.
\newblock In \emph{CVPR}, 2024.

\bibitem[Ravi et~al.(2024)Ravi, Gabeur, Hu, Hu, Ryali, Ma, Khedr, R{\"a}dle,
  Rolland, Gustafson, Mintun, Pan, Alwala, Carion, Wu, Girshick, Doll{\'a}r,
  and Feichtenhofer]{ravi2024sam2}
Ravi, N., Gabeur, V., Hu, Y.-T., Hu, R., Ryali, C., Ma, T., Khedr, H.,
  R{\"a}dle, R., Rolland, C., Gustafson, L., Mintun, E., Pan, J., Alwala,
  K.~V., Carion, N., Wu, C.-Y., Girshick, R., Doll{\'a}r, P., and
  Feichtenhofer, C.
\newblock {SAM 2}: Segment anything in images and videos.
\newblock \emph{arXiv preprint arXiv:2408.00714}, 2024.

\bibitem[Ren et~al.(2024)Ren, Huang, Wei, Zhao, Fu, Feng, and
  Jin]{ren2024pixellm}
Ren, Z., Huang, Z., Wei, Y., Zhao, Y., Fu, D., Feng, J., and Jin, X.
\newblock {PixelLM}: Pixel reasoning with large multimodal model.
\newblock In \emph{CVPR}, 2024.

\bibitem[Shao et~al.(2019)Shao, Li, Zhang, Peng, Yu, Zhang, Li, and
  Sun]{shao2019objects365}
Shao, S., Li, Z., Zhang, T., Peng, C., Yu, G., Zhang, X., Li, J., and Sun, J.
\newblock {Objects365}: A large-scale, high-quality dataset for object
  detection.
\newblock In \emph{ICCV}, 2019.

\bibitem[Subramanian(2026)]{subramanian2026jev}
Subramanian, S.
\newblock To {Jev} or not to {Jev}: When can system-1 decision models replace
  llm judges?
\newblock \emph{arXiv preprint arXiv:2611.00505}, 2026.

\bibitem[Talha(2026)]{talha2026locus}
Talha, M.
\newblock {LOCUS}: Locate once, check until settled. draft-and-verify visual
  grounding with a box head and coordinate-token verification.
\newblock \emph{arXiv preprint arXiv:2610.35053}, 2026.

\bibitem[Teerapittayanon et~al.(2016)Teerapittayanon, McDanel, and
  Kung]{teerapittayanon2016branchynet}
Teerapittayanon, S., McDanel, B., and Kung, H.~T.
\newblock Branchynet: Fast inference via early exiting from deep neural
  networks.
\newblock In \emph{ICPR}, 2016.

\bibitem[{Tencent WeVisOne Team}(2026)]{wevisone}
{Tencent WeVisOne Team}.
\newblock {WeVisOne-VL}: Unified visual grounding and segmentation
  vision-language model.
\newblock HuggingFace Model Card,
  \url{https://huggingface.co/tencent/WeVisOne-VL-4B} (accessed Dec.\ 2026),
  2026.

\bibitem[Viola \& Jones(2001)Viola and Jones]{viola2001rapid}
Viola, P. and Jones, M.
\newblock Rapid object detection using a boosted cascade of simple features.
\newblock In \emph{CVPR}, 2001.

\bibitem[Wang et~al.(2026)Wang, Jing, Wang, Huang, Yang, Liu, and
  Tao]{wang2026adaground}
Wang, B., Jing, Y., Wang, C., Huang, J., Yang, J., Liu, W., and Tao, D.
\newblock {AdaGround}: Token-normalized adaptive zooming with
  verifier-in-the-loop refinement for {GUI} grounding.
\newblock \emph{arXiv preprint arXiv:2610.36874}, 2026.

\bibitem[Wang et~al.(2024)Wang, Li, Chen, Cai, Zhu, Lin, Cao, Kong, Liu, Liu,
  and Sui]{wang2024large}
Wang, P., Li, L., Chen, L., Cai, Z., Zhu, D., Lin, B., Cao, Y., Kong, L., Liu,
  Q., Liu, T., and Sui, Z.
\newblock Large language models are not fair evaluators.
\newblock In \emph{ACL}, 2024.

\bibitem[Weng et~al.(2026)Weng, Liu, Chen, and Manoharan]{weng2026jev}
Weng, Y., Liu, C., Chen, X., and Manoharan, S.
\newblock Our own {Jev}: Typed decisions in one forward pass, from an in-house
  judge to open lora models.
\newblock \emph{arXiv preprint arXiv:2610.29052}, 2026.

\bibitem[Wu et~al.(2025)Wu, Cheng, Yang, Zhang, Yang, Jiang, Mu, Peng, Qiao,
  Tan, Qin, Liden, Lin, Zhang, Zhang, Zhang, Zhang, and Gao]{wu2025guiactor}
Wu, Q., Cheng, K., Yang, R., Zhang, C., Yang, J., Jiang, H., Mu, J., Peng, B.,
  Qiao, B., Tan, R., Qin, S., Liden, L., Lin, Q., Zhang, H., Zhang, T., Zhang,
  J., Zhang, D., and Gao, J.
\newblock {GUI-Actor}: Coordinate-free visual grounding for {GUI} agents.
\newblock In \emph{NeurIPS}, 2025.

\bibitem[{Xiaomi Research}(2026)]{xiaomilens}
{Xiaomi Research}.
\newblock {Xiaomi-Lens-0}: Reasoning-driven multimodal grounding and
  segmentation.
\newblock HuggingFace Model Card,
  \url{https://huggingface.co/xiaomi-research/xiaomi-lens-0} (accessed Dec.\
  2026), 2026.

\bibitem[Yang et~al.(2026)Yang, Li, Dai, Yang, Luo, Zhao, Hu, Huang, Saha,
  Chen, Xu, Pan, Savarese, Xiong, and Li]{yang2026gta1}
Yang, Y., Li, D., Dai, Y., Yang, Y., Luo, Z., Zhao, Z., Hu, Z., Huang, J.,
  Saha, A., Chen, Z., Xu, R., Pan, L., Savarese, S., Xiong, C., and Li, J.
\newblock {GTA1}: {GUI} test-time scaling agent.
\newblock In \emph{ICLR}, 2026.

\bibitem[Yao et~al.(2026)Yao, Xiong, Zou, Xiong, and Rong]{yao2026autofocus}
Yao, R., Xiong, S., Zou, T., Xiong, S., and Rong, Y.
\newblock {AutoFocus}: Uncertainty-aware active visual search for {GUI}
  grounding.
\newblock \emph{arXiv preprint arXiv:2605.02630}, 2026.

\bibitem[Yu et~al.(2016)Yu, Poirson, Yang, Berg, and Berg]{yu2016modeling}
Yu, L., Poirson, P., Yang, S., Berg, A.~C., and Berg, T.~L.
\newblock Modeling context in referring expressions.
\newblock In \emph{ECCV}, 2016.

\bibitem[Yuan et~al.(2025)Yuan, Li, Zhang, Huang, Xu, Ji, Tong, Qi, Feng, and
  Yang]{sa2va}
Yuan, H., Li, X., Zhang, T., Huang, Z., Xu, S., Ji, S., Tong, Y., Qi, L., Feng,
  J., and Yang, M.-H.
\newblock {Sa2VA}: Marrying {SAM2} with {LLaVA} for dense grounded
  understanding of images and videos.
\newblock \emph{arXiv preprint arXiv:2501.04001}, 2025.

\bibitem[Yue et~al.(2024)Yue, Zhao, Zhang, Du, and Yao]{yue2024cascades}
Yue, M., Zhao, J., Zhang, M., Du, L., and Yao, Z.
\newblock Large language model cascades with mixture of thoughts
  representations for cost-efficient reasoning.
\newblock In \emph{ICLR}, 2024.

\bibitem[Zhai et~al.(2023)Zhai, Mustafa, Kolesnikov, and
  Beyer]{zhai2023sigmoid}
Zhai, X., Mustafa, B., Kolesnikov, A., and Beyer, L.
\newblock Sigmoid loss for language image pre-training.
\newblock In \emph{ICCV}, 2023.

\bibitem[Zhao et~al.(2021)Zhao, Wallace, Feng, Klein, and
  Singh]{zhao2021calibrate}
Zhao, T.~Z., Wallace, E., Feng, S., Klein, D., and Singh, S.
\newblock Calibrate before use: Improving few-shot performance of language
  models.
\newblock In \emph{ICML}, 2021.

\bibitem[Zheng et~al.(2023)Zheng, Chiang, Sheng, Zhuang, Wu, Zhuang, Lin, Li,
  Li, Xing, Zhang, Gonzalez, and Stoica]{zheng2023judging}
Zheng, L., Chiang, W.-L., Sheng, Y., Zhuang, S., Wu, Z., Zhuang, Y., Lin, Z.,
  Li, Z., Li, D., Xing, E.~P., Zhang, H., Gonzalez, J.~E., and Stoica, I.
\newblock Judging {LLM}-as-a-judge with {MT-Bench} and chatbot arena.
\newblock In \emph{NeurIPS}, 2023.

\end{thebibliography}
\bibliographystyle{icml2027}

\newpage
\appendix
\onecolumn
\flushbottom
\makeatletter
\setlength{\@fptop}{0pt}
\setlength{\@fpsep}{8pt}
\setlength{\@fpbot}{0pt plus 1fil}
\makeatother
\renewcommand{\topfraction}{0.94}
\renewcommand{\bottomfraction}{0.80}
\renewcommand{\textfraction}{0.05}
\renewcommand{\floatpagefraction}{0.82}
\setcounter{topnumber}{5}
\setcounter{bottomnumber}{3}
\setcounter{totalnumber}{8}
\setlength{\textfloatsep}{9pt plus 2pt minus 2pt}
\setlength{\floatsep}{8pt plus 2pt minus 2pt}
\setlength{\intextsep}{8pt plus 2pt minus 2pt}

\section*{Appendix overview}
\noindent\begin{tabular*}{\textwidth}{@{\extracolsep{\fill}}llr@{}}
\toprule
\textbf{Section} & \textbf{Evidence and purpose} & \textbf{Page}\\
\midrule
\hyperref[app:alg]{A. Implementation} & Algorithm, prompts and hyperparameters & \pageref{app:alg}\\
\hyperref[app:proofs]{B. Theoretical analysis} & Adjudication and risk-control proofs & \pageref{app:proofs}\\
\hyperref[app:calibration]{C. Calibration} & Specialist families and single-model baselines & \pageref{app:calibration}\\
\hyperref[app:crc_tables]{D. Risk and fusion} & Risk budgets, domain shift and learned fusion & \pageref{app:crc_tables}\\
\hyperref[app:qual]{E. Qualitative results} & Rescue, preservation, early exits and failures & \pageref{app:qual}\\
\hyperref[app:frontier]{F. Model selection} & Verifier/recovery sweeps and resource trade-offs & \pageref{app:frontier}\\
\hyperref[app:iterative]{G. Iterative recovery} & Multi-tier consensus and self-refinement & \pageref{app:iterative}\\
\hyperref[app:budget_detail]{H. Budget robustness} & Agreement, adjudication and transfer & \pageref{app:budget_detail}\\
\hyperref[app:exploration]{I. Empirical studies} & Spatial interfaces, verification and computation & \pageref{app:exploration}\\
\hyperref[app:cross_family]{J. Cross-family collaboration} & Alternative predictors and adjudicators & \pageref{app:cross_family}\\
\hyperref[app:limitations]{K. Limitations and scope} & Detailed scope boundaries and future directions & \pageref{app:limitations}\\
\bottomrule
\end{tabular*}
\par\medskip

\section{Implementation Details}
\label{app:alg}

This appendix complements \cref{sec:method} and \cref{fig:method} by providing the complete inference pseudocode (\cref{alg:router}), fixed hyperparameters (\cref{tab:hyperparams}), and prompt templates for Stage-1 dual-view verification and Stage-2 slot-swapped pairwise adjudication. All hyperparameters are shared identically across every specialist family, recovery backbone, and benchmark without per-dataset retuning.

\begin{algorithm}[htbp]
\caption{\method\ (one query).}
\label{alg:router}
\begin{algorithmic}[1]
   \STATE {\bfseries Input:} $(I, q)$, fast $f_{\text{fast}}$, slow $f_{\text{strong}}$, verifier $V$, calibrated $(T, b)$, threshold $\tau$, $\gamma=0.7$, val-frozen mode $\texttt{mode}\in\{\text{self}, \text{compact-pair}, \text{crop-pair}, \text{reuse}, \text{none}\}$ selected once on 100\% labeled val (highest $\widehat{\Delta}_{\text{val}}>0$ over blind, ties broken by lower cost; $\text{none}$ if all $\le 0$).
   \STATE $(b_{\text{fast}}, M_{\text{fast}}) \leftarrow f_{\text{fast}}(I, q)$
   \STATE $s \leftarrow \frac{1}{2}\big(V_{\text{full}}(I, b_{\text{fast}}, q) + V_{\text{crop}}(I, b_{\text{fast}}, q)\big)$
   \STATE $\hat{p} \leftarrow \sigma(s / T + b)$
   \IF{$\hat{p} > \tau$}
       \STATE {\bfseries return} $(b_{\text{fast}}, M_{\text{fast}})$ \COMMENT{Fast exit}
   \ENDIF
   \STATE $(b_{\text{strong}}, M_{\text{strong}}) \leftarrow f_{\text{strong}}(I, q)$
   \IF{$b_{\text{fast}} = \emptyset$ {\bfseries or} $\texttt{mode} = \text{none}$}
       \STATE {\bfseries return} $(b_{\text{strong}}, M_{\text{strong}})$ \COMMENT{Empty fast box or routing fallback}
   \ELSIF{$b_{\text{strong}} = \emptyset$ {\bfseries or} $\text{IoU}(b_{\text{fast}}, b_{\text{strong}}) \ge \gamma$}
       \STATE {\bfseries return} $(b_{\text{fast}}, M_{\text{fast}})$ \COMMENT{Empty slow box or agreement}
   \ENDIF
   \IF{$\texttt{mode} = \text{reuse}$}
       \STATE $s_r \leftarrow \frac{1}{2}\big(V_{\text{full}}(I, b_{\text{strong}}, q) + V_{\text{crop}}(I, b_{\text{strong}}, q)\big)$; {\bfseries return} $(b_{\text{fast}}, M_{\text{fast}})$ {\bfseries if} $s > s_r$ {\bfseries else} $(b_{\text{strong}}, M_{\text{strong}})$
   \ENDIF
   \STATE $m_{\text{fast}} \leftarrow \tfrac{1}{2}\big(m(b_{\text{fast}}, b_{\text{strong}}) - m(b_{\text{strong}}, b_{\text{fast}})\big)$ \COMMENT{\cref{eq:jev}: $f_{\text{strong}}$ if $\text{self}$; $V$ on full frame if $\text{compact-pair}$ or 3-panel collage if $\text{crop-pair}$}
   \IF{$m_{\text{fast}} > 0$}
       \STATE {\bfseries return} $(b_{\text{fast}}, M_{\text{fast}})$
   \ELSE
       \STATE {\bfseries return} $(b_{\text{strong}}, M_{\text{strong}})$ \COMMENT{Ties ($m_{\text{fast}}=0$) fall back to slow}
   \ENDIF
\end{algorithmic}
\end{algorithm}

\paragraph{Hyperparameters and Verifier Prompts.}
\cref{tab:hyperparams} lists all fixed hyperparameters used identically across every specialist family and benchmark. For Stage-1 1-forward verification, we render a resolution-scaled red rectangle on $I_{\text{full}}$ (resized to at most 320 visual tokens) and on a $2.5\times$ context crop $I_{\text{crop}}$ centered on $b_{\text{fast}}$ (min side 160\,px, resized to at most 256 tokens), and query with the template: \emph{``Does the red box tightly and accurately enclose the target described as: `\{q\}'? Answer Yes or No.''} Log-odds are aggregated via \texttt{logsumexp} over all 12 single-token tokenizer variants $\mathcal{Y}=\{\texttt{Yes}, \texttt{yes}, \texttt{YES}, \texttt{\_Yes}, \texttt{\_yes}, \texttt{\_YES}\}$ and $\mathcal{N}=\{\texttt{No}, \texttt{no}, \texttt{NO}, \texttt{\_No}, \texttt{\_no}, \texttt{\_NO}\}$. For Stage-2 pairwise self-judging, we draw Box~1 in Red and Box~2 in Blue on $I$ (384 visual tokens for natural scenes; 1280 for 4K GUIs), query \emph{``Which box better matches `\{q\}': 1 (Red) or 2 (Blue)? Answer 1 or 2.''}, aggregate logits over $\{\texttt{1}, \texttt{\_1}\}$ vs.\ $\{\texttt{2}, \texttt{\_2}\}$, and average with the color-swapped pass.

\begin{table}[!tb]
\centering
\caption{\textbf{Fixed hyperparameters of \method} shared across all experiments and specialist families.}
\label{tab:hyperparams}
\footnotesize
\setlength{\tabcolsep}{3pt}
\begin{tabular*}{\textwidth}{@{\extracolsep{\fill}}lll@{}}
\toprule
\textbf{Component} & \textbf{Parameter} & \textbf{Value / Setting} \\
\midrule
Stage-1 Global View ($I_{\text{full}}$) & Max visual tokens / Box color & $320$ (nat.) / $1280$ (cross-dom.) / Red (res.-scaled) \\
Stage-1 Crop View ($I_{\text{crop}}$) & Context scale / Min side / Max tokens & $2.5\times$ box / 160\,px / $256$ tokens \\
Platt Calibration & Optimizer / Slope constraint & L2-reg.\ Newton or L-BFGS, $T>0$ enforced a priori \\
Stage-2 Agreement Gate & IoU threshold $\gamma$ & $0.70$ (retains fast branch when $\text{IoU}\ge\gamma$) \\
Stage-2 Self-Judging (Jev 1v2) & Max visual tokens / Passes & $384$ (natural) / $1280$ (4K GUI); 2 passes \\
Promptable Mask Head & Box-only generalists & SAM2.1-L ($0.22$\,B, box-prompted, $40.6$\,ms) \\
\bottomrule
\end{tabular*}
\end{table}

\section{Theoretical Analysis}
\label{app:proofs}

\paragraph{Conformal Risk Control for early exits.}
With the bounded non-increasing marginal early-exit error loss $L_i(\tau) = \mathbb{I}[\hat{p}_i > \tau \wedge \text{IoU}(b_{\text{fast},i}, b^*_i) < 0.5]$ (which bounds the unconditional joint rate of wrong early exits $\mathbb{E}[\mathbb{I}(\text{exit} \wedge \text{wrong})]$, rather than the conditional error given exit), Conformal Risk Control~\citep{angelopoulos2024conformal} sets
\begin{equation}
\hat{\tau}(\alpha) = \inf\Big\{\tau : \tfrac{\sum_{i=1}^{n} L_i(\tau) + 1}{n + 1} \le \alpha\Big\}.
\label{eq:crc}
\end{equation}
\begin{proposition}[Risk control and shift bound]
\label{prop:crc}
For $\alpha \ge 1/(n+1)$ (otherwise escalating all queries), if calibration and test queries are exchangeable under $P$, then $\mathbb{E}_{P}[L_{\text{test}}(\hat{\tau}(\alpha))] \le \alpha$. If calibration data $\mathcal{D}_{\text{cal}} \sim P^n$ are independent of a shifted test query $Z_{\text{test}} \sim Q$, then $\mathbb{E}_{Q}[L_{\text{test}}(\hat{\tau}(\alpha))] \le \alpha + d_{\text{TV}}(P, Q)$ (since $d_{\text{TV}}$ is not estimated from data, this provides a theoretical sensitivity bound rather than an operative guarantee under shift).
\end{proposition}

\begin{proof}[Proof of \cref{prop:crc}]
For any fixed sample $i$, $L_i(\tau) = \mathbb{I}[\hat{p}_i > \tau \wedge Y_i = 0] \in [0, 1]$ is right-continuous and non-increasing in $\tau$, with $L_i(1) = 0$ (so the feasible set is closed on the left and the infimum $\hat{\tau}(\alpha)$ is attained). By Theorem~1 of \citet{angelopoulos2024conformal}, under exchangeability of $\{(X_i, Y_i)\}_{i=1}^{n_{\text{cal}}} \cup \{(X_{\text{test}}, Y_{\text{test}})\}$ drawn from $P$, choosing $\hat{\tau}(\alpha)$ via \cref{eq:crc} ensures $\mathbb{E}_P[L_{\text{test}}(\hat{\tau}(\alpha))] \le \alpha$. Under independent shift $\mathcal{D}_{\text{cal}}\sim P^n$, $Z_{\text{test}}\sim Q$, conditioning on $\mathcal{D}_{\text{cal}}$ fixes $\hat{\tau}$ and since $L(\cdot) \in [0, 1]$, the variational characterization of total variation distance yields
\[
\mathbb{E}_Q[L_{\text{test}}(\hat{\tau})\mid\mathcal{D}_{\text{cal}}] - \mathbb{E}_P[L_{\text{test}}(\hat{\tau})\mid\mathcal{D}_{\text{cal}}]
\le \sup_{g:\,\mathcal{X}\times\mathcal{Y}\to[0,1]} \big(\mathbb{E}_Q[g] - \mathbb{E}_P[g]\big) = d_{\text{TV}}(P, Q);
\]
taking expectation over $\mathcal{D}_{\text{cal}}$ gives $\mathbb{E}_Q[L_{\text{test}}(\hat{\tau}(\alpha))] \le \alpha + d_{\text{TV}}(P, Q)$.
\end{proof}

\paragraph{Remark (Monotonicity and calibration-data reuse).}
Because the Platt optimizer enforces $T>0$ a priori ($a = 1/T \ge 10^{-3}$), $\hat{p} = \sigma(s/T + b)$ is strictly increasing in the frozen raw verifier log-odds $s$ for every calibration draw. Hence, for every risk level $\alpha$, thresholding $\hat{p} > \hat{\tau}(\alpha)$ induces the exact same early-exit decision set as applying \cref{eq:crc} directly to the parameter-free raw score $s$ (with threshold $s_{\hat{\tau}} = T(\sigma^{-1}(\hat{\tau}) - b)$). Fitting $(T, b)$ on the validation split therefore does not alter the CRC threshold partition or violate finite-sample exchangeability.

\begin{proof}[Proof of \cref{prop:dominance}]
Partition escalated queries $\mathcal{E} = \{\hat{p} \le \tau\}$ into three disjoint events: (1)~correctness agreement $\mathcal{E} \setminus \mathcal{D}_{\oplus}$ (where $Y_{\text{fast}} = Y_{\text{strong}}$, so blind overwriting, agreement preservation, and pairwise judging attain identical accuracy); (2)~geometrically agreeing one-sided conflicts $\mathcal{D}_{\oplus} \cap \mathcal{A}$ (where $\text{IoU}(b_{\text{fast}}, b_{\text{strong}}) \ge 0.7$ and Algorithm~\ref{alg:router} unconditionally retains $f_{\text{fast}}$); and (3)~geometrically disagreeing one-sided conflicts $\mathcal{D}_{\oplus} \cap \mathcal{A}^c$ (where Algorithm~\ref{alg:router} invokes the pairwise judge). By the law of total expectation over these three events, the accuracy difference between \method\ ($\text{Acc}_{\text{Arbiter}}$) and blind overwriting ($\text{Acc}_{\text{blind}}$) is
\begin{align*}
\Delta = \text{Acc}_{\text{Arbiter}} - \text{Acc}_{\text{blind}}
&= \mathbb{P}(\mathcal{D}_{\oplus}\cap\mathcal{A})\,\big(q_{\text{fast}}^{\mathcal{A}} - q_{\text{strong}}^{\mathcal{A}}\big)
 + \mathbb{P}(\mathcal{D}_{\oplus}\cap\mathcal{A}^c)\,\big(p_{\text{judge}} - q_{\text{strong}}^{\mathcal{A}^c}\big).
\end{align*}
Similarly, relative to retaining $f_{\text{fast}}$ on $\mathcal{D}_{\oplus}\cap\mathcal{A}^c$, the judge changes accuracy by $\mathbb{P}(\mathcal{D}_{\oplus}\cap\mathcal{A}^c)(p_{\text{judge}} - q_{\text{fast}}^{\mathcal{A}^c})$. Since $\mathbb{P}(\mathcal{D}_{\oplus}\cap\mathcal{A}^c) > 0$, pairwise judging beats both standalone predictors on $\mathcal{D}_{\oplus}\cap\mathcal{A}^c$ if and only if $p_{\text{judge}} > \max(q_{\text{fast}}^{\mathcal{A}^c}, q_{\text{strong}}^{\mathcal{A}^c})$.

\emph{Empirical verification on held-out O365 test ($n=1500$, 100\% recovery):} there are $206$ one-sided R@0.5 conflicts ($13.7\%$ of queries; $1169$ both correct, $125$ both wrong). Exactly $12$ conflicts ($5.8\%$) lie in $\mathcal{D}_{\oplus}\cap\mathcal{A}$, where retaining $f_{\text{fast}}$ wins $9$ vs.\ $3$ ($q_{\text{fast}}^{\mathcal{A}}=75.0\%$ vs.\ $q_{\text{strong}}^{\mathcal{A}}=25.0\%$, contributing $+0.40$ points), while $194$ conflicts ($94.2\%$) lie in $\mathcal{D}_{\oplus}\cap\mathcal{A}^c$, where the judge attains $p_{\text{judge}}=66.5\%$ vs.\ $q_{\text{strong}}^{\mathcal{A}^c}=51.0\%$ (contributing $+2.00$ points), summing exactly to the observed $+2.40$-point gain ($84.73\% \to 87.13\%$).
\end{proof}

\section{Calibration Across Specialist Families}
\label{app:calibration}

\subsection{Paired Comparisons at the Reference Budget}
\label{app:paired_reference}
On held-out O365 at the nominal 20\% budget, the reference system improves Recall@0.5 by $2.53 \pm 1.00$ points over the specialist (95\% paired bootstrap CI from $1.53$ to $3.53$, $49{:}11$, exact McNemar $p=7.6{\times}10^{-7}$) and by $2.67$ points over the generalist (95\% CI from $1.13$ to $4.20$, $93{:}53$, $p=0.0012$). Strict Recall@0.9 also improves significantly: $+1.33$ points over the specialist (95\% CI from $0.60$ to $2.07$, $26{:}6$, exact McNemar $p=5.4{\times}10^{-4}$) and $+5.47$ points over the generalist (95\% CI from $3.20$ to $7.67$, $195{:}113$, $p=3.5{\times}10^{-6}$). On ReasonSeg test the gIoU improvements are $1.5 \pm 1.2$ points over the specialist and $5.3$ points over the generalist (95\% CI from $3.2$ to $7.5$). At this budget the judge's gain over blind replacement is not significant ($+0.4$ gIoU, 95\% CI from $-0.5$ to $1.3$); agreement alone has lower cIoU ($60.8$ vs.\ $61.9$).

\subsection{Alternative Gating Scores}
\label{app:gating_controls}
\Cref{tab:routing_baselines} replaces only the gating score, keeping adjudication and validation-frozen thresholds. Single-signal baselines reach $0.53$--$0.60$ AUROC on held-out O365. At the 20\% budget the dual-view verifier beats them by $1.1$--$2.3$ points of Recall@0.5 ($p\le0.016$), and random escalation by $2.0$ points. A logistic gate fitted on validation to the verifier plus four cheap features raises AUROC to $0.751$ but does not raise recall ($87.0\%$, $p=0.24$ versus the dual-view verifier). Ranking specialist errors need not rank recoverable errors. At the 50\% budget the gap to the best single-signal baseline shrinks to $0.40$ points ($87.53$ vs.\ $87.13$): adjudication can reject poor alternatives acquired by a weaker gate.

\paragraph{Calibration across domains.} On ReasonSeg, raw/temperature/Platt ECE is .1872/.0638/.0612 for Xiaomi-Lens-0 and .2523/.1177/.0446 for WeVisOne-4B, with AUROC .691 and .585 respectively. The differences illustrate that calibration quality depends on the evaluation distribution. On held-out splits (\cref{tab:main}), Xiaomi-Lens-0 reaches 82.93/49.33 R@0.5/0.9 on O365 test ($n=1500$) and 69.33/68.41 gIoU/cIoU on ReasonSeg test ($n=777$ first-text), showing strong cumulative mask overlap despite lower O365 strict box recall.
\begin{table}[t]
\centering
\caption{\textbf{Further single models on the development splits.} Same scoring as \cref{tab:main}; best \textbf{bold}, second \second{underlined}. Xiaomi-Lens-0 held-out results also appear in \cref{tab:main}.}
\label{tab:single_models}
\footnotesize
\renewcommand{\arraystretch}{0.96}
\setlength{\tabcolsep}{8pt}
\begin{tabular}{@{}lcccc@{}}
\toprule
& \multicolumn{2}{c}{\textbf{Ref-L4 O365 val}} & \multicolumn{2}{c}{\textbf{ReasonSeg val}} \\
\cmidrule(lr){2-3}\cmidrule(l){4-5}
\textbf{Model} & @0.5\,\up & @0.9\,\up & gIoU\,\up & cIoU\,\up \\
\midrule
SAM3, text prompt (0.84B) & 50.8 & 31.2 & 22.4 & 17.2 \\
Sa2VA-Qwen3-VL-4B & 69.1 & 31.7 & 63.2 & \second{66.5} \\
LocateAnything-3B + SAM2.1-L & 77.7 & 46.9 & 49.3 & 26.2 \\
Qwen3-VL-2B + SAM2.1-L & 78.1 & 47.9 & 59.5 & 44.9 \\
WeVisOne-VL-2B & 82.1 & \best{51.5} & \second{69.1} & 61.1 \\
Qwen3-VL-4B + SAM2.1-L & 82.3 & \second{51.3} & 68.3 & 55.0 \\
Xiaomi-Lens-0 (4B, \texttt{<think>}) & \second{82.9} & 48.3 & \best{72.8} & \best{70.3} \\
Qwen3-VL-8B + SAM2.1-L & \best{83.5} & 51.2 & 68.5 & 60.0 \\
\bottomrule
\end{tabular}
\end{table}

\section{Risk Control and Fusion Ablations}
\label{app:crc_tables}

Complementing \cref{sec:exp_calib} and \cref{eq:crc_main}, \cref{tab:crc_full} reports the complete zero-shot Conformal Risk Control (CRC) evaluation under the \emph{exact deployed protocol} (native-box Ref-L4 O365 test, $n=1500$, calibrated on O365 val $n=1500$; first-text mask-loss ReasonSeg test, $n=777$, calibrated on ReasonSeg val $n=196$, where base mean $1-\text{gIoU}$ shifts from $0.2352$ to $0.3019$). \cref{tab:size_ablation} compares our 2-parameter equal-weight Platt formulation against 3--5 parameter learned view-weighted and size-aware logistic fusion heads; the learned size-interaction weight is effectively zero ($-0.001$), showing little benefit from the additional parameters in this evaluation.

\begin{table}[t]
\centering
\caption{\textbf{Full Conformal Risk Control (CRC) evaluation under the exact deployed protocol} (calibrated strictly on validation via \cref{eq:crc_main} with strict exit $s>\hat{\tau}(\alpha)$ on the raw dual-view log-odds $s$-scale, so Platt fitting on the same split does not enter the finite-sample guarantee, and evaluated zero-shot on unseen test sets). Alongside the bounded unconditional joint risk $\hat{R}_{\text{test}}=\mathbb{E}[\mathbb{I}[\text{exit}]\ell]$, we report the conditional risk given exit $\hat{R}_{\mid\text{exit}}=\mathbb{E}[\ell\mid\text{exit}]$ (not controlled at level $\alpha$) for transparency. Top: Ref-L4 O365 native-box test ($n=1500$), where 5/5 levels are satisfied and $\alpha=0.08$ hits $87.40/57.07$ R@0.5/0.9 at $23.0\%$ calls. Bottom: ReasonSeg first-text mask-loss test ($n=196\to 777$, $\ell=1-\text{mask IoU}$, $+6.7$\,pp base-loss shift, 1/5 satisfied).}
\label{tab:crc_full}
\footnotesize
\renewcommand{\arraystretch}{0.88}
\setlength{\tabcolsep}{2.5pt}
\begin{tabular*}{\textwidth}{@{\extracolsep{\fill}}lcccccccc@{}}
\toprule
\textbf{Split (Val $\to$ Test)} & \textbf{$\alpha$} & \textbf{$\hat{\tau}_s(\alpha)$} & \textbf{$\hat{R}_{\text{test}}$} & \textbf{$\hat{R}_{\mid\text{exit}}$} & \textbf{Loss Sum} & \textbf{$\le\alpha$?} & \textbf{Esc.} & \textbf{\method\ Score} \\
\midrule
O365 native ($1500 \to 1500$) & 0.03 & $+6.125$ & \best{0.0233} & 0.0601 & 35/1500 & PASS & 61.2\% & 87.40/56.27 \\
O365 native ($1500 \to 1500$) & 0.05 & $+2.500$ & \best{0.0440} & 0.0720 & 66/1500 & PASS & 38.9\% & 87.20/56.73 \\
O365 native ($1500 \to 1500$) & 0.08 & $-0.125$ & \best{0.0733} & 0.0952 & 110/1500 & PASS & 23.0\% & \best{87.40/57.07} \\
O365 native ($1500 \to 1500$) & 0.10 & $-1.625$ & \best{0.0920} & 0.1094 & 138/1500 & PASS & 15.9\% & 86.87/56.87 \\
O365 native ($1500 \to 1500$) & 0.12 & $-4.500$ & \best{0.1147} & 0.1240 & 172/1500 & PASS & 7.5\% & 86.60/56.67 \\
\midrule
ReasonSeg mask ($196 \to 777$) & 0.05 & $+10.875$ & \best{0.0408} & 0.1626 & 31.70/777 & PASS & 74.9\% & 70.69/64.00 \\
ReasonSeg mask ($196 \to 777$) & 0.08 & $+7.625$ & 0.0906 & 0.1967 & 70.43/777 & Shift ($+0.011$) & 53.9\% & 71.13/63.46 \\
ReasonSeg mask ($196 \to 777$) & 0.10 & $+6.000$ & 0.1181 & 0.2071 & 91.73/777 & Shift ($+0.018$) & 43.0\% & 71.55/63.79 \\
ReasonSeg mask ($196 \to 777$) & 0.15 & $+3.250$ & 0.1766 & 0.2407 & 137.20/777 & Shift ($+0.027$) & 26.6\% & 71.29/62.21 \\
ReasonSeg mask ($196 \to 777$) & 0.20 & $-1.250$ & 0.2494 & 0.2757 & 193.82/777 & Shift ($+0.049$) & 9.5\% & 71.03/62.44 \\
\bottomrule
\end{tabular*}
\end{table}

\par\medskip\noindent\begin{minipage}{\linewidth}
\centering
\captionof{table}{\textbf{Equal-weight 2-parameter Platt vs.\ learned view/size-aware logistic fusion} fitted on Ref-L4 O365 val ($n=1500$) and evaluated zero-shot on held-out Ref-L4 O365 test ($n=1500$). These numbers come from an earlier version of the pipeline (mask-derived boxes with offline top-20\% truncation and Stage-2 judging), so absolute AUROC and accuracy differ from \cref{tab:routing_baselines}; only the comparison between heads is meaningful.}
\label{tab:size_ablation}
\footnotesize
\setlength{\tabcolsep}{3pt}
\begin{tabular*}{\textwidth}{@{\extracolsep{\fill}}lccccc@{}}
\toprule
\textbf{Calibration Fusion Head} & \textbf{Params} & \textbf{Held-Out AUROC\,\up} & \textbf{Held-Out ECE\,\down} & \textbf{@20\% Acc\,\up} & \textbf{Learned Weights} \\
\midrule
\oursrow \textbf{Equal-2p (default)} & 2 & 0.7219 & \best{0.0189} & 86.53\% & $[+0.139,\; +1.242]$ \\
View-3p ($w_f s_{\text{full}} + w_c s_{\text{crop}} + b$) & 3 & 0.7248 & 0.0191 & 86.40\% & $[+0.080,\; +0.060,\; +1.232]$ \\
Size-4p ($+ w_s \log a \cdot (s_{\text{full}}-s_{\text{crop}})$) & 4 & 0.7247 & \best{0.0189} & 86.40\% & $w_s = -0.001$ \\
Size-5p ($+ w_a \log a$) & 5 & 0.7257 & 0.0224 & 86.60\% & $w_s = -0.001,\; w_a = -0.060$ \\
\bottomrule
\end{tabular*}
\end{minipage}\par\medskip

\section{Qualitative Results and Failure Analysis}
\label{app:qual}

\begin{figure}[!tb]
    \centering
    \includegraphics[width=0.94\textwidth]{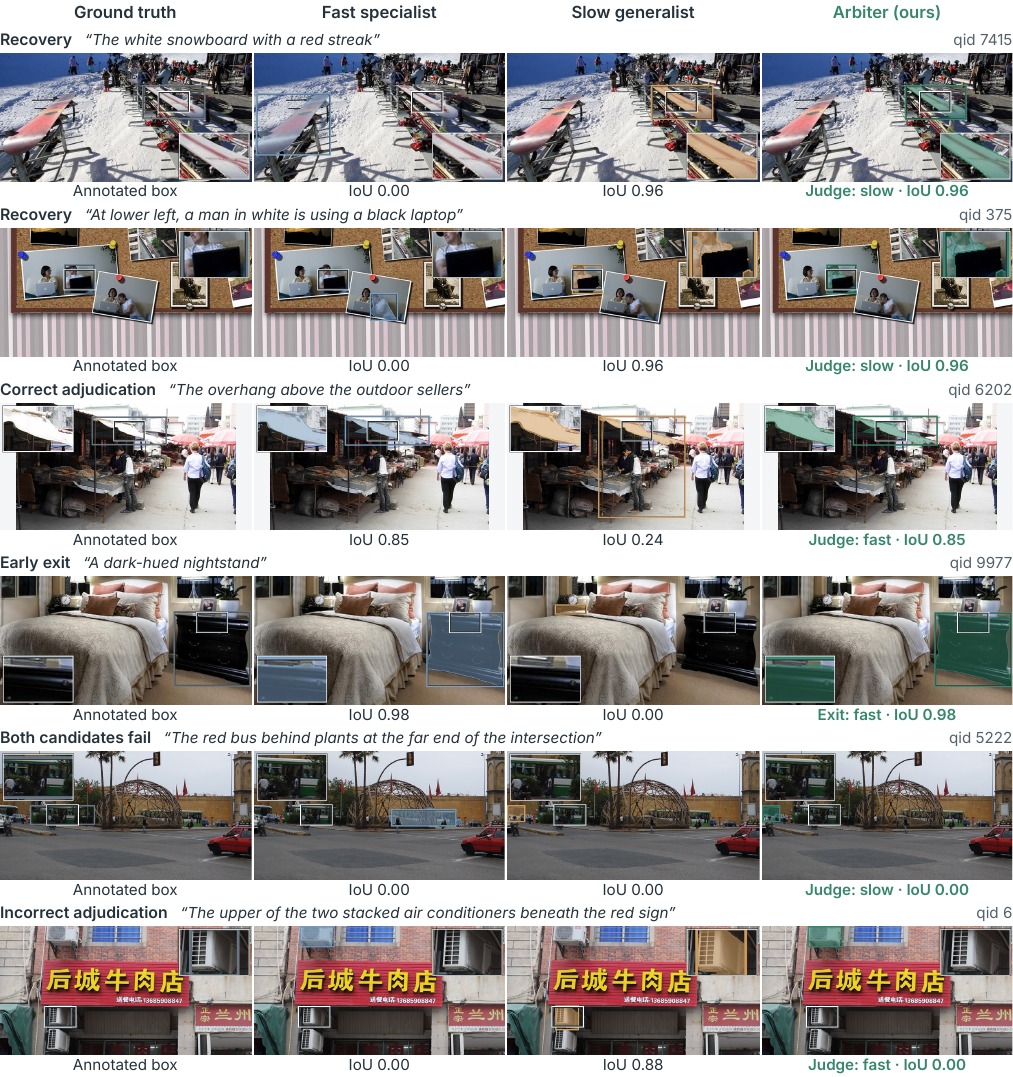}
    \caption{\textbf{The judge can preserve a correct specialist box or reject the only correct candidate.} On Ref-L4 O365 test, we select distinct images across five decision outcomes, preferring prior examples, then first queries and lowest IDs; the sixth row follows the same priority. Scores are box IoUs against human annotations. Predicted masks are CPU replays; the unselected generalist on an early exit is shown for comparison.}
    \label{fig:qual_ext}
\end{figure}

\begin{figure}[!tb]
    \centering
    \includegraphics[width=0.90\textwidth]{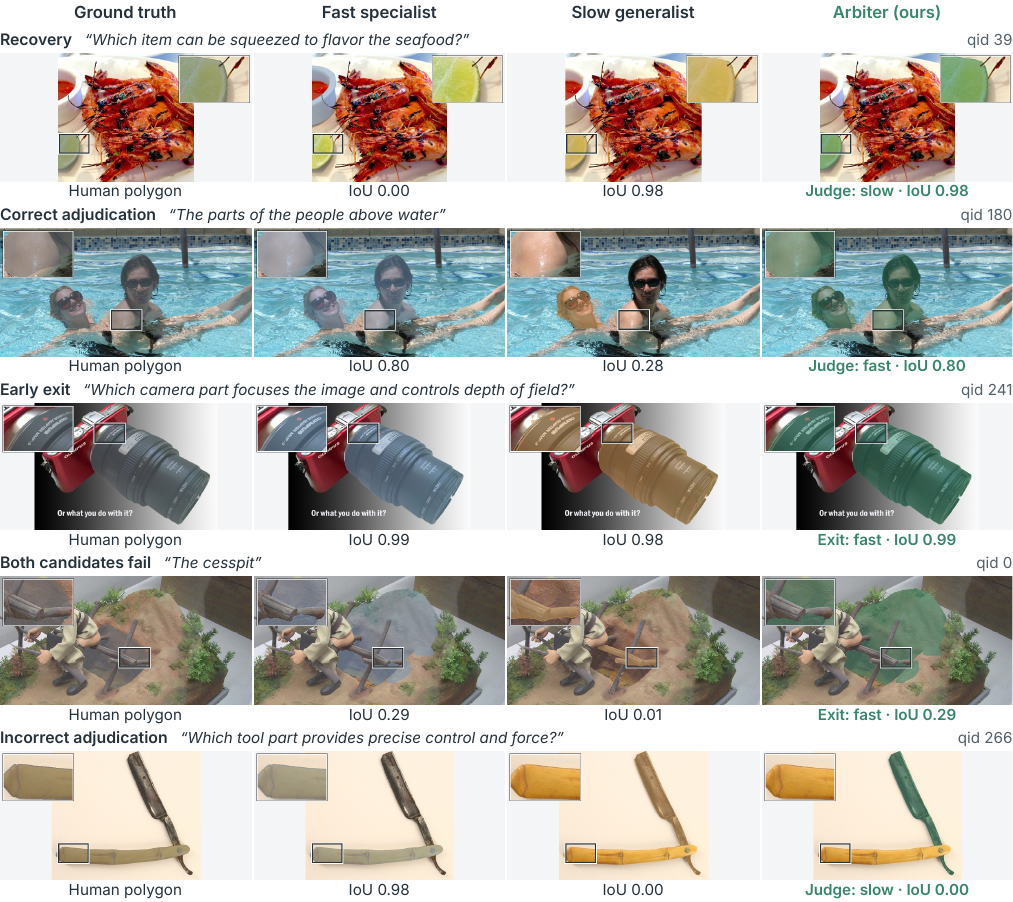}
    \caption{\textbf{A disagreement can rescue a missed mask or overwrite the correct one.} We select one ReasonSeg validation image per outcome, preferring prior examples, then first expressions and lowest query IDs. Queries 39 and 241 are paraphrases; the other three are first expressions. IoUs compare CPU-replayed masks against human polygons. For query 0, the replayed specialist scores 0.29 versus 0.31 in the original run; both fall below 0.5.}
    \label{fig:res_masks_full}
\end{figure}

Complementing the ablation results in \cref{sec:exp_calib} (\cref{tab:ablation}) and the scope boundaries in \cref{app:limitations}, the two galleries below illustrate decisions at the frozen 20\% validation budget, not the prevalence of failure modes. Quantitatively, the residual 12.60\% errors ($189/1500$) on held-out O365 at 20\% budget decompose cleanly into 8.33\% ($125$) shared blind spots where both models miss, 2.87\% ($43$) Stage-1 gate misses (false early exits), 1.40\% ($21$) Stage-2 judge errors on escalated conflicts, and 0.00\% ($0$) agreement-preservation errors; sweeping the agreement threshold $\gamma\in\{0.5,0.6,0.7,0.8,0.9\}$ shifts O365 20\% R@0.5/0.9 by at most 0.14/0.07 pts (87.33\%--87.47\% / 57.00\%--57.07\%), confirming insensitivity to $\gamma$. On held-out O365 (\cref{fig:qual_ext}), adjudication preserves the specialist's overhang but chooses the wrong air conditioner; neither candidate localizes the distant bus. On ReasonSeg validation (\cref{fig:res_masks_full}), the judge preserves the specialist on the people-above-water query but chooses the blade instead of the annotated razor handle. Early exit does not guarantee correctness: both candidates miss the cesspit. Generalist outputs shown on early exits are offline comparisons, not extra calls by the policy.

\section{Model Selection and Resource Trade-offs}
\label{app:frontier}

\subsection{Operating Points and Component Swaps}
\begin{table}[!tb]
\centering
\caption{\textbf{Cost on a single GPU (batch=1).} System rows combine component latencies with held-out O365 test trigger rates at the 20\% nominal budget (additive estimates, not direct end-to-end serving). The official decoder saves generalist-tier GPU time; prefix prefill reduces estimated latency with separate accuracy trade-offs.}
\label{tab:latency}
\footnotesize
\setlength{\tabcolsep}{4pt}
\begin{tabular*}{\textwidth}{@{\extracolsep{\fill}}lrrr@{}}
\toprule
\textbf{Component} & \textbf{ms} & \textbf{GB} & \textbf{Trigger} \\
\midrule
WeVisOne-4B (official) & 1633.6 & 16.2 & 100\% \\
WeVisOne-4B (prefix prefill$^\ddagger$) & 733.5 & 16.2 & 100\% \\
Dual-view gate (Qwen3-VL-4B) & 298.0 & 10.1 & 100\% \\
Qwen3.5-9B+SAM (3-tier) & 1498.4 & 19.6 & 22.4\% \\
Qwen3-VL-32B+SAM2.1-L & 1993.1 & 63.3 & 22.4\% \\
32B self-judge (2 passes) & 585.5 & 63.3 & 8.7\% \\
\midrule
\textbf{System} & \textbf{ms} & \multicolumn{2}{c}{\textbf{Generalist ms/query}\,\down} \\
\midrule
32B + SAM2.1-L alone & 1993.1 & \multicolumn{2}{c}{1993.1} \\
\method, official decoder & 2428.8 & \multicolumn{2}{c}{\second{497.2}} \\
\method, prefix prefill$^\ddagger$ & 1528.7 & \multicolumn{2}{c}{\second{497.2}} \\
3-tier, prefix prefill$^\ddagger$ & 1532.0 & \multicolumn{2}{c}{\best{164.8}} \\
\bottomrule
\end{tabular*}
\vspace{1pt}
{\footnotesize $^\ddagger$Separate decoder prototype; held-out accuracy uses official outputs.}
\end{table}

\begin{table}[!tb]
\centering
\caption{\textbf{Practical operating choices and role-specific component swaps.} (a)~Held-out O365 test operating points using val-frozen thresholds (progressive adds Qwen3.5-9B+SAM2.1-L). (b--c)~Development-only Stage-1 verifier and Stage-2 recovery swaps on O365 val under the earlier mask-box/blind-replacement protocol (not directly comparable to panel~a). Peak GB is per component, not concurrent residency.}
\label{tab:system_choices}
\footnotesize
\renewcommand{\arraystretch}{0.96}
\setlength{\tabcolsep}{4pt}

\textbf{(a) Held-out O365 test operating points ($n=1500$)}\\[2pt]
\begin{tabular*}{\textwidth}{@{\extracolsep{\fill}}llrrrr@{}}
\toprule
\textbf{Operating point} & \textbf{Recovery implementation} & \textbf{R@0.5} & \textbf{R@0.9} & \textbf{9B calls} & \textbf{32B calls}\\
\midrule
Economical (10\%) & Reference (32B) & 87.00 & 56.87 & 0.00\% & 11.13\%\\
\oursrow Balanced (20\%) & Reference (32B) & 87.40 & \textbf{57.07} & 0.00\% & 22.40\%\\
Higher budget (50\%) & Reference (32B) & 87.53 & 56.60 & 0.00\% & 53.93\%\\
\oursrow Progressive (20\%) & 9B + 32B (3-tier) & 87.53 & 56.93 & 22.40\% & \textbf{8.27\%}\\
\bottomrule
\end{tabular*}

\vspace{6pt}
\begin{minipage}[t]{0.48\textwidth}
\centering
\textbf{(b) Stage-1 verifier swaps (O365 val)}\\[2pt]
\begin{tabular*}{\linewidth}{@{\extracolsep{\fill}}lrrr@{}}
\toprule
\textbf{Verifier} & \textbf{AUROC} & \textbf{@20\%} & \textbf{GB}\\
\midrule
Qwen3.5-0.8B & 0.706 & 85.40 & 2.08\\
Qwen3.5-2B & 0.711 & 86.00 & 4.50\\
InternVL3-8B & 0.720 & 86.40 & 15.90\\
\bottomrule
\end{tabular*}
\end{minipage}
\hfill
\begin{minipage}[t]{0.49\textwidth}
\centering
\textbf{(c) Stage-2 recovery swaps (O365 val)}\\[2pt]
\begin{tabular*}{\linewidth}{@{\extracolsep{\fill}}lrrr@{}}
\toprule
\textbf{Recovery (+SAM2.1-L)} & \textbf{Single} & \textbf{@20\%} & \textbf{GB}\\
\midrule
Qwen3.5-9B & 83.53 & 86.20 & 19.64\\
Qwen3.6-27B & 83.47 & 86.20 & 55.40\\
Qwen3.6-35B-A3B & 82.07 & 86.00 & 70.70\\
\bottomrule
\end{tabular*}
\end{minipage}
\end{table}

The economical and balanced settings trade recovery calls against strict localization; a higher budget can benefit mask cIoU ($63.73$ at 50\% vs.\ $62.72$ at 20\% on ReasonSeg test). The progressive setting cuts 32B generalist calls without a significant accuracy loss. At the nominal 20\% budget it reaches $87.53\%$ Recall@0.5 with $8.27\%$ 32B calls and $22.4\%$ 9B calls ($+2.80$ points over standalone 32B, $p=5.3{\times}10^{-4}$). Relative to the two-tier reference, the difference is $+0.13$ points at 20\% ($p=0.81$) and $-0.53$ at 100\%; the differences are not significant across the tested budgets. Estimated serial latency is $1532$ versus $1529$\,ms with prefix prefill, and a geometric majority is absent on $2.0\%$ of test queries. Compact recovery models fit lower-memory hardware: an earlier WeVisOne-4B to Qwen3.5-9B run reached $86.27$ Recall@0.5 under a historical protocol not yet reconciled with the final native-box protocol (\cref{app:exploration}).

InternVL3-8B earns $0.720$ verifier AUROC and $86.40$ Recall@0.5 at 20\% acquisition in development, despite an incomplete standalone grounding run. Qwen3.5-0.8B reaches $0.706$ AUROC with $2.08$\,GB extra memory, and Qwen3.5-2B matches the reference verifier's $86.00$ at the same budget. Qwen3.5-9B and Qwen3.6-27B both reach $86.20$ as recovery models under the development replacement protocol, despite different peak component memory. Compare options on representative validation data and measure latency and concurrent memory on the target serving hardware.

\subsection{Role-Specific Model Sweeps}
To evaluate the breadth of \method's modular plug-and-play interface and push toward the global accuracy--latency--VRAM Pareto frontier, we conduct a systematic sweep across \textbf{five model generations} (Qwen2.5-VL, Qwen3-VL, Qwen3.5, Qwen3.6, Qwen3.8), \textbf{three distinct VLM families} (Qwen, OpenGVLab InternVL3, Google Gemma-3/4), \textbf{ultra-compact models} ($0.8\text{B}$--$9\text{B}$), \textbf{sparse MoE} (35B-A3B with 3B active parameters), and \textbf{a QAT-Q4 verifier} on Ref-L4 O365 val ($n=1500$).

FP8 and AWQ runners were implemented, but the committed result summaries do not contain complete measurements; we therefore exclude them from the evaluated frontier. Partial generalist runs for Qwen2.5-VL-3B ($n=658$: $9.12/13.37$ raw/SAM R@0.5, $72.95$ S20) and InternVL3-8B ($n=173$: $28.90/30.06$ raw/SAM R@0.5, $71.68$ S20) are also excluded from \cref{tab:frontier_slow} and ranking. The InternVL verifier run is complete.
\begin{table}[!tb]
\centering
\caption{\textbf{Systematic Stage-1 verifier sweep across five generations, three VLM families, ultra-compact, and quantized models} on Ref-L4 O365 val ($n=1500$, routing WeVisOne-4B $\to$ Qwen3-VL-32B+SAM2.1-L). The completed verifier runs use frozen weights; downstream utility varies across implementations. This sweep uses a simpler protocol than the main paper: every branch outputs the box of its SAM2.1-L mask, the lowest-scoring 20\%/30\% of queries are escalated, and the 32B answer overwrites the specialist (no Stage~2). Absolute values are not comparable with \cref{tab:main}. Reference and baseline rows are retained from earlier profiles; timing across devices is not a controlled ranking. See the discussion below for reference-record discrepancies.}
\label{tab:frontier_verifiers}
\footnotesize
\setlength{\tabcolsep}{0pt}
\begin{tabular*}{\textwidth}{@{\extracolsep{\fill}}lllccccc@{}}
\toprule
\textbf{Stage-1 Verifier} & \textbf{Family} & \textbf{Size} & \textbf{VRAM (GB)} & \textbf{AUROC\,\up} & \textbf{@20\%\,\up} & \textbf{@30\%\,\up} & \textbf{2-View (ms)\,\down} \\
\midrule
Token Entropy (Fast) & Baseline & 0B & 0.0 & 0.616 & 84.60\% & 85.27\% & $<1$ \\
SigLIP2-Base & Dual-Enc & 0.4B & 0.9 & 0.595 & 84.53\% & 85.20\% & 22.0 \\
Self-Verify (WeVisOne-4B) & Self & 0B extra & 0.0 & 0.707 & 85.40\% & 85.93\% & 195.0 \\
\midrule
Qwen3-VL-2B & Qwen3 & 2B & 4.6 & 0.674 & 85.33\% & 85.73\% & 170.0 \\
Qwen3-VL-4B (Default) & Qwen3 & 4B & 8.8 & 0.735 & 86.00\% & 86.40\% & 220.0 \\
Qwen2.5-VL-3B & Qwen2.5 & 3B & 7.5 & 0.700 & 86.27\% & 86.40\% & 347.7 \\
Qwen2.5-VL-7B & Qwen2.5 & 7B & 15.8 & 0.688 & 85.73\% & 86.20\% & 334.1 \\
Qwen3.5-0.8B & Qwen3.5 & 0.8B & 2.1 & 0.706 & 85.40\% & 85.93\% & 223.4 \\
\oursrow Qwen3.5-2B & Qwen3.5 & 2B & 4.5 & 0.711 & 86.00\% & 85.93\% & 285.6 \\
Qwen3.5-9B & Qwen3.5 & 9B & 19.3 & \best{0.753} & 86.27\% & 86.67\% & 328.7 \\
\oursrow Qwen3.8-4B-Distill & Qwen3.8 & 4B-Dist & 9.5 & 0.738 & 86.20\% & 86.07\% & 311.7 \\
\oursrow Qwen3.8-9B-Distill & Qwen3.8 & 9B-Dist & 18.8 & 0.750 & 86.07\% & \best{86.93\%} & 355.6 \\
\oursrow InternVL3-8B & InternVL3 & 8B & 15.9 & 0.720 & \best{86.40\%} & \best{86.93\%} & 141.8 \\
Gemma-3-12B-QAT-Q4 & Gemma-3 & 12B-QAT & 24.2 & 0.677 & 85.27\% & 85.40\% & 224.8 \\
Gemma-4-12B & Gemma-4 & 12B & 24.0 & 0.720 & 85.60\% & 85.93\% & 243.9 \\
\bottomrule
\end{tabular*}
\end{table}

\begin{figure}[!tb]
\centering
\includegraphics[width=\textwidth,keepaspectratio]{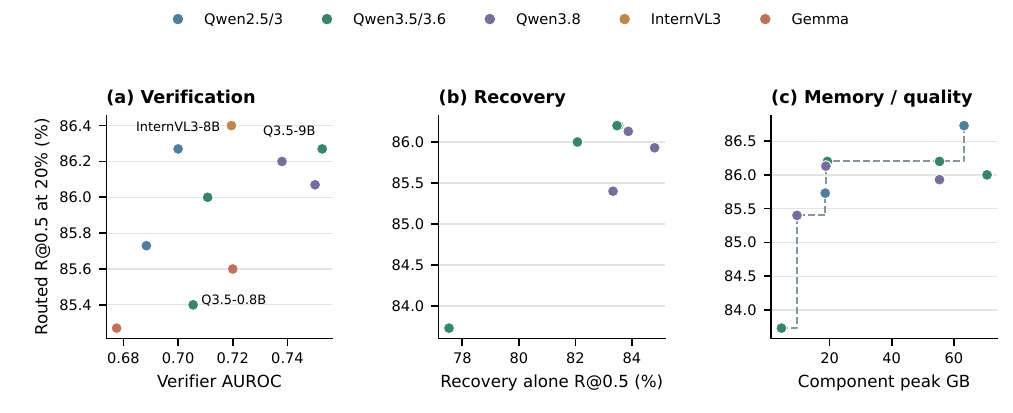}
\caption{\textbf{Model capability and role-specific utility are not identical.} O365 val under the earlier mask-box/blind-replacement protocol. Left: non-reference verifier sweep. Center: recovery backbone sweep. Right: component peak memory and routed accuracy, including 8B/32B reference rows. The dashed staircase marks the nondominated set within that panel only (not a measured end-to-end deployment frontier). Exact numbers: \cref{tab:frontier_verifiers,tab:frontier_slow}.}
\label{fig:frontier_roles}
\end{figure}

\paragraph{Do better stand-alone models make better cooperating systems?}
\cref{fig:frontier_roles} relates verifier AUROC to routed accuracy, and recovery stand-alone accuracy to the accuracy after collaboration. A separate panel uses peak component memory, not simultaneous system residency. The plots use completed development rows only; the unified recovery table retains incomplete runs, peak memory, and the raw-box/SAM controls. Higher verifier AUROC is not sufficient to guarantee a higher routed result. The reference-verifier timing and routed values are not consistent across historical profiles; we omit this row from the scatter comparison and retain the separately documented reference in \cref{tab:frontier_verifiers}. FP8/AWQ runs remain unverified.

\begin{table}[!tb]
\centering\small
\caption{\textbf{Recovery models: independent quality, collaborative utility, and resources.} O365 val under the earlier mask-box/blind-replacement protocol. All recovery backbones use SAM2.1-L; WeVisOne is the specialist reference. GB is peak component memory, not concurrent system residency. Scores are percentages. Box/SAM: raw/refined box R@0.5; S@.9: refined R@0.9; S20/S30: routed R@0.5 with SAM at 20/30\%; B20: routed R@0.5 with raw boxes at 20\%. Partial rows use available examples only.}
\label{tab:frontier_slow}\label{tab:frontier_full_record}
\setlength{\tabcolsep}{3pt}
\begin{tabular*}{\textwidth}{@{\extracolsep{\fill}}lrrrrrrrrr@{}}
\toprule
Model & $n$ & GB & Box & SAM & S@.9 & Union & S20 & S30 & B20\\
\midrule
WeVisOne-VL-4B (Fast Ref) & 1500 & 16.2 & 84.00 & 83.87 & 50.47 & -- & -- & -- & --\\
Qwen3-VL-8B & 1500 & 18.6 & 83.67 & 83.53 & 52.20 & 90.07 & 85.73 & -- & --\\
Qwen3-VL-32B & 1500 & 63.3 & 86.13 & 85.93 & 51.53 & 91.40 & 86.73 & -- & --\\
Qwen3.5-2B & 1500 & 4.5 & 78.00 & 77.53 & 47.47 & 89.73 & 83.73 & 82.40 & 83.80\\
Qwen3.8-4B-Distill & 1500 & 9.5 & 83.60 & 83.33 & 51.33 & 89.93 & 85.40 & 85.00 & 85.53\\
\oursrow Qwen3.5-9B & 1500 & 19.3 & 84.40 & 83.53 & 52.53 & 90.53 & 86.20 & 85.73 & 86.40\\
Qwen3.8-9B-Distill & 1500 & 18.8 & 84.53 & 83.87 & 53.00 & 90.60 & 86.13 & 85.80 & 86.47\\
\oursrow Qwen3.6-27B & 1500 & 55.4 & 83.53 & 83.47 & 52.67 & 90.87 & 86.20 & 85.53 & 86.33\\
Qwen3.8-27B & 1500 & 55.4 & 85.27 & 84.80 & 52.93 & 91.47 & 85.93 & 86.07 & 86.07\\
Qwen3.6-35B-A3B & 1500 & 70.7 & 82.67 & 82.07 & 50.87 & 90.53 & 86.00 & 85.27 & 86.20\\
\bottomrule
\end{tabular*}
\end{table}

\section{Iterative Recovery: Consensus versus Self-Refinement}
\label{app:iterative}

Complementing \cref{sec:diag_destructive} and the 3-tier results in \cref{tab:main}, we compare two ways of spending more compute on the queries the gate escalates. \textbf{Heterogeneous 3-tier cascade:} escalated queries first go to a 24\,GB generalist (Qwen3.5-9B+SAM2.1-L); if Tier~1 and Tier~2 agree ($\text{IoU}\ge0.7$) we stop, and only the remaining disagreements wake Qwen3-VL-32B, whose answer is combined with the other two by geometric majority. \textbf{Homogeneous visual-feedback refinement ($R=1,2,3$):} the generalist sees its own box drawn on the image and proposes a corrected box, either replacing the previous one (blind) or subject to \method's self-judge (guard).

\begin{table}[!tb]
\centering
\caption{\textbf{3-tier consensus cascade vs.\ 2-tier \method.} Budgets are val-frozen quantiles of the Stage-1 score; the fast branch keeps its native box and every slow branch uses its SAM2.1-L mask-derived box. Tier~3 (32B) runs only when Tier~1 and Tier~2 disagree ($\text{IoU}<0.7$), and the three answers are combined by geometric majority (falling back to Tier~3 32B when no pair agrees at $\text{IoU}\ge 0.7$, $\sim 2\%$ of queries). $p$: exact McNemar vs.\ standalone 32B at Recall@0.5.}
\label{tab:e16_cascade}
\footnotesize
\setlength{\tabcolsep}{0pt}
\begin{tabular*}{\textwidth}{@{\extracolsep{\fill}}lccccc@{}}
\toprule
\textbf{Routing} & \textbf{9B calls (\%)} & \textbf{32B calls (\%)} & \textbf{R@0.5\,\up} & \textbf{R@0.9\,\up} & \textbf{$p$ vs.\ 32B} \\
\midrule
\multicolumn{6}{@{}l}{\textit{Ref-L4 O365 val ($n=1500$); union upper bound 4B+32B $91.4\%$, 4B+9B+32B $92.9\%$}} \\
WeVisOne-4B (Tier 1) & -- & -- & 84.00 & 56.67 & -- \\
Qwen3.5-9B + SAM2.1-L (Tier 2) & 100 & -- & 83.53 & 52.53 & -- \\
Qwen3-VL-32B + SAM2.1-L (Tier 3) & -- & 100 & 85.93 & 51.53 & -- \\
2-tier \method\ @15\% & -- & 15.1 & 86.73 & 57.53 & $0.356$ \\
2-tier \method\ @20\% & -- & 20.3 & 87.00 & 57.47 & $0.188$ \\
2-tier \method\ @25\% & -- & 25.4 & 87.27 & 57.67 & $0.088$ \\
\oursrow 3-tier (4B$\to$9B$\to$32B) @15\% & 15.1 & \best{6.7} & 87.13 & 57.93 & $0.145$ \\
\oursrow 3-tier (4B$\to$9B$\to$32B) @20\% & 20.3 & \best{8.1} & 87.53 & 57.87 & $0.042$ \\
\oursrow 3-tier (4B$\to$9B$\to$32B) @25\% & 25.4 & \best{9.5} & 87.67 & 57.87 & $0.021$ \\
\midrule
\multicolumn{6}{@{}l}{\textit{Held-out Ref-L4 O365 test ($n=1500$, val-frozen $\tau$); union upper bound 4B+32B $91.7\%$, 4B+9B+32B $93.0\%$}} \\
WeVisOne-4B (Tier 1) & -- & -- & 84.87 & 55.73 & -- \\
Qwen3.5-9B + SAM2.1-L (Tier 2) & 100 & -- & 83.07 & 51.80 & -- \\
Qwen3-VL-32B + SAM2.1-L (Tier 3) & -- & 100 & 84.73 & 51.60 & -- \\
2-tier \method\ @15\% & -- & 15.9 & 86.87 & 56.87 & $0.014$ \\
2-tier \method\ @20\% & -- & 22.4 & 87.40 & 57.07 & $0.001$ \\
2-tier \method\ @25\% & -- & 26.9 & 87.13 & 56.93 & $0.003$ \\
\oursrow 3-tier (4B$\to$9B$\to$32B) @15\% & 15.9 & \best{6.4} & 86.93 & 56.73 & $0.011$ \\
\oursrow 3-tier (4B$\to$9B$\to$32B) @20\% & 22.4 & \best{8.3} & 87.53 & 56.93 & $5.3{\times}10^{-4}$ \\
\oursrow 3-tier (4B$\to$9B$\to$32B) @25\% & 26.9 & \best{9.5} & 87.47 & 56.80 & $4.8{\times}10^{-4}$ \\
\bottomrule
\end{tabular*}
\end{table}

\begin{table}[!tb]
\centering
\caption{\textbf{Closed-loop visual-feedback refinement on $n=283$ hard queries} (Ref-L4 O365 val; Recall@0.5 on this subset): the lowest-scoring 20\% of the queries on which every branch returned a parseable box. This is close to, but not identical with, the 305 queries the frozen gate escalates in the main protocol. Blind: the refined box replaces the previous one. Guard: \method's pairwise self-judge decides whether to accept it.}
\label{tab:e16_iter}
\footnotesize
\setlength{\tabcolsep}{0pt}
\begin{tabular*}{\textwidth}{@{\extracolsep{\fill}}lcccccccc@{}}
\toprule
\textbf{Refiner} & \textbf{Fast} & \textbf{R1 Blind} & \textbf{R1 Guard} & \textbf{R2 Blind} & \textbf{R2 Guard} & \textbf{R3 Blind} & \textbf{R3 Guard} \\
\midrule
Qwen3.5-9B + SAM2.1-L & 65.72 & 73.85 & 73.50 & 72.44 & 73.50 & 72.44 & 73.50 \\
Qwen3-VL-32B + SAM2.1-L & 65.72 & 76.68 & 78.80 & 77.03 & 79.15 & 77.39 & 79.15 \\
\bottomrule
\end{tabular*}
\end{table}

\paragraph{Takeaway.} The third opinion is cheaper and better than a second look. On held-out test, the 3-tier cascade at a val-frozen 20\% budget reaches $87.53\%$ with $8.3\%$ 32B calls ($+2.8$ over standalone 32B, $p=5.3{\times}10^{-4}$), matching 2-tier \method\ ($87.40\%$ at $22.4\%$) with $2.7\times$ fewer 32B calls; adding the 9B tier raises the union upper bound from $91.7\%$ to $93.0\%$. Refinement by the same model behaves differently (\cref{tab:e16_iter}). With blind replacement, Qwen3.5-9B drifts after its first round ($73.85\to72.44$), while Qwen3-VL-32B improves slowly ($76.68\to77.39$). The guard lifts 32B to $79.15$ on the hard subset, which is $86.40\%$ on the full val set, below both 2-tier \method\ under the same mask-box protocol ($86.80\%$) and the 3-tier cascade ($87.13\%$), and it costs extra 32B passes on every escalated query.

\section{Budget Robustness and Adjudication}
\label{app:budget_detail}

\cref{prop:dominance} reduces the choice of $\phi$ to $p_{\text{judge}}$ versus $q_{\text{strong}}$ on one-sided conflicts. \cref{fig:crossover}(a) measures both on held-out O365 test. At the 20\% budget they are equal ($73.8\%$ on $80$ conflicts) and judging ties blind overwriting ($+0.07$, $p=1$). At 100\% the specialist is right on half of $194$ conflicts ($q_{\text{strong}}=51.0\%$, 95\% Wilson CI from $44\%$ to $58\%$) while the self-judge is right on $66.5\%$ (from $60\%$ to $73\%$); blind overwriting falls to the 32B model's own $84.7\%$, and \method\ holds $87.1\%$ ($+2.4$, $p=1.3{\times}10^{-4}$). \emph{The crossover budget can be read off validation data.} On O365 val, the smallest budget at which $p_{\text{judge}}$ exceeds $q_{\text{strong}}$ is 25\% for the 32B self-judge ($77.4$ vs.\ $75.3$) and 50\% for a Qwen3-VL-4B judge ($68.7$ vs.\ $64.9$). At the 25\% budget read off validation, the held-out 32B judge ties $q_{\text{strong}}$ at $68.1\%$ and leads from 30\% on; the 4B judge stays below $q_{\text{strong}}$ through 25\%, ties it at 30\% ($62.7\%$), and leads from exactly 50\%. Thus the criterion says 4B judging itself does not pay before 50\%: the full 4B system is below blind overwriting at 20\% ($87.13$ vs.\ $87.33$) and $0.13$ above it at 30\%, where the two conflict probabilities are equal and the difference is the agreement rule.

The two parts of $\phi$ do different jobs. The agreement rule alone (keep the specialist when IoU $\ge 0.7$, otherwise take the 32B answer) accounts for most of the Recall@0.9 gain at small budgets: at 20\% the judge adds only $+0.3$ on top of it ($p=0.23$). The judge matters once more conflicts are escalated: at 50\% it adds $+1.1$ Recall@0.9 on O365 test ($p=0.007$), and at 100\% it adds $+2.0$ Recall@0.5 ($p=6.4{\times}10^{-4}$) and $+2.2$ Recall@0.9 ($p=1.9{\times}10^{-5}$). ReasonSeg masks show the same pattern more strongly: at 100\% the judge adds $+3.6$ gIoU over the agreement rule (95\% CI from $2.2$ to $5.1$) and $+4.5$ over blind overwriting (from $2.8$ to $6.3$). The practical consequence is \emph{budget robustness}. Over all seven budgets, the worst \method\ result on O365 test is $86.9\%$, above both single models, whereas blind overwriting bottoms out at $84.7\%$, below the specialist. On ReasonSeg test the worst \method\ result is $70.5$ gIoU (specialist: $69.8$), against $66.0$ for blind overwriting. Because val-frozen thresholds realize different escalation rates under shift, namely 22.4\% on O365 test and 21.2\% first-text (21.5\% all-query) on ReasonSeg for the same nominal 20\%, a policy whose accuracy does not depend on hitting the right budget is valuable in deployment.

\begin{table}[!tb]
\centering
\caption{\textbf{Disjoint incremental budget-slice decomposition on held-out Ref-L4 O365 ($n=1500$) and ReasonSeg test ($n=777$ first-text), using the exact Table~\ref{tab:main} 32B self-judge.}
Escalated queries are partitioned into disjoint verifier-score slices $[0,20\%]$, $(20\%,50\%]$, and $(50\%,100\%]$ matching realized Table~\ref{tab:main} call rates of 22.4\% and 53.9\% on O365 and 21.2\% and 48.4\% on ReasonSeg, so slice-weighted sums reproduce Tables~\ref{tab:main} and~\ref{tab:l1_full_reasonseg_test} exactly: O365 progresses $84.87\to 87.40\to 87.53\to 87.13$ and ReasonSeg progresses $69.81\to 71.32\to 71.49\to 70.48$.
Deltas are relative to stopping early (keeping WeVisOne-VL-4B), with 95\% paired bootstrap CIs (2k resamples).
Marginal utility reverses after 50\%: $[0,20\%]$ yields large gains, $(20\%,50\%]$ turns blind regression ($-2.54/-3.03$) into slight positive net gains ($+0.42/+0.63$, judge vs.\ blind CIs $>0$), and $(50\%,100\%]$ yields net loss vs.\ stopping early despite $+3.04/+6.11$ rescue over blind.}
\label{tab:marginal_slices}
\scriptsize
\setlength{\tabcolsep}{2.5pt}
\begin{tabular*}{\linewidth}{@{\extracolsep{\fill}}l r r r r r r@{}}
\toprule
\textbf{Benchmark / Slice} & $n$ & \textbf{Fast} & $\Delta_{\text{blind}}$ & $\Delta_{\text{judge vs.\ fast}}$ [95\% CI] & $\Delta_{\text{judge vs.\ blind}}$ [95\% CI] & $\Delta_{\text{judge vs.\ agree}}$ [95\% CI] \\
\midrule
\multicolumn{7}{@{}l}{\emph{Ref-L4 O365 test ($n=1500$, Recall@0.5; Recall@0.9 in parentheses; last col.\ 1,168-image clustered CI)}} \\
$[0,20\%]$ low-conf. & 336 & 66.07 (38.69) & $+11.01$ ($+0.89$) & $\mathbf{+11.31}$ [$+6.85,+15.77$] & $+0.30$ [$-2.38,+2.98$] & $+0.00$ [$-2.86,+2.70$] \\
$(20\%,50\%]$ mid-conf. & 473 & 85.62 (56.03) & $-2.54$ ($-5.92$) & $+0.42$ [$-2.11,+2.96$] & $\mathbf{+2.96}$ [$+0.85,+5.29$] & $\mathbf{+2.33}$ [$+0.21,+4.56$] \\
$(50\%,100\%]$ high-conf. & 691 & 93.49 (63.82) & $-3.91$ ($-5.35$) & $-0.87$ [$-2.17,+0.43$] & $\mathbf{+3.04}$ [$+1.45,+4.78$] & $\mathbf{+2.75}$ [$+1.15,+4.44$] \\
\midrule
\multicolumn{7}{@{}l}{\emph{ReasonSeg test ($n=777$ first-text, mask gIoU)}} \\
$[0,20\%]$ low-conf. & 165 & 50.35 & $+5.37$ & $\mathbf{+7.09}$ [$+1.46,+12.69$] & $+1.72$ [$-2.26,+5.97$] & $+2.35$ [$-1.27,+5.99$] \\
$(20\%,50\%]$ mid-conf. & 211 & 65.93 & $-3.03$ & $+0.63$ [$-2.62,+4.29$] & $\mathbf{+3.66}$ [$+0.15,+7.03$] & $\mathbf{+3.32}$ [$+0.12,+6.63$] \\
$(50\%,100\%]$ high-conf. & 401 & 79.86 & $-8.06$ & $-1.95$ [$-3.62,-0.25$] & $\mathbf{+6.11}$ [$+4.00,+8.31$] & $\mathbf{+4.30}$ [$+2.54,+6.21$] \\
\bottomrule
\end{tabular*}
\end{table}

\paragraph{Preregistered third-dataset test (RefCOCOg).}
On RefCOCOg val ($n=4{,}896$ expressions across $1{,}300$ images, all thresholds frozen from O365 val; previously used in our proposal-MAP development study but not to tune these thresholds), we preregistered five core predictions (P1--P5, locked before inference for this transfer run) and three addenda (A6--A8, locked after 4B specialist boxes but before verifier, 32B, or judge runs). Errors remain non-nested: 4B ($89.8\%/70.9\%$ R@0.5/0.9) and 32B ($90.6\%/64.4\%$) reach a union upper bound of $94.9\%$ ($+4.3$). \cref{tab:refcocog_prereg} summarizes all eight predictions: seven pass and one fails (A6, because the specialist is stronger on COCO scenes, shifting the empirical crossover earlier from 25\% to 15\%). Because RefCOCOg derives from COCO, public VLMs may have seen its images during pretraining; we treat it strictly as a frozen-threshold transfer check rather than an unseen-domain claim.

\begin{table}[!tb]
\centering
\caption{\textbf{Preregistered RefCOCOg frozen-threshold transfer predictions} ($n=4{,}896$ expressions, $1{,}300$ images; thresholds frozen from O365 val; image-clustered CIs use 4,000 resamples). Core predictions (P1--P5) were locked pre-inference (P1 is an implementation consistency check); addenda (A6--A8) were locked after 4B specialist boxes but before verifier, 32B, or judge runs.}
\label{tab:refcocog_prereg}
\footnotesize
\setlength{\tabcolsep}{4pt}
\begin{tabular*}{\linewidth}{@{}llp{0.27\linewidth}p{0.44\linewidth}c@{}}
\toprule
\textbf{ID} & \textbf{Locked} & \textbf{Preregistered criterion} & \textbf{Observed evidence (RefCOCOg val)} & \textbf{Outcome} \\
\midrule
P1 & Pre-inf. & Prereg.\ check: $\operatorname{sign}(\text{Arb.}-\text{blind}) = \operatorname{sign}(p_J-q_s)$ & Empirical match across all 7 budgets (exact identity is $\text{Arb.}-\text{agree}$ per \cref{prop:dominance}) & Pass \\
P2 & Pre-inf. & $q_{\text{strong}}$ at 100\% is lower than at 20\% & $66.7\%$ (20\%) $\to 54.7\%$ (100\%) on $\mathcal{D}_{\oplus}\!\cap\!\mathcal{A}^c$ ($66.7\%\to 54.4\%$ on $\mathcal{D}_{\oplus}$; $76.9\%$ at 10\%) & Pass \\
P3 & Pre-inf. & At 20\% O365 budget, $|\text{Arb.}-\text{blind}|\le 0.5$ R@0.5 & $91.5\%$ vs.\ $91.4\%$ ($\Delta=+0.08$, $p=0.68$); $+1.65$ vs.\ 4B, $+0.84$ vs.\ 32B & Pass \\
P4 & Pre-inf. & At 100\%, beats blind (R@0.5 $p<0.05$) \& agree (R@0.9) & $91.6\%/71.2\%$ vs.\ $90.6\%/64.4\%$ ($+0.94$ R@0.5, clustered CI $0.37$ to $1.56$, $p=3.1{\times}10^{-4}$; $+1.35$ R@0.9 vs.\ agree) & Pass \\
P5 & Pre-inf. & $\min_b \text{Arb.\ R@0.5} \ge \max(\text{fast},\text{strong}) - 0.3$ & Min across all 7 budgets is $91.46\%$ (best single: $90.62\%$, margin $+0.84$) & Pass \\
\midrule
A6 & Post-4B & 32B crossover $b^* \in \{20, 25, 30\}\%$ & Crosses earlier at 15\% ($72.4\%$ vs.\ $70.3\%$ on $\mathcal{D}_{\oplus}\!\cap\!\mathcal{A}^c$) & \textbf{Fail} \\
A7 & Post-4B & Judge vs.\ agree R@0.5 CI spans 0 ($\le 20\%$), $>0$ (100\%) & 10/15/20\% CIs span 0 ($-0.34$ to $0.14$, $-0.20$ to $0.37$, $-0.20$ to $0.41$); 100\% $+0.90$ (CI $0.33$ to $1.49$) & Pass \\
A8 & Post-4B & 4B judge crosses later than 32B judge & 4B judge crosses at 20\% vs.\ 15\% for 32B judge & Pass \\
\bottomrule
\end{tabular*}
\end{table}

\subsection{Complete operating-budget and agreement controls}
\label{app:configuration_results}
For O365, the native-box ledger records seven validation-frozen operating budgets and the realized recovery/judge call rates; the progressive system separately records 9B/32B calls. For ReasonSeg, the first-text mask ledger records five fixed-threshold budgets and matching offline top-$k$ controls. The separate Stage-2 control ledger retains agreement-only thresholds and alternative judge thresholds. We preserve each ledger's reported rates, including the all-query versus first-text distinction on ReasonSeg; the scores are not pooled across them.

\paragraph{O365: when do agreement and judgment matter?}
The reference curves in \cref{fig:crossover} show the low-budget and high-budget regimes. The exact tables below preserve validation/test separation, loose/strict recall and the full threshold controls. At the 20\% test point, agreement alone explains much of the strict-localization gain; at larger budgets, judgment protects against blindly replacing correct specialist outputs.

\begin{table}[!tb]
\centering\small
\caption{\textbf{O365 operating budgets: canonical native-box protocol.} L1, separate validation and held-out test panels. Scores are R@0.5/R@0.9 (\%). Esc. is the recovery-call rate for two-tier Arbiter; Judge is its pairwise-judge rate. The two rightmost columns are three-tier call rates. Bold identifies the reference two-tier system, not per-row maxima.}
\label{tab:l1_full_val_nativefast}\label{tab:l1_full_test_nativefast}
\setlength{\tabcolsep}{3pt}
\begin{tabular*}{\textwidth}{@{\extracolsep{\fill}}rrrrrrrrr@{}}
\toprule
Budget & Esc. & Judge & Blind & 32B judge & 4B judge & 3-tier & 9B calls & 32B calls\\
\midrule
\rowcolor{oursbg!40}\multicolumn{9}{l}{\textbf{Validation (1500 queries)}}\\
10 & 10.00 & 4.80 & 86.53/56.40 & \textbf{86.47/57.27} & 86.40/57.33 & 86.73/57.73 & 10.00 & 5.27\\
15 & 15.07 & 6.20 & 86.67/56.07 & \textbf{86.73/57.53} & 86.53/57.53 & 87.13/57.93 & 15.07 & 6.67\\
20 & 20.33 & 7.73 & 87.00/56.00 & \textbf{87.00/57.47} & 86.73/57.47 & 87.53/57.87 & 20.33 & 8.13\\
25 & 25.40 & 9.27 & 87.07/55.53 & \textbf{87.27/57.67} & 87.00/57.67 & 87.67/57.87 & 25.40 & 9.53\\
30 & 30.53 & 10.80 & 86.87/55.60 & \textbf{87.33/57.60} & 87.00/57.67 & 87.60/57.80 & 30.53 & 10.87\\
50 & 50.20 & 14.87 & 86.53/54.27 & \textbf{87.53/57.60} & 87.00/57.47 & 87.47/57.53 & 50.20 & 15.47\\
100 & 100.00 & 21.60 & 85.93/51.53 & \textbf{87.53/56.93} & 86.93/57.13 & 87.20/57.33 & 100.00 & 22.60\\
\midrule
\rowcolor{oursbg!40}\multicolumn{9}{l}{\textbf{Held-out test (1500 queries)}}\\
10 & 11.13 & 4.93 & 87.00/56.07 & \textbf{87.00/56.87} & 86.60/56.53 & 87.00/56.73 & 11.13 & 5.13\\
15 & 15.87 & 6.40 & 86.80/56.07 & \textbf{86.87/56.87} & 86.47/56.47 & 86.93/56.73 & 15.87 & 6.40\\
20 & 22.40 & 8.67 & 87.33/55.93 & \textbf{87.40/57.07} & 87.13/56.67 & 87.53/56.93 & 22.40 & 8.27\\
25 & 26.87 & 10.07 & 87.07/55.60 & \textbf{87.13/56.93} & 86.87/56.60 & 87.47/56.80 & 26.87 & 9.47\\
30 & 32.73 & 11.80 & 86.60/55.07 & \textbf{86.93/56.53} & 86.73/56.40 & 87.33/56.40 & 32.73 & 11.40\\
50 & 53.93 & 15.93 & 86.53/54.07 & \textbf{87.53/56.60} & 87.00/56.40 & 87.67/56.53 & 53.93 & 16.20\\
100 & 100.00 & 22.47 & 84.73/51.60 & \textbf{87.13/56.07} & 86.47/55.87 & 86.60/55.73 & 100.00 & 23.47\\
\bottomrule
\end{tabular*}
\end{table}

\paragraph{Sensitivity to the agreement threshold.}
The threshold controls isolate the selection rule under the same recovery budgets. At full recovery on held-out O365, lowering the agreement threshold from 0.7 to 0.5 preserves more strict localization even without a judge (55.40 versus 53.87 R@0.9); J@0.5 reaches 56.73. This is a descriptive comparison, not a new tuned operating point.

\begin{table}[!tb]
\centering\small
\caption{\textbf{O365 agreement-threshold sensitivity.} L3, same native-box protocol and budgets as \cref{tab:l1_full_test_nativefast}. A is agreement-only; J includes pairwise judgment. Each cell is R@0.5/R@0.9 (\%). Blind, J@0.7 and realized recovery calls are identical to the corresponding L1 rows and are reported there once.}
\label{tab:l3_full_o365_val}\label{tab:l3_full_o365_test}
\setlength{\tabcolsep}{3pt}
\begin{tabular*}{\textwidth}{@{\extracolsep{\fill}}rrrrr@{}}
\toprule
Budget & A@0.5 & A@0.7 & A@0.9 & J@0.5\\
\midrule
\rowcolor{oursbg!40}\multicolumn{5}{l}{\textbf{Validation}}\\
10 & 86.40/57.20 & 86.53/57.07 & 86.53/56.80 & 86.40/57.33\\
15 & 86.67/57.33 & 86.73/57.27 & 86.67/56.67 & 86.67/57.53\\
20 & 87.07/57.40 & 87.07/57.13 & 87.00/56.73 & 87.00/57.60\\
25 & 87.13/57.53 & 87.13/57.13 & 87.07/56.33 & 87.27/57.87\\
30 & 86.93/57.40 & 87.00/57.00 & 86.87/56.40 & 87.27/57.80\\
50 & 86.67/57.33 & 86.67/56.20 & 86.53/55.40 & 87.40/58.07\\
100 & 85.87/57.00 & 86.07/55.00 & 85.87/54.00 & 87.20/57.93\\
\midrule
\rowcolor{oursbg!40}\multicolumn{5}{l}{\textbf{Held-out test}}\\
10 & 86.93/56.73 & 87.07/56.67 & 87.00/56.27 & 86.93/56.80\\
15 & 86.80/56.73 & 86.87/56.67 & 86.80/56.07 & 86.87/56.80\\
20 & 87.33/56.87 & 87.40/56.73 & 87.33/55.87 & 87.47/57.00\\
25 & 87.07/56.67 & 87.13/56.47 & 87.07/55.53 & 87.20/56.93\\
30 & 86.67/56.40 & 86.73/55.93 & 86.67/55.07 & 87.00/56.73\\
50 & 86.80/56.33 & 86.80/55.53 & 86.53/54.13 & 87.60/56.93\\
100 & 85.47/55.40 & 85.13/53.87 & 84.73/52.07 & 87.33/56.73\\
\bottomrule
\end{tabular*}
\end{table}

\paragraph{ReasonSeg: how sensitive are masks to budget and selection policy?}
The fixed-threshold and offline top-$k$ comparisons distinguish mask quality from box recall and preserve the different recorded call-rate denominators. At full recovery on held-out ReasonSeg, blind replacement gives 65.97/55.45 gIoU/cIoU while Arbiter gives 70.48/64.46. The full-recovery setting is a stress test rather than the recommended operating point.

\begin{table}[!tb]
\centering\small
\caption{\textbf{ReasonSeg operating budgets and selection controls.} Validation ($n=196$ first texts). All scores are gIoU/cIoU (\%). L1 reports the all-query escalation rate (Esc., $n=340$); L3 records the first-text control rate (Calls, $n=196$). Both are retained, while identical blind and Arbiter scores are printed once. A@0.7 is agreement-only; Arbiter is J@0.7. Top-$k$ is an offline control; missing entries are not inferred.}
\label{tab:l1_full_reasonseg_val}\label{tab:l3_full_rs_val}
\setlength{\tabcolsep}{3pt}
\begin{tabular*}{\textwidth}{@{\extracolsep{\fill}}rrrrrr@{}}
\toprule
Budget & Esc. (L1) & Calls (L3) & Blind & A@0.7 & Arbiter\\
\midrule
\rowcolor{oursbg!40}\multicolumn{6}{l}{\textbf{Validation-frozen thresholds}}\\
10 & 10.30 & 10.20 & 75.69/70.27 & 76.20/71.99 & \textbf{76.97/72.29}\\
20 & 20.30 & 19.90 & 75.87/70.75 & 76.11/71.86 & \textbf{77.13/72.52}\\
30 & 30.30 & 30.61 & 75.72/73.96 & 75.94/75.16 & \textbf{76.73/72.47}\\
50 & 50.00 & 53.06 & 73.79/66.36 & 73.78/67.69 & \textbf{76.47/72.45}\\
100 & 100.00 & 100.00 & 72.82/65.53 & 73.85/68.35 & \textbf{76.92/73.46}\\
\midrule
\rowcolor{oursbg!40}\multicolumn{6}{l}{\textbf{Offline top-$k$ controls (first-text)}}\\
10 & 10.00 & -- & 75.69/70.27 & -- & \textbf{76.97/72.29}\\
20 & 20.00 & -- & 75.87/70.75 & -- & \textbf{77.13/72.52}\\
30 & 30.00 & -- & 75.72/73.96 & -- & \textbf{76.73/72.47}\\
50 & 50.00 & -- & 73.79/66.36 & -- & \textbf{76.47/72.45}\\
100 & 100.00 & -- & 72.82/65.53 & -- & \textbf{76.92/73.46}\\
\bottomrule
\end{tabular*}
\end{table}

Validation first-text and all-query control rates differ slightly even when their reported mask scores coincide. All ReasonSeg mask gIoU and cIoU scores in \cref{tab:main,tab:ablation} are evaluated strictly on the first-text image sets ($n=196$ val / $n=777$ test), whereas $n=340 / 3397$ denote the full-expression gating denominators; we keep both rates rather than treating them as interchangeable.

\begin{table}[!tb]
\centering\small
\caption{\textbf{ReasonSeg operating budgets and selection controls.} Held-out test ($n=777$ first texts). All scores are gIoU/cIoU (\%). L1 reports the all-query escalation rate (Esc., $n=3397$); L3 records the first-text control rate (Calls, $n=777$). Both are retained, while identical blind and Arbiter scores are printed once. A@0.7 is agreement-only; Arbiter is J@0.7. Top-$k$ is an offline control; missing entries are not inferred.}
\label{tab:l1_full_reasonseg_test}\label{tab:l3_full_rs_test}
\setlength{\tabcolsep}{3pt}
\begin{tabular*}{\textwidth}{@{\extracolsep{\fill}}rrrrrr@{}}
\toprule
Budget & Esc. (L1) & Calls (L3) & Blind & A@0.7 & Arbiter\\
\midrule
\rowcolor{oursbg!40}\multicolumn{6}{l}{\textbf{Validation-frozen thresholds}}\\
10 & 8.70 & 8.49 & 70.16/61.48 & 70.26/60.81 & \textbf{71.03/62.46}\\
20 & 21.50 & 21.24 & 70.95/61.91 & 70.82/60.81 & \textbf{71.32/62.72}\\
30 & 32.00 & 30.37 & 71.00/62.17 & 70.77/60.63 & \textbf{71.29/62.50}\\
50 & 48.50 & 48.39 & 70.13/62.33 & 70.09/61.18 & \textbf{71.49/63.73}\\
100 & 100.00 & 100.00 & 65.97/55.45 & 66.86/57.91 & \textbf{70.48/64.46}\\
\midrule
\rowcolor{oursbg!40}\multicolumn{6}{l}{\textbf{Offline top-$k$ controls (first-text)}}\\
10 & 10.00 & -- & 70.15/61.40 & -- & \textbf{71.01/62.38}\\
20 & 20.00 & -- & 70.98/61.88 & -- & \textbf{71.40/62.70}\\
30 & 30.00 & -- & 71.22/62.28 & -- & \textbf{71.44/62.50}\\
50 & 50.00 & -- & 69.80/62.08 & -- & \textbf{71.35/63.61}\\
100 & 100.00 & -- & 65.97/55.45 & -- & \textbf{70.48/64.46}\\
\bottomrule
\end{tabular*}
\end{table}

\begin{table}[!tb]
\centering
\caption{\textbf{Recoverability-aware net-gain routers, hindsight gate bounds, external paired tests, and RoboRefIt decomposition.}
Top: on Ref-L4 O365 ($1500$ val $\to$ $1500$ test, $1{,}168$ unique images), we fit L2-regularized routers (5-fold val CV) on the 5-feature verifier+token+SigLIP+area set (\texttt{5-feat-alt}) and all 16 pre-escalation features (dual-view scores, token log-probs/entropy, CLIP/SigLIP, box geometry, text length) targeting specialist error ($1-Y_{\text{fast}}$) or expected net gain $\Delta u = u(y_\phi)-u(y_{\text{fast}})$, alongside the Table~\ref{tab:main} Frugal-style 5-feature geometric+verifier router (\texttt{Tab.\,1 Frugal}: $[v_{\text{full}}, v_{\text{crop}}, \text{area}, \text{aspect}, |v_{\text{full}}-v_{\text{crop}}|]$).
No learned router significantly outperforms the zero-training dual-view verifier at 20\% or 50\% (all $p\ge 0.11$, 1,168-image clustered CIs span $0$); a 16-feature net-gain router trained for blind overwriting collapses to $85.80\%$ under auto-stopping ($\hat{\Delta u}>0$, 62.6\% calls, $-1.60$ vs.\ Arbiter @20\%, $p=0.026$).
Bottom: exact paired tests with 1,168-image clustered 95\% CIs for Table~\ref{tab:main} external baselines and primary O365 contrasts, swap flip rates on full-recovery two-box disagreements ($33.54\%$ of $n=322$ two-box disagreements out of 337 geometric disagreements in Table~\ref{tab:l3_full_o365_test}; $20.78\%$ of $n=308$ on ReasonSeg test), and RoboRefIt TestB ($n=1600$, identical protocol to Table~\ref{tab:cross_domain}) showing 100\% of test gains over blind arise from conflict judging ($\text{agree}-\text{blind}=0:0$).}
\label{tab:r8_netgain}
\scriptsize
\setlength{\tabcolsep}{1.5pt}
\begin{tabular*}{\linewidth}{@{\extracolsep{\fill}}l r r r r r l@{}}
\toprule
\textbf{Router / Control (Val-Frozen on O365)} & \textbf{Esc.@20} & \textbf{Blind@20} & \textbf{Arb.@20} & \textbf{Blind@50} & \textbf{Arb.@50} & \textbf{$\Delta$ vs.\ Ref.\ Arb. (1,168-Img CI)} \\
\midrule
Dual-view verifier (ref., 0 learned params) & 22.4\% & 87.33 & \textbf{87.40} & 86.53 & \textbf{87.53} & Reference (Hindsight Arb.\ 90.00 / Union 91.67) \\
Tab.\,1 Frugal-style LogReg (5-feat geom.) & 20.7\% & 87.20 & 87.20 & 86.07 & 87.33 & @50 blind: $-1.47$ (16:38, $p=0.0038$, CI $[-2.47,-0.46]$) \\
Error-prob LogReg (5-feat-alt, val CV) & 22.3\% & 86.73 & 87.40 & 85.93 & 87.13 & @20: $+0.00$ ($p=1.0$); @50 blind: $-1.60$ ($p=0.0056$) \\
Error-prob LogReg (16-feat, all signals) & 20.7\% & 86.73 & 87.47 & 86.13 & 87.47 & @20: $+0.07$ ($p=1.0$, CI $[-0.53,+0.67]$) \\
Net-gain Ridge (5-feat-alt, target $\Delta u_{\text{Arb}}$) & 22.1\% & 86.73 & 87.00 & 86.27 & 87.33 & @20: $-0.40$ ($p=0.11$, CI $[-0.81,0.00]$) \\
Net-gain Ridge (16-feat, target $\Delta u_{\text{Arb}}$) & 21.1\% & 86.80 & 87.20 & 86.33 & 87.27 & @20: $-0.20$ ($p=0.65$, auto-stop 73.1\%: 87.27) \\
Net-gain Poly-2 (5-feat-alt, target $\Delta u_{\text{Arb}}$) & 22.5\% & 87.07 & 87.40 & 85.80 & 87.20 & @20: $+0.00$ ($p=1.0$, auto-stop 64.6\%: 87.07) \\
Net-gain Ridge (16-feat, target $\Delta u_{\text{blind}}$) & 22.5\% & 87.07 & 87.20 & 86.73 & 87.47 & Auto-stop blind (62.6\%): \textbf{85.80} ($-1.60$, $p=0.026$) \\
Recoverable-gain LogReg (16-feat, $\Delta u>0$) & 21.5\% & 86.93 & 87.27 & 86.27 & 87.40 & @20: $-0.13$ ($p=0.83$, CI $[-0.74,+0.47]$) \\
\midrule
\multicolumn{7}{@{}l}{\emph{O365 test paired tests (1,168 image clusters) and RoboRefIt TestB ($n=1600$, Table~\ref{tab:cross_domain} protocol) decomposition}} \\
Arb.\ vs.\ AutoFocus-style @20\% (O365) & 22.4\% & 85.73 & \textbf{87.40} & -- & -- & $+1.67$ R@0.5 ($p=0.0013$, CI $[+0.66,+2.67]$) \\
Arb.\ vs.\ GroundCascade-style (O365) & 22.4\% & 87.20 & \textbf{87.40} & 87.27 & \textbf{87.53} & @20/50: $+0.20/+0.27$ ($p=0.72/0.69$, 1 fewer 32B decode) \\
Arb.@20 vs.\ Fast / vs.\ 32B (O365) & 22.4\% & 84.87 & \textbf{87.40} & 84.73 & -- & $+2.53$ $[+1.46,+3.64]$ / $+2.67$ $[+0.97,+4.41]$ \\
Arb.@100 vs.\ Blind (O365) & 100\% & 84.73 & \textbf{87.13} & -- & -- & 61:25, $+2.40$ ($p=1.3{\times}10^{-4}$, CI $[+1.10,+3.72]$) \\
RoboRefIt 4B$\to$32B @100\% ($n=1600$) & 100\% & 87.75 & \textbf{89.31} & agree & 87.75 & Agree$-$blind $0:0$; Arb$-$agree 42:17, $+1.56$ ($p=0.00155$) \\
RoboRefIt 4B$\to$Qwen4 @100\% ($n=1600$) & 100\% & 85.69 & \textbf{88.56} & agree & 85.69 & Agree$-$blind $0:0$; Arb$-$agree 71:25, $+2.88$ ($p=2.9{\times}10^{-6}$) \\
\bottomrule
\end{tabular*}
\end{table}

\begin{table}[!htbp]
\centering
\caption{\textbf{Gating scores on held-out O365 test} ($n{=}1500$, same Stage-2 pipeline, val-frozen thresholds). AUROC scores specialist IoU$\ge 0.5$; $\Delta$ is R@0.5 minus ours at 20\% (exact McNemar $p$); logistic fits 5 val features; random averages 100 seeds. Best \textbf{bold}, second \second{underlined}.}
\label{tab:routing_baselines}
\footnotesize
\renewcommand{\arraystretch}{0.95}
\setlength{\tabcolsep}{3.5pt}
\begin{tabular*}{\textwidth}{@{\extracolsep{\fill}}lcccccccc@{}}
\toprule
& & \multicolumn{2}{c}{\textbf{AUROC}\,\up} & \multicolumn{4}{c}{\textbf{Test, 20\% budget}} & \textbf{Test, 50\%} \\
\cmidrule(lr){3-4} \cmidrule(lr){5-8} \cmidrule(l){9-9}
\textbf{Gating score} & +GB & val & test & R@0.5\,\up & R@0.9\,\up & $\Delta$ R@0.5 & $p$ & R@0.5\,\up \\
\midrule
Random (100 seeds) & 0 & 0.500 & 0.500 & 85.40 & 55.80 & $-2.00$ & n/a & 86.17 \\
Box area & 0 & 0.568 & 0.531 & 85.13 & 55.60 & $-2.27$ & $1.2{\times}10^{-5}$ & 85.60 \\
Token mean log-prob & 0 & 0.580 & 0.525 & 85.67 & 56.00 & $-1.73$ & $8.6{\times}10^{-4}$ & 86.33 \\
Token min log-prob & 0 & 0.591 & 0.574 & 85.93 & 56.07 & $-1.47$ & 0.007 & 86.33 \\
Token neg.\ entropy & 0 & 0.610 & 0.548 & 85.60 & 56.00 & $-1.80$ & $3.6{\times}10^{-4}$ & 86.47 \\
CLIP-L/14 (context) & 0.9 & 0.574 & 0.568 & 86.13 & 56.40 & $-1.27$ & 0.011 & 86.93 \\
CLIP-L/14 (tight) & 0.9 & 0.596 & 0.600 & 86.27 & 56.40 & $-1.13$ & 0.016 & 87.13 \\
SigLIP2 (context) & 0.4 & 0.559 & 0.559 & 85.67 & 55.87 & $-1.73$ & $4.1{\times}10^{-4}$ & 86.20 \\
SigLIP2 (tight) & 0.4 & 0.558 & 0.548 & 85.20 & 55.60 & $-2.20$ & $2.7{\times}10^{-5}$ & 85.93 \\
\midrule
Logistic gate (5 feat., val-fit) & 9.9 & \best{0.777} & \best{0.751} & \second{87.00} & \best{57.07} & $-0.40$ & 0.24 & \second{87.27} \\
\oursrow \textbf{Dual-view verifier (ours)} & 9.0 & \second{0.740} & \second{0.734} & \best{87.40} & \best{57.07} & ref. & ref. & \best{87.53} \\
\bottomrule
\end{tabular*}
\end{table}

\section{Empirical Questions: Extended Design Studies}
\label{app:exploration}
This section documents the development studies behind \cref{sec:diagnosis} (\cref{fig:empirical_principles}), including negative results and unsuccessful alternatives. Unless noted, scores are percentage points on development splits under their documented protocols, kept separate from \cref{tab:main}.

\subsection{What spatial representation should systems exchange?}
\label{app:spatial_studies}

\noindent\textbf{Candidate recall versus semantic selection.}
On Ref-L4 val ($n=1500$ COCO-source and $n=1500$ O365-source expressions), Grounding DINO-B yields O365 upper-bound Recall@0.5 of 73.3 with COCO category prompts, 99.4 with the expression, and 99.7 with their union, yet expression top-1 reaches only 64.9 (corresponding COCO numbers: 99.7, 100.0, 100.0, and 69.8). Query-independent SAM2.1-L automatic masks yield upper-bound recall of only 55.4/28.7 at IoU 0.5/0.9 on O365 and 81.5/57.0 on COCO, and snapping the Qwen3-VL-8B box to an automatic mask lowers aggregate Recall@0.9 from 55.8 to 52.1.

\paragraph{Coordinate likelihood versus native generation.}
On RefCOCOg val (4896 expressions), teacher-forced coordinate likelihood over detector candidates is not a reliable object-level score (\cref{tab:proposal_history}). In Qwen3-VL-8B, 521 of 545 proposal-MAP losses relative to snapping have IoU below 0.5 with the greedy box (450 of 472 for Qwen2.5-VL-7B). Confidence margins nevertheless reduce AURC from 0.088 to 0.053 and from 0.081 to 0.039, respectively, motivating native box generation paired with direct semantic verification.

\begin{table}[!tb]
\centering\small
\caption{\textbf{Candidate likelihood is not a substitute for native grounding.} RefCOCOg val ($n=4896$), Recall@0.5/0.9 (\%). Upper bound is unranked.}
\label{tab:proposal_history}
\begin{tabular}{lrr}
\toprule
Method & Qwen2.5-VL-7B & Qwen3-VL-8B\\
\midrule
Greedy & 86.5/55.2 & 88.6/61.1\\
Snap & 86.3/61.4 & 88.6/63.6\\
Proposal MAP & 80.1/59.8 & 79.7/58.3\\
MAP + greedy & 86.0/55.2 & 88.6/61.2\\
Oracle & 99.6/71.6 & 99.5/71.6\\
\bottomrule
\end{tabular}
\end{table}

\begin{figure}[!tb]
\centering
\includegraphics[width=\textwidth]{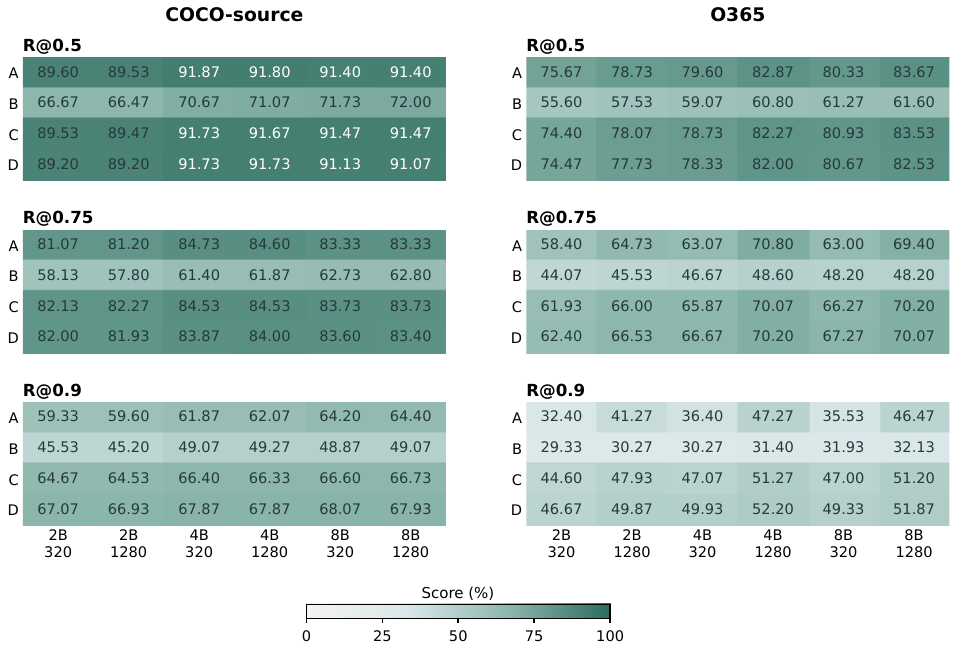}
\caption{\textbf{Spatial interfaces across grounding datasets.} COCO-source and O365 val ($n=1500$ each), all size/token configurations and box metrics. A: native box; B: point+SAM; C: box+SAM; D: detector snap+SAM. Shared absolute scale (\%).}
\label{fig:e1_grounding}
\end{figure}

\begin{figure}[!tb]
\centering
\includegraphics[width=0.92\textwidth]{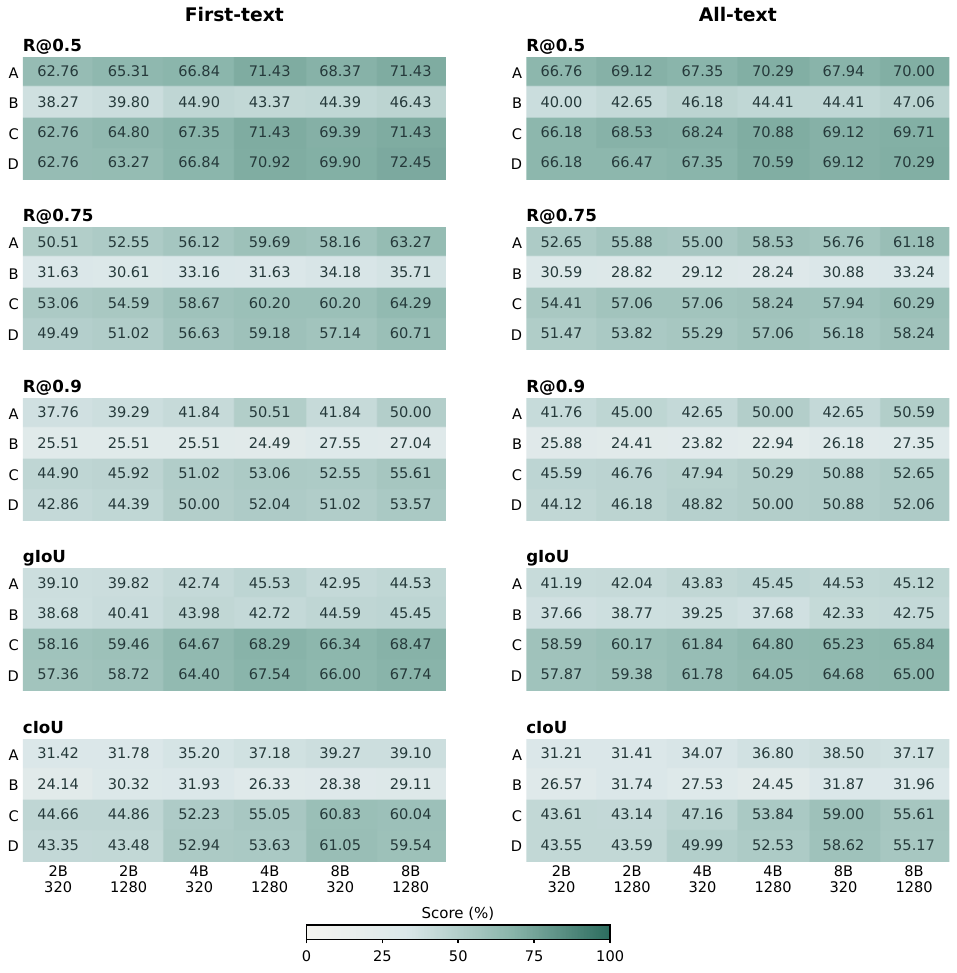}
\caption{\textbf{Spatial interfaces across ReasonSeg validation splits.} First-text ($n=196$) and all-text ($n=340$), all six size/token configurations, four interface arms, and five metrics. Arms and scale match \cref{fig:e1_grounding}.}
\label{fig:e1_reasonseg}
\end{figure}

\paragraph{Spatial interface sensitivity across datasets and token budgets.}
We compare native boxes (A), points followed by SAM2.1-L (B), boxes followed by SAM2.1-L (C), and detector snapping followed by SAM2.1-L (D) across model sizes and visual-token budgets (\cref{fig:e1_grounding,fig:e1_reasonseg}). On COCO-source val, 4B R@0.5/0.9 across A/B/C/D are 91.8/62.1, 71.1/49.3, 91.7/66.3, and 91.7/67.9. On O365, higher visual-token budgets improve strict recall across sizes and box-prompted SAM2.1-L consistently lifts strict localization over native boxes; on ReasonSeg, box-prompted SAM2.1-L improves gIoU across all six settings while detector snapping slightly degrades gIoU.

\paragraph{Text-prompted versus box-conditioned segmenters.}
\Cref{tab:e3_full} compares SAM3 (0.84B, $\sim 129$\,ms) against box-prompted SAM2.1-L (0.217B, 40.6\,ms). SAM3's text encoder truncates 178 of 1500 O365 queries and 103 of 340 ReasonSeg queries at its 32-token cap, yielding 22.4 gIoU on ReasonSeg first-text and 50.8\% R@0.5 on O365 (1471 completed queries; 29 timeouts). Even when box-prompted after Qwen3-VL-4B, SAM3 trails SAM2.1-L on ReasonSeg (65.3 vs.\ 68.3 gIoU) and on the 1471 jointly completed O365 queries (82.1/50.92 vs.\ 82.3/51.05). On all 1500 O365 queries, SAM2.1-L reaches 51.27\% strict recall, while counting SAM3's 29 timeouts as failures yields 80.5/49.9, motivating box-conditioned SAM2.1-L as our reference mask head.

\begin{table}[!tb]
\centering\small
\caption{\textbf{Text- and box-conditioned segmenter comparison} on validation splits. O365 SAM3 and matched SAM2.1-L rows use the 1471 completed common queries; ReasonSeg first/all use 196/340.}
\label{tab:e3_full}
\setlength{\tabcolsep}{3pt}
\begin{tabular*}{\textwidth}{@{\extracolsep{\fill}}llrrrrr@{}}
\toprule
Split & Method & R@.5 & R@.75 & R@.9 & gIoU & cIoU\\
\midrule
RS all & SAM3 text top1 & 22.06 & 16.47 & 12.94 & 20.53 & 17.44\\
RS all & SAM3 text union & 23.53 & 15.88 & 12.06 & 21.41 & 17.58\\
RS all & 4B+SAM3 (box) & 70.29 & 59.12 & 50.29 & 61.85 & 48.44\\
RS all & 4B+SAM2.1-L (box) & 70.88 & 58.24 & 50.29 & 64.80 & 53.84\\
RS all & SAM3 text oracle & 38.24 & -- & 23.82 & -- & --\\
RS first & SAM3 text top1 & 22.45 & 18.37 & 15.82 & 22.40 & 17.23\\
RS first & SAM3 text union & 23.98 & 17.35 & 13.78 & 23.96 & 18.02\\
RS first & 4B+SAM3 (box) & 70.41 & 59.18 & 51.02 & 65.31 & 51.54\\
RS first & 4B+SAM2.1-L (box) & 71.43 & 60.20 & \textbf{53.06} & \textbf{68.29} & \textbf{55.05}\\
RS first & SAM3 text oracle & 39.80 & -- & 27.04 & -- & --\\
O365 & SAM3 text top1 & 50.78 & 44.12 & 31.20 & -- & --\\
O365 & SAM3 text union & 40.52 & 33.92 & 26.38 & -- & --\\
O365 & 4B+SAM3 (box) & 82.05 & \textbf{69.95} & 50.92 & -- & --\\
O365 & 4B+SAM2.1-L (box) & \textbf{82.32} & 69.88 & 51.05 & -- & --\\
O365 & SAM3 text oracle & 70.02 & -- & 42.28 & -- & --\\
\bottomrule
\end{tabular*}
\end{table}

\paragraph{Cross-family error complementarity.}
\Cref{tab:family_union_history} reports all six 2B--4B specialist configurations paired with Qwen3-VL-32B+SAM2.1-L on O365 and ReasonSeg validation. Every pair exhibits a 3.6--6.1-point O365 union upper-bound gap over both standalone models (and 4.7--12.6 points on ReasonSeg), confirming that non-nested complementarity is a structural property across families rather than an artifact of a single backbone.

\begin{table}[!tb]
\centering\small
\caption{\textbf{Complementary errors across six 2B--4B specialist configurations} on O365 val ($n=1500$) and ReasonSeg val (all 340 expressions), box R@0.5 (\%). Each cell reports initial/recovery/union upper bound with Qwen3-VL-32B+SAM2.1-L.}
\label{tab:family_union_history}
\begin{tabular}{lrr}
\toprule
Initial predictor & O365 & ReasonSeg\\
\midrule
WeVisOne-4B & 84.0/85.9/91.4 & 79.4/75.9/90.3\\
WeVisOne-2B & 82.1/85.9/92.0 & 73.5/75.9/88.5\\
Xiaomi-Lens-0 & 82.9/85.9/90.6 & 75.9/75.9/83.5\\
LocateAnything-3B & 77.7/85.9/91.7 & 51.8/75.9/81.8\\
Sa2VA-4B & 69.1/85.9/89.5 & 65.0/75.9/84.1\\
Qwen3-VL-4B & 82.9/85.9/90.3 & 70.3/75.9/80.6\\
\bottomrule
\end{tabular}
\end{table}

\subsection{How should systems verify, recover, and preserve predictions?}
\label{app:verification_studies}

\begin{figure}[!tb]
\centering
\includegraphics[width=\textwidth,keepaspectratio]{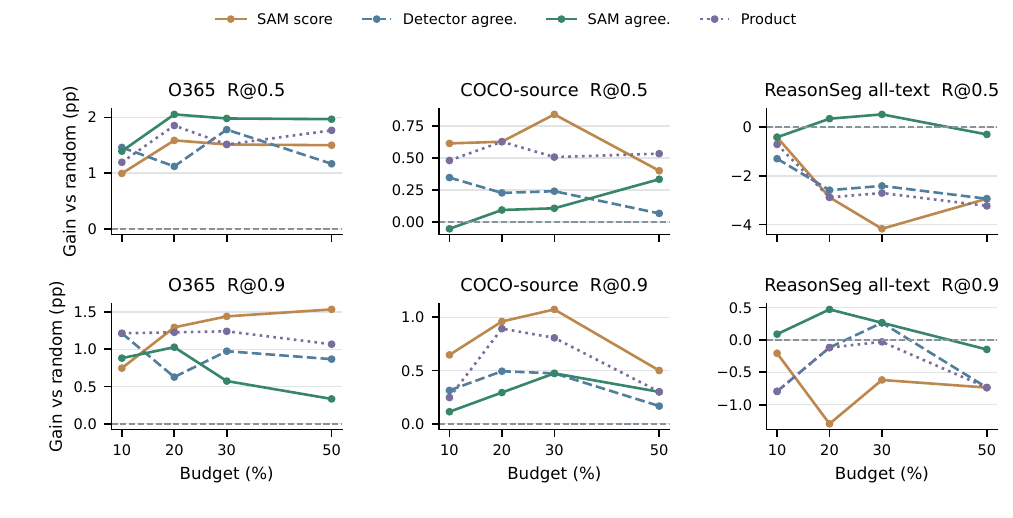}
\caption{\textbf{Geometry is a limited proxy for recovery value.} Gain in R@0.5 (percentage points) over random routing for 2B/320 $\to$ 8B/1280 across three validation splits at matched recovery budgets.}
\label{fig:e1b_curves}
\end{figure}

\paragraph{Geometry-only routing and error taxonomy.}
On O365 val (2B/320 $\to$ 8B/1280), escalating 30\% of queries via the strongest geometric cue (box--mask agreement) reaches only 78.9 R@0.5 versus 76.9 random (initial 74.5, recovery 82.5, union upper bound 87.0; \cref{fig:e1b_curves}), and 67.9 versus 67.4 on ReasonSeg. Error analysis reveals a strong small-object regime: for predicted box areas below 0.5\% of the image, 8B/1280 lifts accuracy from 43.7 to 74.8, and partial-localization errors account for 45--63\% of recoverable O365 failures whereas wrong-object errors account for 55--64\% on ReasonSeg. These two error modes directly motivate dual-view semantic verification seeing both full-image context and a local crop.

\begin{figure}[!tb]
\centering
\includegraphics[width=\textwidth,keepaspectratio]{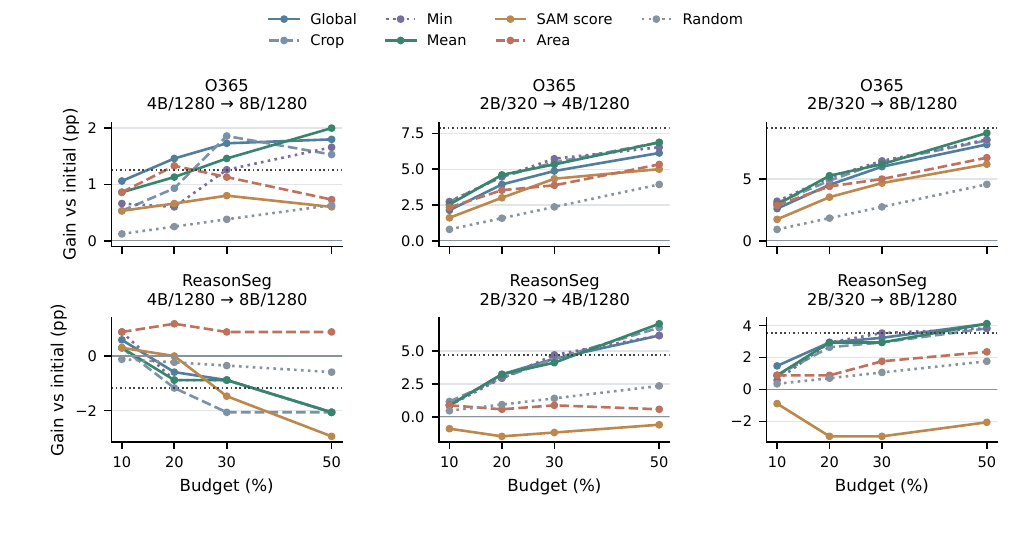}
\caption{\textbf{Verification and recovery must be evaluated jointly.} R@0.5 change over the initial predictor across seven routing signals on O365 and ReasonSeg validation; dotted lines mark standalone recovery minus initial.}
\label{fig:e2_routes}
\end{figure}

\begin{figure}[!tb]
\centering
\includegraphics[width=\textwidth,keepaspectratio]{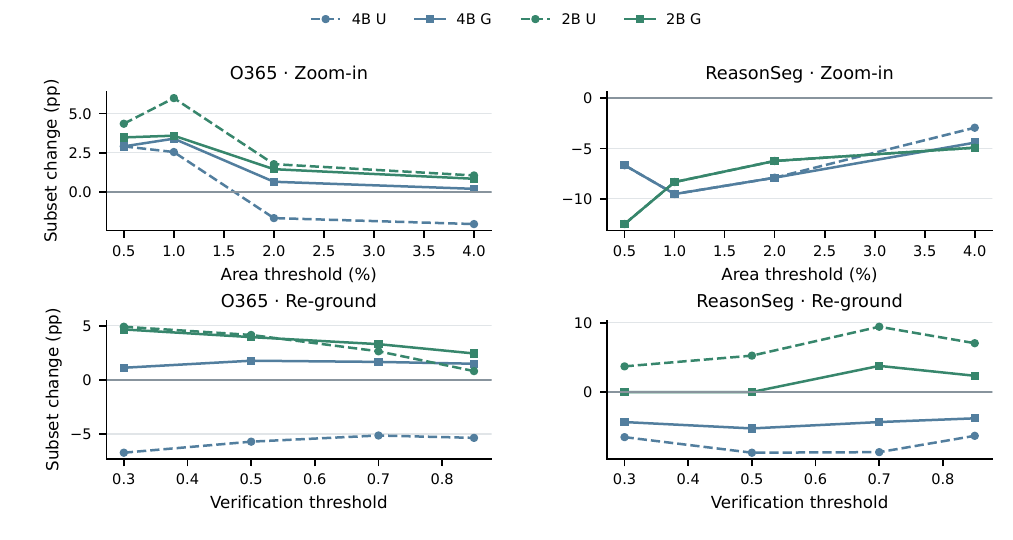}
\caption{\textbf{Same-model refinement has task-dependent failures.} Subset R@0.5 change across trigger thresholds under unconditional (U) versus verifier-gated (G) replacement on O365 and ReasonSeg validation.}
\label{fig:e2_retry}
\end{figure}

\paragraph{Joint evaluation of verification, same-model retry, and role swapping.}
\Cref{fig:e2_routes} compares seven routing signals across initial/recovery pairs on O365 and ReasonSeg validation, showing that dual-view semantic verification consistently outperforms single-view and cheap baselines. \Cref{fig:e2_retry} evaluates same-model crop zoom-in and exclusion re-grounding: unconditional replacement degrades overall recall across thresholds, confirming why regeneration cannot replace candidate preservation. In a stratified counterfactual overlay probe on O365 val (250 initially wrong and 250 initially correct Qwen3-VL-4B boxes re-prompted with visual overlays), regeneration fixes 26.8\% of wrong boxes while corrupting 26.0\% of initially correct ones, and label-free stopping nets only $+1.54$ R@0.5 at $1.46\times$ cost. On O365 val, zero-extra-weight specialist self-verification reaches 0.707 AUROC (vs.\ 0.616 for token negative entropy), and swapping the recovery backbone to Qwen3-VL-8B+SAM2.1-L (standalone 83.53) lifts all four tested specialists at 20\% budget (WeVisOne-4B/2B, LocateAnything-3B, Sa2VA-4B: 85.73/84.47/79.87/74.73 vs.\ initial 83.87/81.73/77.07/69.07), confirming that prediction, verification, and recovery roles can be selected independently.

\subsection{Compute anatomy, decoder prototypes, and protocol hygiene}
\label{app:compute_studies}

\paragraph{Batch-1 latency anatomy and specialist decoder prototypes.}
On a single GPU at batch size 1 (20 O365 images), Qwen3-VL-2B/4B/8B grounding takes 652.0/775.6/827.3\,ms at 320 visual tokens (659.8/785.0/861.4\,ms at 1280 tokens), whereas a single 320-token prefill takes only 141.2/155.4/174.7\,ms and SAM2.1-L takes 40.6\,ms. \Cref{tab:prefix_history} reports our prefix-prefill prototype on WeVisOne-VL: early stopping reduces latency by $1.8$--$2.1\times$ but can truncate secondary boxes on ReasonSeg. Separately, reusing ViT and object-token states on 30 ReasonSeg validation queries saves 332.8\,ms median latency at 98.68\% mean mask IoU relative to official outputs. Because neither prototype is lossless across all tasks, all main tables report unmodified official specialist outputs.

\begin{table}[!tb]
\centering\small
\caption{\textbf{Prefix prefilling reduces specialist latency with task-dependent quality trade-offs} (100 validation queries per dataset; O365 R@0.5, ReasonSeg gIoU).}
\label{tab:prefix_history}
\begin{tabular}{llrrr}
\toprule
Size & Data & Official (ms) & Prefix (ms) & Quality (Off./Pref.)\\
\midrule
4B & O365 & 1564.2 & 733.5 & 79.0 / 79.0\\
4B & RS & \textbf{1623.5} & \textbf{922.3} & 77.8 / 74.8\\
2B & O365 & 1389.7 & 660.9 & 83.0 / 78.0\\
2B & RS & 1446.5 & 804.9 & 69.4 / 65.8\\
\bottomrule
\end{tabular}
\end{table}

\paragraph{Evaluation protocol audit and reliability binning.}
Auditing the ReasonSeg mask rasterizer against LISA on 196 validation images uncovered 9 discrepancies (8 minor boundary differences and 1 target-inside-ignore case removing a 32{,}027-pixel target); we fixed polygon compositing in area order for all canonical runs. Likewise, we preserve native specialist boxes (56.67 R@0.9 on O365 val) rather than mask-derived boxes in all canonical tables. On 10 equal-count O365 validation bins (150 queries/bin), raw verifier correctness rises from 51.3\% in the lowest bin to 96.7\% and 92.0\% in the top two bins, while 77.8\% of raw log-odds remain positive (fitted Platt intercept $b=1.248$), explaining why 2-parameter Platt scaling is necessary for calibrated probability reporting (while preserving the monotone score ranking used by CRC).

\section{Cross-Family Collaboration and Alternative Adjudicators}
\label{app:cross_family}
\begin{figure}[!tb]
\centering
\includegraphics[width=\textwidth,keepaspectratio]{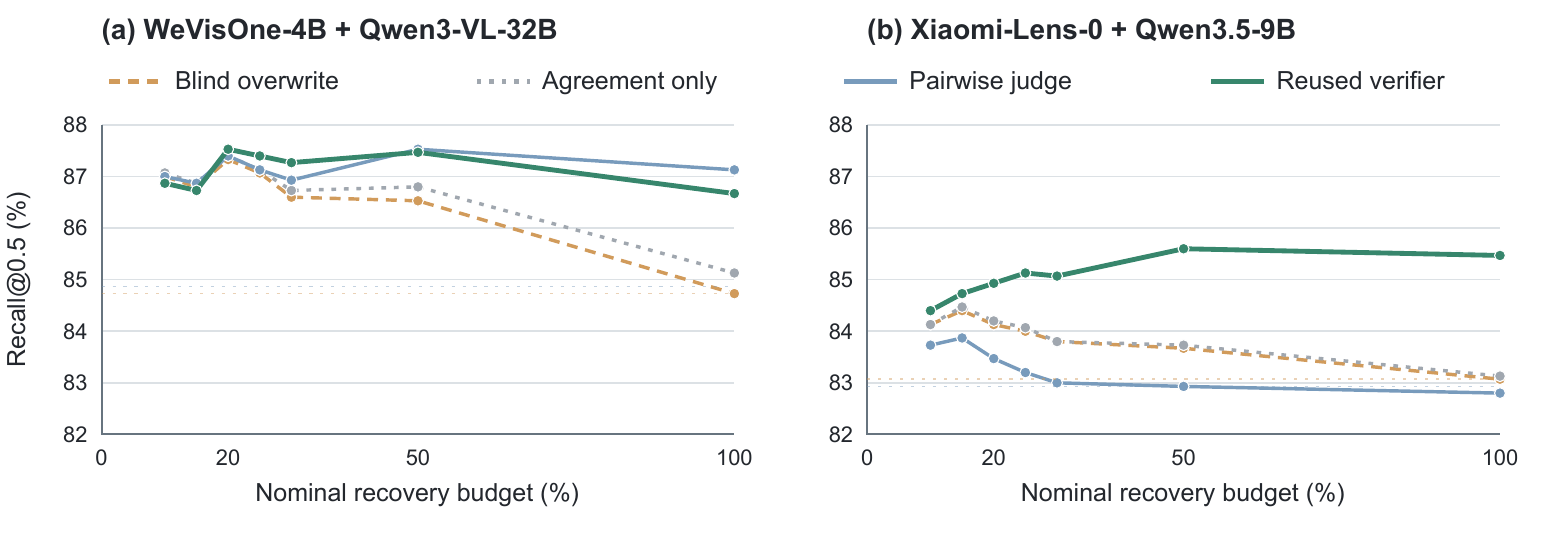}
\caption{\textbf{The best adjudicator depends on the cooperating predictors.} O365 test ($n=1500$ per pair), frozen validation quantiles. Thin dotted horizontal lines are individual predictor scores. The same agreement rule and four selection strategies are evaluated on both pairs; a recovery model's pairwise judge can fail, while the reused verifier is effective at selecting alternatives. Full strict-recall results and conflict statistics are in \cref{tab:l7_val}.}
\label{fig:cross_family}
\end{figure}

The architecture defines roles rather than fixed checkpoints. We test this design with a second complete pairing and an alternative adjudicator, using O365 val/test (1500 queries each), frozen validation quantiles, native specialist boxes, and SAM2.1-L mask-derived recovery boxes. On geometric disagreement (IoU below 0.7), the dual-score selector compares the cached initial score with the recovered candidate's score from the same dual-view verifier. The reference joint judge uses swap-averaged 1-vs-2 logits. Neither choice requires a new learned head.

\begin{table}[!tb]
\centering
\caption{\textbf{Causal intervention on 4K ScreenSpot-Pro (Qwen3-VL-4B $\to$ Qwen3-VL-32B, 0-GB 4B judge, matched $\le 1280$ visual tokens).}
Top: 4-arm controlled ablation on target val ($n=317$, $66$ disagreement XOR, $q_{\text{strong}}=53.03\%$). Deployment selection (\cref{alg:router}) runs over candidate arms A/B/C and selects Arm~C; Arm~D is a post-hoc resolution diagnostic control (excluded from deployment selection). Removing thick-box interior occlusion (A$\to$B) eliminates regression ($+6.06\%$ XOR), while reallocating visual tokens to a 3-panel local-crop collage (B$\to$C/D) flips \cref{prop:dominance} from \emph{Fail} to \emph{Pass} ($66.7\%$--$69.7\%$ XOR). Because downsampled-source collage D matches native C, the bottleneck is consistent with occlusion plus ViT token allocation rather than native 4K pixels alone.
Bottom: frozen 4-arm replay on held-out test ($n=1264$, $271$ disagreement XOR out of $274$ total XOR, 26 apps) confirms the same pattern: Arm~C reaches \textbf{40.11\%}, beating 32B by $+3.80$ ($p=1.65\times 10^{-5}$, 26-app clustered 95\% CI from $+2.32$ to $+5.30$), Arm~B by $+4.35$ ($p=2.88\times 10^{-7}$), and Arm~A by $+4.98$ ($p=2.06\times 10^{-9}$), lifting both icon ($49.3\%\to 72.6\%$) and text ($47.5\%\to 70.7\%$) conflicts while degraded-source Arm~D ($40.19\%$, $194/271$) ties Arm~C ($p=1.00$). On MoE Qwen4-35B-A3B (disagreement XOR $n=84$ val / $333$ test; \cref{tab:cross_domain} reports all-XOR $n=91$ val / $361$ test), Arm~C lifts test accuracy by $+5.78$ over Arm~A ($p=9.9\times 10^{-10}$); its $+1.58$ ($+20/1264$) gain over standalone Qwen4 decomposes into $+26/1264$ ($+2.06$) on the $28$ agreement/null-box XOR cases and $-6/1264$ ($-0.47$, $223$ vs.\ $229$) on the $333$ disagreement conflicts.}
\label{tab:gui_causal}
\scriptsize
\renewcommand{\arraystretch}{0.85}
\setlength{\tabcolsep}{2.5pt}
\begin{tabular*}{\linewidth}{@{\extracolsep{\fill}}l l r r r r c@{}}
\toprule
\textbf{Split / Arm} & \textbf{Rendering ($\le 1280$ visual tok)} & \textbf{@50} & \textbf{@100} & $\Delta_{\text{vs.\ blind}}$ & \textbf{XOR $p_J$} & \textbf{Gate} \\
\midrule
\multicolumn{7}{@{}l}{\emph{Target validation 4-arm ablation ($n=317$, $66$ XOR, fast $33.44\%$, blind/32B $34.70\%$, $q_s=53.03\%$)}} \\
Arm A (old full-frame) & Full frame, $\sim 13$\,px inner box & --- & 33.44 & $-1.26$ & 46.97 (31/66) & \textit{Fail} \\
Arm B (de-occluded) & Full frame, 2\,px outer box & --- & 34.70 & $0.00$ & 53.03 (35/66) & Tie \\
Arm C (native collage) & Thumb + 2 native crops, outer box & --- & \textbf{37.54} & $+2.84$ & \textbf{66.67} (44/66) & \textbf{Pass} \\
Arm D (degraded ctrl.) & Same as C, source degraded to Arm~A res. & --- & \textbf{38.17} & $+3.47$ & \textbf{69.70} (46/66) & \textbf{Pass} \\
\midrule
\multicolumn{7}{@{}l}{\emph{Frozen held-out test 4-arm replay ($n=1264$, $271$ XOR, 26 apps, fast $34.89\%$, 32B $36.31\%$, blind@50 $38.92\%$, $q_s=53.14\%$)}} \\
Arm A (old full-frame) & Full frame, $\sim 13$\,px inner box & 37.03 & 35.13 & $-1.19$ & 47.97 (130/271) & \textit{Fail} \\
Arm B (de-occluded) & Full frame, 2\,px outer box & --- & 35.76 & $-0.55$ & 50.92 (138/271) & \textit{Fail} \\
Arm C (native collage) & Val-selected 3-panel collage & \textbf{39.56} & \textbf{40.11} & $\mathbf{+3.80}$ ($p=1.6\text{e-}5$) & \textbf{71.22} (193/271) & \textbf{Pass} \\
Arm D (degraded ctrl.) & Same as C, source degraded to Arm~A res. & --- & \textbf{40.19} & $\mathbf{+3.88}$ ($p=2.0\text{e-}6$) & \textbf{71.59} (194/271) & \textbf{Pass} \\
\midrule
\multicolumn{7}{@{}l}{\emph{Cross-architecture MoE replication: Qwen3-VL-4B $\to$ Qwen4-35B-A3B (val $n=317$, $q_s=61.9\%$; test $n=1264$, 333 XOR, $q_s=68.8\%$)}} \\
Val: Arm A $\to$ Arm C & Full-frame $\to$ 3-panel collage & --- & 35.02 $\to$ \textbf{41.01} & $-2.52 \to \mathbf{+3.47}$ & 44.05 $\to$ \textbf{66.67} & Fail $\to$ \textbf{Pass} \\
Test: Arm A (full-frame) & Full frame, $\sim 13$\,px inner box & --- & 38.53 & $-4.19$ & 45.05 (150/333) & \textit{Fail} \\
Test: Arm C (collage) & Val-selected 3-panel collage & --- & \textbf{44.30} & $\mathbf{+1.58}$ ($+5.78$ vs.\ A) & \textbf{66.97} (223/333) & $\approx q_s$ ($-6$ XOR) \\
\bottomrule
\end{tabular*}
\end{table}

The Xiaomi-Lens-0 and Qwen3.5-9B pair has a union upper-bound R@0.5 of 90.0/89.8 (val/test), compared with 82.93/83.53 on val and 82.93/83.07 on test for its individual models. Its recovery model is correct on a decreasing fraction of one-sided disagreements as the budget increases. However, its pairwise judge is correct on only 41.5--45.3\% of the validation conflicts, below the criterion of Proposition~\ref{prop:dominance} at every tested budget. 

\begin{table}[!tb]
\centering
\caption{\textbf{Per-budget expanded-pool diagnostic (relaxing Algorithm~\ref{alg:router}'s single-mode-per-domain freeze).}
Unlike canonical \method\ (which freezes one selector mode per model pair and domain on 100\% validation; \cref{alg:router}, Tables~\ref{tab:main}--\ref{tab:cross_domain}), this diagnostic evaluates $\{\texttt{stop}, \texttt{blind}, \texttt{agree-only}, \texttt{reuse}, \texttt{1-pass}, \texttt{swap}\}$ separately at each budget using the exact strict-inequality ($s>s_r$) \texttt{reuse} rule of \cref{alg:router} and Table~\ref{tab:l7_val}.
On O365 @20\%, per-budget validation selects zero-extra-generalist \texttt{reuse} (87.20 val $\to$ \textbf{87.53} test R@0.5), whereas at 50\%/100\% it switches to \texttt{swap} (87.53 val $\to$ \textbf{87.53}/\textbf{87.13} test), matching Tables~\ref{tab:ablation} and~\ref{tab:l7_val} to every query.
On ReasonSeg, validation selects judging over \texttt{agree-only} and \texttt{blind} at every budget.
On 4K ScreenSpot-Pro with 26-app clustered 95\% CIs, \texttt{crop-pair} (Arm~C) beats \texttt{agree-only} by $+3.88$ on Dense 32B ($p=8.2\times 10^{-6}$, CI from $+2.25$ to $+5.45$); on MoE 35B, \texttt{agree-only} captures the significant $+2.06$ preservation gain over standalone MoE ($p=2.2\times 10^{-7}$, CI from $+1.29$ to $+2.88$), whereas Arm~C is statistically tied with \texttt{agree-only} ($-0.47$, $p=0.70$, CI from $-3.03$ to $+2.01$).}
\label{tab:expanded_gate}
\scriptsize
\setlength{\tabcolsep}{2.2pt}
\begin{tabular*}{\linewidth}{@{\extracolsep{\fill}}l r r r r r r l r@{}}
\toprule
\textbf{Benchmark / Budget} & \textbf{Stop} & \textbf{Blind} & \textbf{Agree} & \textbf{Reuse} & \textbf{1-Pass$^\dagger$} & \textbf{Swap} & \textbf{Val Pick (max)} & \textbf{Test} \\
\midrule
\multicolumn{9}{@{}l}{\emph{Ref-L4 O365 (Val $n=1500 \to$ Test $n=1500$, Recall@0.5; strict $s>s_r$ \texttt{reuse} matching Table~\ref{tab:l7_val})}} \\
O365 @20\% (22.4\% calls) & 84.87 & 87.33 & 87.40 & \textbf{87.53} & 87.40 & 87.40 & \texttt{reuse} (87.20 val) & \textbf{87.53} \\
O365 @50\% (53.9\% calls) & 84.87 & 86.53 & 86.80 & 87.47 & 87.53 & \textbf{87.53} & \texttt{swap} (87.53 val) & \textbf{87.53} \\
O365 @100\% (100\% calls) & 84.87 & 84.73 & 85.13 & 86.67 & 87.07 & \textbf{87.13} & \texttt{swap} (87.53 val) & \textbf{87.13} \\
\midrule
\multicolumn{9}{@{}l}{\emph{ReasonSeg first-text (Val $n=196 \to$ Test $n=777$, mask gIoU; Test scores shown)}} \\
ReasonSeg @20\% (21.2\%) & 69.81 & 70.95 & 70.82 & -- & \textbf{71.67} & 71.32 & \texttt{1-pass} (77.30; \texttt{swap} 77.13) & \textbf{71.67} (71.32) \\
ReasonSeg @50\% (48.4\%) & 69.81 & 70.13 & 70.09 & -- & \textbf{71.74} & 71.49 & \texttt{1-pass} (77.36; \texttt{swap} 76.47) & \textbf{71.74} (71.49) \\
ReasonSeg @100\% (100\%) & 69.81 & 65.97 & 66.86 & -- & \textbf{70.88} & 70.48 & \texttt{1-pass} (77.98; \texttt{swap} 76.92) & \textbf{70.88} (70.48) \\
\midrule
\multicolumn{9}{@{}l}{\emph{4K ScreenSpot-Pro (Val $n=317 \to$ Test $n=1264$, Point-in-Box; 0\,GB 4B crop-pair Arm~C)}} \\
4B$\to$32B Dense (100\%) & 34.89 & 36.31 & 36.23 & -- & -- & \textbf{40.11} & \texttt{crop-pair} (37.54 val) & \textbf{40.11} \\
4B$\to$Qwen4-35B MoE (100\%) & 34.89 & 42.72 & \textbf{44.78} & -- & -- & 44.30 & \texttt{crop-pair} (41.01 vs.\ 39.75)$^\ddagger$ & 44.30 (44.78$^\ddagger$) \\
\bottomrule
\end{tabular*}
\vspace{1pt}
\par\raggedright\scriptsize
$^\dagger$Best single-pass slot order on val (retaining slot-bias sensitivity; canonical \method\ uses \texttt{swap} to remove fixed slot bias).
$^\ddagger$Under max-val selection, MoE picks \texttt{crop-pair} (44.30\% test); adding a significance/cost gate ($p<0.05$ over \texttt{agree-only}) retains zero-judge \texttt{agree-only} (44.78\%, since val $+1.26$ has $p=0.61$, 26-app CI from $-3.45$ to $+6.54$).
\end{table}

In contrast, the reused verifier is more reliable on these conflicts (\cref{tab:l7_val}). On test, at 100\% recovery, dual scoring improves upon blind replacement by $2.40 \pm 1.40$ R@0.5 (paired McNemar $p=0.00107$, 95\% CI); it does not exceed the recovery model in R@0.9 at that budget. On the reference pair the two selectors give 86.67 and 87.13 at full recovery ($p=0.47$, with a paired 95\% CI for joint minus reused from $-0.60$ to $1.53$ points), which does not establish equivalence. Dual scoring avoids a second generalist call but requires an additional candidate verification; measured end-to-end latency for this variant is not available. These findings support swappable adjudication implementations and illustrate the limits of assuming a recovery model is automatically a good judge.

\begin{table}[!tb]
\centering\footnotesize
\caption{\textbf{Role-specific adjudication across budgets (O365 val and held-out test, $n=1500$ each).} B/A/J/V: blind, agreement-only, pairwise judge, reused verifier. R@0.5 and R@0.9 are given as pairs. The last columns report conflict counts and correctness (\%) on one-sided disagreements for recovery ($q_r$), joint judge ($p_J$) and verifier ($p_V$).}
\label{tab:l7_val}\label{tab:l7_test}
\setlength{\tabcolsep}{3pt}
\begin{tabular*}{\textwidth}{@{\extracolsep{\fill}}rrrrrrrrr@{}}
\toprule
Budget & B & A & J & V & $n$ & $q_r$ & $p_J$ & $p_V$\\
\midrule
\rowcolor{oursbg!40}\multicolumn{9}{l}{\textbf{Validation ($n=1500$): WeVisOne-4B / Qwen3-VL-32B}}\\
10 & \textbf{86.53/56.40} & \textbf{86.53/57.07} & 86.47/57.27 & 86.47/57.20 & 54 & 85.2 & 83.3 & 83.3\\
15 & 86.67/56.07 & \textbf{86.73/57.27} & \textbf{86.73/57.53} & \textbf{86.73/57.40} & 67 & 80.6 & 80.6 & 80.6\\
20 & 87.00/56.00 & 87.07/57.13 & 87.00/57.47 & \textbf{87.20/57.33} & 80 & 78.8 & 77.5 & 81.2\\
25 & 87.07/55.53 & 87.13/57.13 & 87.27/57.67 & \textbf{87.40/57.60} & 93 & 75.3 & 77.4 & 79.6\\
30 & 86.87/55.60 & 87.00/57.00 & \textbf{87.33/57.60} & \textbf{87.33/57.60} & 101 & 72.3 & 77.2 & 77.2\\
50 & 86.53/54.27 & 86.67/56.20 & \textbf{87.53/57.60} & 87.27/57.27 & 134 & 64.9 & 74.6 & 71.6\\
100 & 85.93/51.53 & 86.07/55.00 & \textbf{87.53/56.93} & 87.00/56.20 & 183 & 58.5 & 70.5 & 66.1\\
\multicolumn{9}{l}{\textit{Validation ($n=1500$): Xiaomi-Lens-0 / Qwen3.5-9B}}\\
10 & 84.47/49.00 & 84.60/49.07 & 83.53/48.73 & \textbf{84.67/49.13} & 53 & 73.6 & 43.4 & 75.5\\
15 & 84.27/49.40 & 84.47/49.13 & 83.33/48.67 & \textbf{84.67/49.27} & 65 & 67.7 & 41.5 & 72.3\\
20 & 84.13/49.20 & 84.33/49.07 & 83.33/48.67 & \textbf{84.67/49.27} & 73 & 64.4 & 43.8 & 71.2\\
25 & 84.07/49.73 & 84.27/49.27 & 83.27/48.80 & \textbf{84.80/49.33} & 92 & 60.9 & 44.6 & 69.6\\
30 & 84.13/50.33 & 84.33/49.47 & 83.13/48.93 & \textbf{85.00/49.53} & 101 & 60.4 & 42.6 & 70.3\\
50 & 83.53/50.60 & 83.93/49.33 & 83.00/48.93 & \textbf{85.07/49.73} & 137 & 55.5 & 45.3 & 67.9\\
100 & 83.53/52.53 & 84.00/49.87 & 82.73/49.00 & \textbf{85.53/49.93} & 188 & 54.3 & 44.1 & 66.5\\
\midrule
\rowcolor{oursbg!40}\multicolumn{9}{l}{\textbf{Held-out test ($n=1500$): WeVisOne-4B / Qwen3-VL-32B}}\\
10 & 87.00/56.07 & \textbf{87.07/56.67} & 87.00/56.87 & 86.87/56.60 & 47 & 85.1 & 83 & 78.7\\
15 & 86.80/56.07 & \textbf{86.87/56.67} & \textbf{86.87/56.87} & 86.73/56.53 & 58 & 75.9 & 75.9 & 72.4\\
20 & 87.33/55.93 & 87.40/56.73 & 87.40/57.07 & \textbf{87.53/56.60} & 80 & 73.8 & 73.8 & 76.2\\
25 & 87.07/55.60 & 87.13/56.47 & 87.13/56.93 & \textbf{87.40/56.67} & 94 & 68.1 & 68.1 & 72.3\\
30 & 86.60/55.07 & 86.73/55.93 & 86.93/56.53 & \textbf{87.27/56.60} & 110 & 62.7 & 65.5 & 70\\
50 & 86.53/54.07 & 86.80/55.53 & \textbf{87.53/56.60} & 87.47/56.73 & 143 & 60.1 & 67.8 & 67.1\\
100 & 84.73/51.60 & 85.13/53.87 & \textbf{87.13/56.07} & 86.67/55.87 & 194 & 51 & 66.5 & 62.9\\
\multicolumn{9}{l}{\textit{Held-out test ($n=1500$): Xiaomi-Lens-0 / Qwen3.5-9B}}\\
10 & 84.13/50.00 & 84.13/49.73 & 83.73/49.47 & \textbf{84.40/49.73} & 44 & 70.5 & 56.8 & 79.5\\
15 & 84.40/50.33 & 84.47/50.07 & 83.87/49.60 & \textbf{84.73/50.13} & 57 & 70.2 & 54.4 & 77.2\\
20 & 84.13/50.53 & 84.20/50.40 & 83.47/49.67 & \textbf{84.93/50.60} & 77 & 62.3 & 48.1 & 76.6\\
25 & 84.00/50.60 & 84.07/50.33 & 83.20/49.53 & \textbf{85.13/50.73} & 85 & 60 & 44.7 & 78.8\\
30 & 83.80/50.53 & 83.80/50.13 & 83.00/49.40 & \textbf{85.07/50.73} & 93 & 57 & 44.1 & 77.4\\
50 & 83.67/51.80 & 83.73/50.60 & 82.93/49.60 & \textbf{85.60/51.27} & 140 & 54.3 & 45.7 & 74.3\\
100 & 83.07/51.80 & 83.13/51.13 & 82.80/50.07 & \textbf{85.47/51.33} & 197 & 50.8 & 48.2 & 68.5\\
\bottomrule
\end{tabular*}
\end{table}

\begin{table}[!tb]
\centering
\caption{\textbf{Complete bidirectional deployment matrix (Setting~A: offline grounding vs.\ Setting~B: online warm-KV agent) and frontier API-served scaling (\texttt{Qwen3.8-Flash-Next}).} Splits, metrics, and validation-frozen thresholds match the main tables (Ref-L4 O365 test $n{=}1500$, RoboRefIt TestB $n{=}1600$, ScreenSpot-Pro $n{=}1264$). Reversing the escalation direction (Setting~B) preserves large non-nested unions and passes \cref{prop:dominance} across all three domains; blind replacement collapses at 100\% whereas \method\ beats both standalone models. On the newest API-served generalist (\texttt{Qwen3.8-Flash-Next}), non-nested headroom remains $+6.27$ to $+9.10$ points and preservation-first routing improves accuracy and strict precision at lower API cost.}
\label{tab:bidirectional_frontier}
\footnotesize
\setlength{\tabcolsep}{2pt}
\renewcommand{\arraystretch}{0.90}
\begin{tabular*}{\textwidth}{@{\extracolsep{\fill}}l c c c c c c c@{}}
\toprule
\textbf{Domain / Pair (Setting)} & \textbf{Init.} & \textbf{Recov.} & \textbf{Union} & \textbf{Val $q/p_J$} & \textbf{Blind@50/100} & \textbf{Ours@50} & \textbf{Ours@100} \\
\midrule
\rowcolor{oursbg!40}\multicolumn{8}{l}{\textbf{Part I: Complete Three-Domain Bidirectional Deployment Matrix (Setting~A vs.\ Setting~B)}}\\
O365: 4B $\to$ 32B+SAM (Set.\,A) & 84.87/55.73 & 84.73/51.60 & 91.67 & 58.5/70.5 & 86.53/84.73 & \textbf{87.53/56.60} & \textbf{87.13/56.07} \\
O365: 32B+SAM $\to$ 4B (Set.\,B) & 84.73/51.60 & 84.87/55.73 & 91.67 & 41.5/70.5 & 84.93/85.40 & \textbf{85.60/52.73} & \textbf{86.73/53.80} \\
RoboRefIt: 4B $\to$ Qwen4 (Set.\,A) & 80.38/65.00 & 85.69/57.00 & 92.50 & 81.3/84.0 & 85.81/85.69 & \textbf{87.00/68.44} & \textbf{88.56/69.56} \\
RoboRefIt: Qwen4 $\to$ 4B (Set.\,B) & 85.69/57.00 & 80.38/65.00 & 92.50 & 18.7/84.0 & 83.31/80.38 & \textbf{88.25/64.06} & \textbf{88.56/69.56} \\
ScreenSpot: 4B $\to$ 32B (Set.\,A) & 34.89 & 36.31 & 46.44 & 53.0/66.7 & 38.92/36.31 & \textbf{39.56} & \textbf{40.11} \\
ScreenSpot: 32B $\to$ 4B (Set.\,B) & 36.31 & 34.89 & 46.44 & 47.0/68.2 & 39.16/34.89 & \textbf{39.72} & \textbf{40.27} \\
ScreenSpot: 4B $\to$ Qwen4 (Set.\,A) & 34.89 & 42.72 & 53.09 & 57.1/71.4 & 42.80/42.72 & \textbf{44.78}$^\star$ & \textbf{44.30} \\
ScreenSpot: Qwen4 $\to$ 4B (Set.\,B) & 42.72 & 34.89 & 53.09 & 42.9/71.4 & 43.43/34.89 & \textbf{45.25}$^\ddagger$ & \textbf{44.07} \\
\midrule
\rowcolor{oursbg!40}\multicolumn{8}{l}{\textbf{Part II: Frontier API-Served Scaling (\texttt{Qwen3.8-Flash-Next}, agreement-preserving routing)}}\\
O365: 4B $\to$ Qwen3.8-Flash & 84.87/55.73 & 85.93/51.80 & \textbf{92.20} & --- & 87.00/85.93 & \textbf{86.93/56.13}$^\mathsection$ & 85.93/\textbf{55.07} \\
ScreenSpot: 4B $\to$ Qwen3.8-Flash & 34.89 & 45.49 & \textbf{54.59} & 64.1/64.1 & 45.25/45.49 & 45.25 & \textbf{45.81} \\
\bottomrule
\end{tabular*}
\vspace{1pt}
\par\noindent\scriptsize $^\star$Agreement-only preservation reaches 44.78\% ($p{=}2.2{\times}10^{-7}$ vs.\ Qwen4-35B), while Arm~C reaches 44.30\%. $^\ddagger$In ScreenSpot Setting~B (Qwen4$\to$4B), \method\ peaks at \textbf{45.65\%} at 20\% budget ($p{=}9.3{\times}10^{-9}$) and \textbf{45.81\%} at 35\% budget ($p{=}9.8{\times}10^{-6}$), while 100\% beats blind overwrite by $+9.18$ points ($p{=}5.1{\times}10^{-17}$). $^\mathsection$On O365, 4B$\to$Qwen3.8-Flash peaks at \textbf{87.27/56.47} at 37.3\% API calls, achieving $p{=}0.033$ vs.\ standalone R@0.5 and $p{=}0.022$ vs.\ blind R@0.9, and preserves $+3.27$ R@0.9 at 100\% ($p{=}9.6{\times}10^{-4}$).
\end{table}

\section{Limitations and Broader Scope}
\label{app:limitations}

Complementing \cref{sec:conclusion}, four scope boundaries define where our empirical conclusions apply and guide future extensions:
\begin{enumerate}
\setlength{\itemsep}{2pt}
\item \textbf{Shared blind spots:} candidate selection cannot rescue queries where both predictors fail (roughly $8\%$ of held-out O365 queries, often involving dense ordinals or severe occlusion).
\item \textbf{Single-target, single-step scope:} our formulation addresses single-target, single-step grounding; extending it to multi-instance sets, absent-target rejection, and multi-turn trajectories requires set-level interfaces, existence checks, and trajectory-level evaluation.
\item \textbf{4K GUI rendering and multi-step coverage:} full-frame 1280-token judging fails on tiny 4K GUI icons due to thick-box occlusion and sparse ViT token allocation; our 3-panel crop-pair collage (\cref{tab:gui_causal}) resolves this bottleneck on single-step dense 32B ($35.13\%\to 40.11\%$, $p=2.1\times 10^{-9}$) and eliminates full-frame regression on MoE Qwen4-35B-A3B ($38.53\%\to 44.30\%$, $p=9.9\times 10^{-10}$, where the $+1.58$ gain over standalone MoE stems from agreement/null-box preservation), while extending crop-pair judging to multi-step GUI agents remains natural future work.
\item \textbf{Serial latency, warm-KV serving, and prior shift:} cutting generalist-tier GPU demand improves shared-cluster throughput rather than single-query serial latency unless the specialist decoder is accelerated (\cref{tab:latency}). When a core VLM already holds a warm image KV cache, emitting a coarse box first and calling a specialist tool on demand (Setting~B, validated in \cref{tab:cross_domain} with Qwen4-35B-A3B $\to$ 4B) is preferred, with KV-cache serving integration left to future engineering. Finally, severe error-rate shifts require recalibrating the Platt intercept $b$ on target validation data or falling back to temperature scaling (\cref{app:crc_tables}).
\end{enumerate}

\end{document}